\documentclass[10pt]{article}

\usepackage{rua_techreport}
\newcommand{\ruarone}{\textsc{RUA-R1}}
\newcommand{\ruaharness}{\textsc{RUA-Harness}}
\newcommand{\dagpo}{\textsc{DAGPO}}
\newcommand{\ruainfra}{\textsc{RUA-Infra}}
\newcommand{\rpent}{\textsc{RPent}}
\newcommand{\rlinf}{\textsc{RLinf}}
\newcommand{\simpool}{\textsc{SimPool}}
\newcommand{\qwenbase}{Qwen3.8-27B}
\newcommand{\pizero}{$\pi_{0.5}$}

\newcommand{\na}{{\textcolor{ruaMuted}{--}}}

\newcommand{\fireicon}{\raisebox{-0.28ex}{\includegraphics[height=2.05ex]{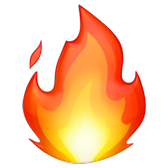}}}
\newcommand{\iceicon}{\raisebox{-0.28ex}{\includegraphics[height=2.05ex]{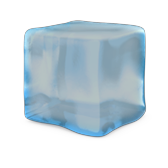}}}
\newcommand{\envthumb}[1]{\raisebox{-0.43\height}{\includegraphics[width=1.58cm]{#1}}}

\newcommand{\stepsSOne}{65}
\newcommand{\stepsSTwo}{200}

\newcommand{\totalGPUHours}{11{,}000}

\DeclareMathOperator{\clip}{clip}

\newcommand{\E}{\mathbb{E}}
\newcommand{\I}{\mathbb{I}}
\newcommand{\R}{\mathbb{R}}

\newcommand{\piTheta}{\pi_{\theta}}
\newcommand{\piBehav}{\pi_{\mathrm{behav}}}
\newcommand{\piRecomp}{\pi_{\mathrm{recomp}}}
\newcommand{\Uperc}{\mathcal{U}_{\mathrm{perc}}}
\newcommand{\Uact}{\mathcal{U}_{\mathrm{act}}}
\newcommand{\Rtask}{R_{\mathrm{task}}}

\newcommand{\Ctis}{C_{\mathrm{TIS}}}

\graphicspath{{fig/}{fig/assets/}}

\begin{document}

% sections/00_abstract.tex — Page-1 Lento-Style Three-Logo Banner & Single-Paragraph Hero Card (paper-v10)

\rualogobanner

\ruaherocard{%
  RUA-R1: Scaling Reinforcement Learning across Heterogeneous Simulators for Robot-Use Agents%
}{%
  \mbox{Zhexuan Xu$^{1,\ast}$},\hspace{0.45em}%
  \mbox{Yuchen Yan$^{3,\ast}$},\hspace{0.45em}%
  \mbox{Zuojun Li$^{1,2}$},\hspace{0.45em}%
  \mbox{Ke Cheng$^{1}$},\hspace{0.45em}%
  \mbox{Changwei Peng$^{1}$},\hspace{0.45em}%
  \mbox{Hao Lin$^{3}$},\hspace{0.45em}%
  \mbox{Chunyang Zhu$^{3}$},\hspace{0.45em}%
  \mbox{Zhen Guo$^{3}$},\hspace{0.45em}%
  \mbox{Zhanpeng Huang$^{1}$},\hspace{0.45em}%
  \mbox{Ranwen Jia$^{1}$},\hspace{0.45em}%
  \mbox{Caizimu Shen$^{1}$},\hspace{0.45em}%
  \mbox{Jialin Zhang$^{3}$},\hspace{0.45em}%
  \mbox{Xu Fu$^{3}$},\hspace{0.45em}%
  \mbox{Lei Ke$^{3}$},\hspace{0.45em}%
  \mbox{Zhijun Chen$^{3}$},\hspace{0.45em}%
  \mbox{Yanghao Li$^{3}$},\hspace{0.45em}%
  \mbox{Wenhao Tang$^{1,2}$},\hspace{0.45em}%
  \mbox{Wenbo Li$^{1,2}$},\hspace{0.45em}%
  \mbox{Yinuo Chen$^{1,2}$},\hspace{0.45em}%
  \mbox{Qi Yao$^{3}$},\hspace{0.45em}%
  \mbox{Ke Yang$^{3}$},\hspace{0.45em}%
  \mbox{Weiyang Wang$^{3}$},\hspace{0.45em}%
  \mbox{Shengbang Liu$^{1,2}$},\hspace{0.45em}%
  \mbox{Yufan Chen$^{1}$},\hspace{0.45em}%
  \mbox{Haoyang Yu$^{1}$},\hspace{0.45em}%
  \mbox{Tianlin Li$^{1}$},\hspace{0.45em}%
  \mbox{Quanlu Zhang$^{3}$},\hspace{0.45em}%
  \mbox{Boxun Li$^{3}$},\hspace{0.45em}%
  \mbox{Feng Gao$^{2}$},\hspace{0.45em}%
  \mbox{Chao Yu$^{1,\dagger}$},\hspace{0.45em}%
  \mbox{Yu Wang$^{1,\dagger}$}%
}{%
  \mbox{$^{1}$Tsinghua University}\hspace{1.05em}%
  \mbox{$^{2}$Striding AI}\hspace{1.05em}%
  \mbox{$^{3}$Infinigence-AI}%
}{%
  Recent advances in robot-use agents (RUAs) have shown that vision-language models can learn manipulation through online reinforcement learning (RL) without costly teacher demonstrations. Efforts to scale such learning have focused on expanding task diversity in simulation. Yet even thousands of tasks can share a single simulator's model of the physical world. Training across simulators introduces variations in appearance, dynamics, and embodiment that complicate exploration and large-scale training, but may ultimately improve generalization.
  % We introduce \textbf{\ruarone{}}, a generalist RUA trained from \qwenbase{} without robot demonstrations by \textbf{scaling online RL across heterogeneous simulators}. Training spans $13{,}890$ interactive scenarios across seven simulators, five physics engines, and ten robot embodiments. 
  We introduce \textbf{\ruarone{}}, a generalist RUA that harnesses this diversity through online RL alone. Starting from~\qwenbase{}, we train a single policy across $13{,}890$ interactive scenarios spanning seven simulators, five simulation stacks, and ten robot embodiments.
  To support learning at this scale, \ruaharness{} facilitates exploration across embodiments through 3D geometric perception, action chunking, and a shared coordinate frame; \dagpo{} (Decoupled Asynchronous Group Policy Optimization) stabilizes multi-turn asynchronous policy optimization while balancing cross-simulator and capability-frontier sampling; and \ruainfra{} provides a scalable RL infrastructure that sustains high-throughput training across concurrent simulation stacks despite a $20\times$ variation in closed-loop episode duration. Our central finding is that \textbf{simulator diversity changes how physical generalization scales with experience}. Training across diverse simulators substantially improves target-domain sample efficiency, cutting single-domain OOD degradation and strengthening closed-loop error recovery with fewer target-domain episodes. As interaction scales, uniform training on a fixed simulator pool saturates in group variance and plateaus on matched OOD perturbations, whereas progressively expanding simulator and long-horizon task coverage alongside frontier difficulty sampling sustains gains across unseen perturbations, benchmarks, and robot embodiments. Across nine simulation benchmarks, \ruarone{} achieves a $57.3\%$ average score, surpassing \qwenbase{} under the same harness by $37.6$ percentage points and open-weight baseline Lento~1.0 by $13.8$ percentage points. It reaches $89.0\%$ on in-domain LIBERO and $83.8\%$ on zero-shot LIBERO-PRO while preserving general multimodal, mathematical, and coding capabilities. Finally, \ruarone{} deploys zero-shot across four single- and dual-arm physical robot platforms, matching \mbox{GPT-6}~Astra in real-world task success ($82.0\%$ vs.\ $80.0\%$) while achieving a $3.0{\times}\text{--}5.6{\times}$ end-to-end speedup.%
}{%
  \makebox[1.05em][c]{{\color{ruaText}\faHome}}\hspace{0.45em}\textbf{Project:}\hspace{0.45em}\texttt{\href{https://rua-r1.github.io}{https://rua-r1.github.io}}\\[2.5pt]
  \makebox[1.05em][c]{{\color{ruaText}\faGithub}}\hspace{0.45em}\textbf{Code:}\hspace{0.45em}\texttt{\href{https://github.com/RLinf/RLinf/tree/reproduce/rua-r1}{https://github.com/RLinf/RLinf/tree/reproduce/rua-r1}}\\[2.5pt]
  \makebox[1.05em][c]{\raisebox{-0.20\height}{\includegraphics[height=9.0pt]{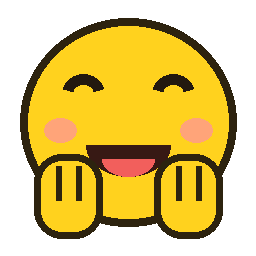}}}\hspace{0.45em}\textbf{Model:}\hspace{0.45em}\texttt{\href{https://huggingface.co/RLinf/RUA-R1}{https://huggingface.co/RLinf/RUA-R1}}%
}

\ruafirstpagefootnote{$^{\ast}$Equal contribution.\hspace{0.75em}$^{\dagger}$Corresponding authors.\\Correspondence to: \mbox{Zhexuan Xu \texttt{<\href{mailto:zx-xu26@mails.tsinghua.edu.cn}{zx-xu26@mails.tsinghua.edu.cn}>}}, \mbox{Chao Yu \texttt{<\href{mailto:yuchao@sz.tsinghua.edu.cn}{yuchao@sz.tsinghua.edu.cn}>}}, \mbox{Yu Wang \texttt{<\href{mailto:yu-wang@tsinghua.edu.cn}{yu-wang@tsinghua.edu.cn}>}}.}

% sections/01_introduction.tex — Section 1: Introduction (Clear Challenge-to-Solution Narrative)

\section{Introduction}
\label{sec:intro}

Generalist robotic manipulation demands policies that combine open-world semantic reasoning, 3D geometric precision, and responsive closed-loop physical execution across diverse robot morphologies.
Vision-language-action (VLA) models~\cite{zitkovich2023rt2,kim2025openvla,black2025pi05,bjorck2025gr00t} and world-action models (WAMs)~\cite{dreamzero2026} learn to predict motor commands from visual observations and language instructions using large trajectory datasets.
In a learned visuomotor policy, the mapping from observations to actions can depend on the camera geometry, object layout, and embodiment seen in training.
For example, LIBERO-PRO reports substantial drops in the success rates of several policies when object positions or task goals change~\cite{zhou2025liberopro}.
Robot-use agents (RUAs)~\cite{isola2026rua} can control robots through perception and motion interfaces~\cite{liang2023codeaspolicies,chu2026openrua}. The agent uses feedback from each call to decide what to do next, following the broader pattern of interleaving reasoning and action~\cite{yao2023react}.
Frontier vision-language models (VLMs) such as GPT-6~Astra~\cite{openai2026astra} and Claude~Fable~5.2~\cite{claude2026fable} can serve as planners in such systems.
Cloud inference, however, adds latency at each decision point and can limit how quickly a robot responds to changes in its surroundings~\cite{zhang2026lento}.

\begin{figure}[!t]
  \centering
  \includegraphics[width=\textwidth]{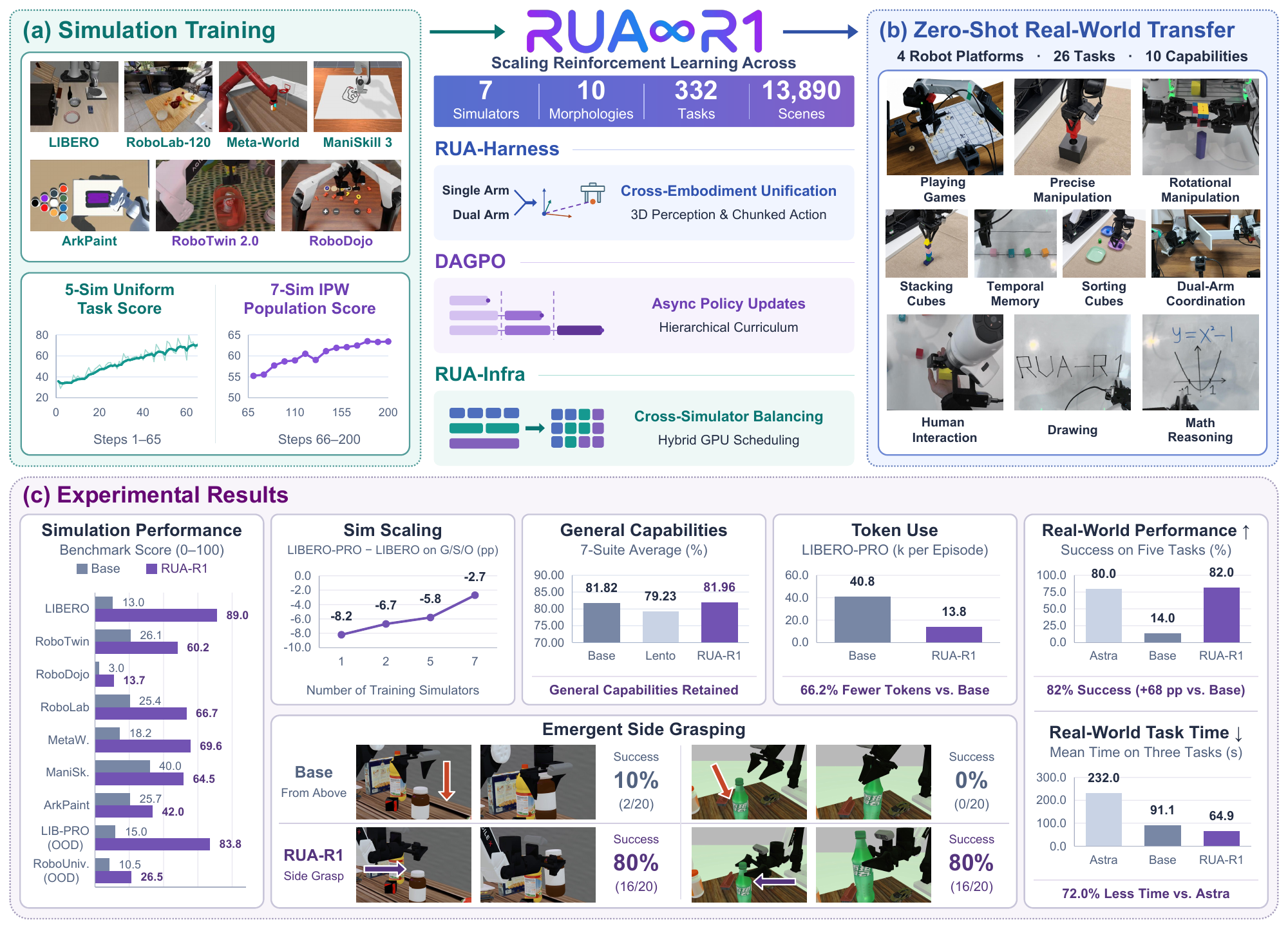}
  \caption{\textbf{Overview of \ruarone{}.}
  \textbf{(a)} \ruarone{} scales demonstration-free online RL across heterogeneous simulators by co-designing \ruaharness{}, \dagpo{}, and \ruainfra{}.
  \textbf{(b)} Trained purely in simulation without physical demonstrations, \ruarone{} transfers zero-shot to single- and dual-arm tasks across Franka~FR3, ARX~X5, and YAM platforms.
  \textbf{(c)} Across simulation, general VLM, and physical evaluations, \ruarone{} improves manipulation success and OOD transfer over the base model, preserves general multimodal reasoning, and substantially lowers episode token cost and real-world completion time.}
  \label{fig:overview}
\end{figure}

Open-weight VLMs~\cite{bai2025qwen3vl,qwen2026qwen38} allow researchers to adapt and deploy RUAs locally.
A common approach is to teach manipulation through supervised fine-tuning (SFT) on demonstration trajectories~\cite{liu2026guava,zhang2026lento}.
Some methods further refine the policy through reinforcement learning (RL)~\cite{fan2026captain,hu2026roma,guo2026fastrua,wang2026nativerua}.
Demonstrations can accelerate early learning, but extending supervision to new tasks often requires collecting and verifying additional trajectories.
In demonstration-free online RL, agents learn directly from simulator-verified rollouts.
Neso-27B~\cite{li2026neso} trains this way on LIBERO-Spatial~\cite{liu2023libero}, while PEAR~\cite{tang2026pear} uses both LIBERO and RoboDojo~\cite{robodojo2026}.
PRIME~\cite{qiu2026prime} shows that expanding procedural tasks in MuJoCo~\cite{todorov2012mujoco} improves zero-shot transfer at fixed RL updates.
Yet even a diverse set of tasks can reward the same visual shortcut~\cite{ghosh2021epistemic,song2020observational}.
With a fixed camera and tabletop, for example, an agent may learn to grasp many different objects by mapping image coordinates directly to positions on the table.
Further practice can reinforce this mapping without ever testing whether it holds when the camera moves.
Training across simulators challenges such shortcuts by broadening both task diversity and physical operating conditions.
These observations motivate the central question of this work:
\emph{How does generalization to new tasks and robots scale as agents accumulate experience across heterogeneous simulators?}

\begin{figure}[!t]
  \centering
  \includegraphics[width=\textwidth]{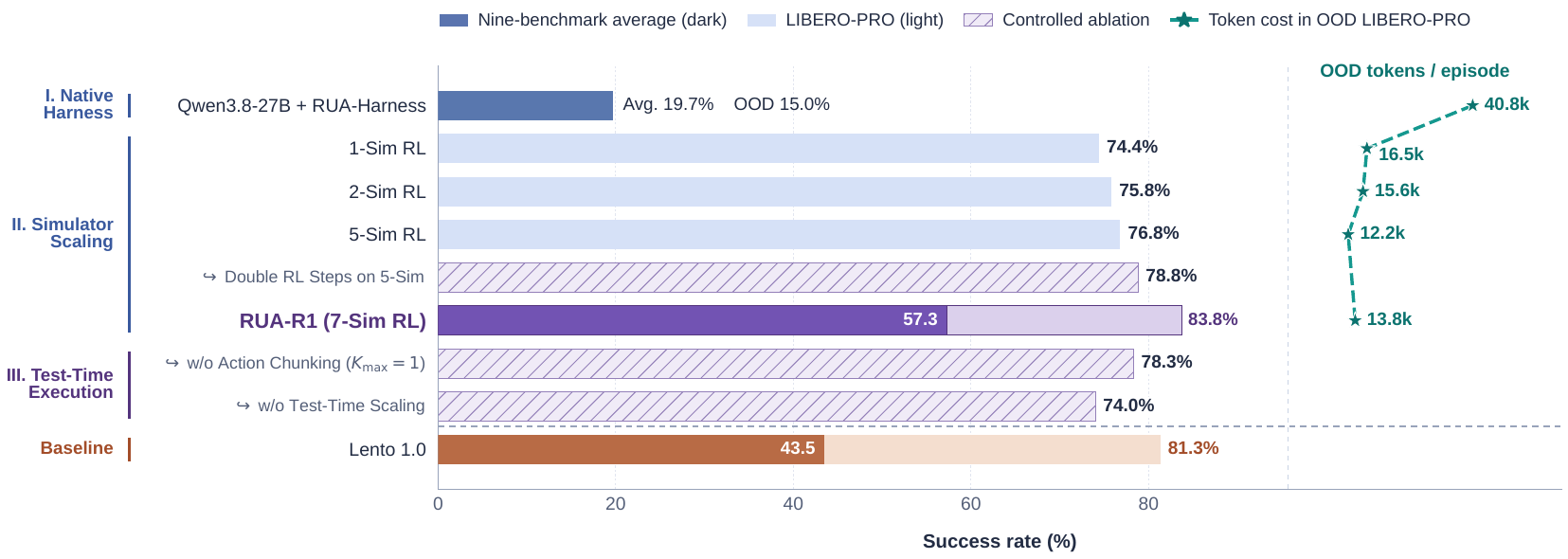}
  \caption{\textbf{Methodological Roadmap of \ruarone{}.}
  We track the nine-benchmark average score, zero-shot LIBERO-PRO success, and OOD LIBERO-PRO episode token cost across three experimental axes and against open-weight trajectory-supervised baseline Lento~1.0.
  \textbf{(I)~Native Harness} equips the untuned VLM with 3D perception and actuation tools.
  \textbf{(II)~Simulator Scaling} compares single- and multi-simulator RL (\texttt{5-Sim RL} at matched target-domain experience, $104$ steps) against doubling uniform steps on the same five-simulator pool ($130$ steps), followed by Stage~2 domain, long-horizon, and frontier expansion.
  \textbf{(III)~Test-Time Execution} evaluates action chunking and expanded interaction budgets.}
  \label{fig:methodology_roadmap}
\end{figure}

Realizing cross-simulator RL at scale, however, confronts three coupled challenges across robot interfaces, policy optimization, and RL training infrastructure.
First, heterogeneous simulators expose incompatible coordinate frames, gripper geometries, and camera setups. Asking a compact 27B open-weight VLM to infer metric 3D poses directly from raw 2D RGB images causes severe cold-start reward starvation, while predicting a single pose per turn incurs repeated inference latency.
Second, multi-turn manipulation across diverse simulation stacks exhibits a $20\times$ median closed-loop episode duration skew alongside long-horizon rollouts. Under conventional synchronous group-relative RL~\cite{shao2024deepseekmath,qiu2026prime}, every update barrier must wait for the slowest ray-traced bimanual stragglers to finish, causing severe long-tail GPU idleness. Switching to asynchronous rollout collection~\cite{espeholt2018impala,sheng2024hybridflow,yu2025rlinf} removes this synchronization bottleneck, yet long multi-turn episodes then span multiple policy updates, introducing off-policy staleness and training instability that require careful algorithmic correction.
Third, as the policy improves, the tasks that yield informative comparisons shift: in group-relative RL, attempts with identical scores provide no gradient, a common outcome on complex bimanual tasks the agent cannot yet solve or tabletop tasks it has already mastered~\cite{yu2025dapo}. Without curriculum adaptation and balanced scheduling, fast mastered simulators flood asynchronous batches while slow, challenging simulators barely contribute after filtering constant-score groups.

In this work, we present \textbf{\ruarone{}}, a generalist robot-use agent trained from \qwenbase{}~\cite{qwen2026qwen38} without any demonstrations across $13{,}890$ interactive scenarios spanning seven training simulators, five simulation stacks, and ten robot embodiments (and evaluated across eight simulators and eleven morphologies).
\ruarone{} addresses these challenges through three co-designed components.
First, to enable rapid cold-start exploration across disparate embodiments, \textbf{\ruaharness{}} (Section~\ref{sec:harness}) unifies canonical mounting-base frames, inner-pad grasp tool center points (TCPs), normalized gripper apertures, and structured feedback while preserving each simulator's native rendering and contact physics.
Pairing calibrated RGB-D 3D perception tools with multi-step action chunking and dynamic context scheduling enables untuned \qwenbase{} to reach a $19.7\%$ zero-shot cold-start average across nine benchmarks, providing reliable initial exploration for online RL while keeping multi-turn inference compact.
Second, to mitigate long-tail synchronization bottlenecks while preventing cross-simulator distribution collapse and zero-variance saturation, \textbf{\dagpo{}} (Section~\ref{sec:async_rl}) introduces an asynchronous group policy optimization algorithm that stabilizes off-policy training via three-policy ratio decoupling, paired with a hierarchical heterogeneous curriculum that balances cross-simulator batch quotas and within-simulator capability frontiers.
Third, to sustain high-throughput RL training across seven concurrent simulators under a $20\times$ median episode duration skew, \textbf{\ruainfra{}} (Section~\ref{sec:infra}) provides a scalable RL infrastructure coordinating hybrid GPU placement, episode-granularity early slot release, and quota-driven ready-buffer backpressure.

\begin{figure}[!t]
  \centering
  \includegraphics[width=\textwidth]{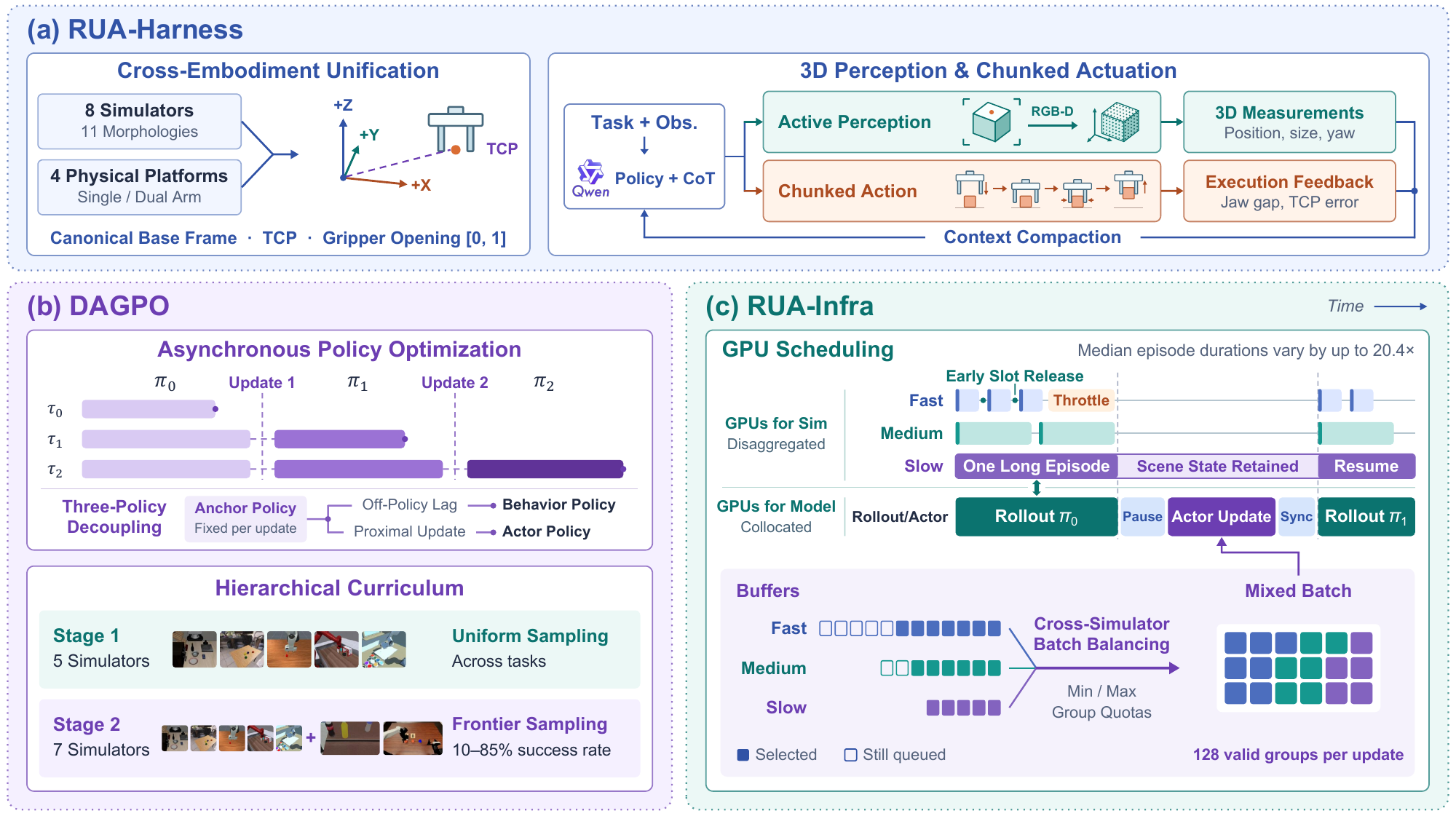}
  \caption{\textbf{Co-Designed Method Architecture of \ruarone{}.}
  \textbf{(a)} \ruaharness{} unifies closed-loop robot interaction into active RGB-D 3D perception and multi-step chunked actuation with structured execution feedback and dynamic context compaction.
  \textbf{(b)} \dagpo{} combines mean-centered group advantages with decoupled asynchronous off-policy optimization and a two-stage heterogeneous frontier curriculum.
  \textbf{(c)} \ruainfra{} time-shares collocated RL GPUs between rollout and actor while coupling disaggregated simulator pools through episode-level slot release and quota-driven ready-buffer braking.}
  \label{fig:method}
\end{figure}

In controlled experiments, diversifying simulators reduces the effective post-filter target-domain episodes needed to reach $85\%$ online LIBERO accuracy by a factor of $2.3$ and cuts single-simulator OOD degradation on matched suites by $68\%$, while progressively expanding simulator and long-horizon task coverage alongside frontier difficulty sampling overcomes the saturation plateau of uniform fixed-pool continuation.
Across nine simulation benchmarks, \ruarone{} reaches a $57.3\%$ average score, up from $19.7\%$ for the untuned base model under the same harness and surpassing open-weight trajectory-supervised baseline Lento~1.0 ($43.5\%$; Table~\ref{tab:main_sim}).
Scaling heterogeneous RL reaches $89.0\%$ on in-domain LIBERO and $83.8\%$ on zero-shot perturbed LIBERO-PRO, drives closed-loop error-recovery and test-time scaling gains, and transfers zero-shot to the unseen RoboUniverse OpenUSD benchmark and unseen AgileX Piper embodiment.
\ruarone{} also preserves general capabilities across seven multimodal and reasoning benchmarks.
Finally, \ruarone{} deploys zero-shot across four physical single- and dual-arm robot platforms, spanning interactive gaming, precise manipulation, and long-horizon tasks with memory, matching cloud GPT-6~Astra in physical task success ($82.0\%$ vs.\ $80.0\%$ across $50$ trials) while achieving a $3.0{\times}\text{--}5.6{\times}$ end-to-end speedup.

In summary, our contributions are as follows:
\begin{itemize}
  \item \textbf{Large-Scale Heterogeneous Simulator RL for Generalizable Robot Use:} We show that scaling demonstration-free online RL across diverse camera geometries, dynamics, and robot embodiments improves target-domain sample efficiency, OOD transfer, and closed-loop recovery from failed actions without trajectory demonstrations.
  \item \textbf{\ruaharness{}:} We unify eight heterogeneous simulators and eleven morphologies into a native robot-interaction harness. This unified interface strengthens the 3D spatial grounding of open-weight VLMs while improving closed-loop turn efficiency. Its modular coordinate and tool-center abstraction adapts seamlessly to arbitrary robot embodiments.
  \item \textbf{\dagpo{} (Decoupled Asynchronous Group Policy Optimization):} We introduce an asynchronous group policy optimization algorithm for heterogeneous simulators, stabilizing multi-turn off-policy updates via three-policy ratio decoupling while balancing cross-simulator batch quotas and within-simulator skill frontiers.
  \item \textbf{\ruainfra{}:} We build a scalable RL training infrastructure for heterogeneous simulators featuring hybrid GPU placement, episode-granularity early slot release, and quota-driven ready-buffer backpressure under a $20\times$ closed-loop episode duration skew.
\end{itemize}

% sections/02_harness.tex — Section 2: RUA-Harness (Clear Challenge-to-Solution Flow & Clean Collision-Free Symbols)

\section{\texorpdfstring{\ruaharness{}}{RUA-Harness}: Native Robot-Interaction Interface}
\label{sec:harness}

Scaling online reinforcement learning across diverse simulators requires an agent-robot interface that resolves cold-start reward starvation and multi-turn latency without erasing underlying physical diversity.
Existing interfaces for adapting open-weight VLMs to robot control face three practical bottlenecks.
First, bare 2D end-effector interfaces force the VLM to guess metric 3D coordinates directly from raw RGB images; without depth grounding, an untuned 27B model rarely completes tasks at cold start and resorts to lengthy deliberation.
Second, demonstration-trained interfaces such as Lento~1.0~\cite{zhang2026lento} remove explicit chains of thought to maximize speed, sacrificing the diagnostic reasoning needed to explore and recover from unfamiliar failures during online RL.
Third, executing only one atomic motion per turn requires a full VLM forward pass for every waypoint in routine approach-grasp-lift sequences, inflating both interaction turns and growing visual history.

Therefore, we design \textbf{\ruaharness{}} around a clear separation of concerns: \emph{deterministic 3D projective geometry, cross-embodiment coordinate alignment, and multi-step action chunking are handled by verified native tools, freeing the VLM's chain of thought to focus on spatial verification and closed-loop failure recovery}.
Crucially, \ruaharness{} standardizes only coordinate conventions and tool schemas across eight heterogeneous simulators and eleven arm kinematic chains ($4\text{--}14$~DoF).
Underlying rendering pipelines (rasterization, ray tracing, and 2D canvas synthesis), motion-planner failure modes, and contact dynamics remain genuinely diverse (Table~\ref{tab:env_spectrum}).

\begin{table}[t]
\centering
\caption{\textbf{Heterogeneous Simulator and Physical Embodiment Spectrum.} \ruaharness{} unifies eight heterogeneous simulators spanning five simulation stacks and eleven robot morphologies, transferring zero-shot to unseen benchmarks and four physical robot platforms (\fireicon{} = active in training stage; \iceicon{} = inactive; $^{\ast}$ArkPaint provides two live RGB views plus a target reference image without depth, exposing \texttt{view\_env}, timed-waypoint \texttt{execute\_actions}, and \texttt{submit\_painting}, Appendix~\ref{app:eval_details}).}
\label{tab:env_spectrum}
\footnotesize
\setlength{\tabcolsep}{3.8pt}
\renewcommand{\arraystretch}{1.18}
\begin{tabularx}{\textwidth}{@{}L{2.30cm}L{2.30cm}X C{1.15cm}L{2.65cm}C{0.72cm}C{1.25cm}C{1.55cm}@{}}
\toprule
\multirow{2}{*}[-2.5pt]{\textbf{Simulator}} &
\multirow{2}{*}[-2.5pt]{\textbf{Sim.\ Stack}} &
\multirow{2}{*}[-2.5pt]{\textbf{Morphology \& DoF}} &
\multirow{2}{*}[-2.5pt]{\makecell[c]{\textbf{RGB-D}\\[-1pt]\textbf{Views}}} &
\multirow{2}{*}[-2.5pt]{\textbf{Controller / Planner}} &
\multirow{2}{*}[-2.5pt]{\textbf{$K_{\max}$}} &
\multicolumn{2}{c}{\textbf{Training}} \\
\cmidrule(l){7-8}
& & & & & &
$\vcenter{\hbox{\textbf{Stage 1}}}$ &
$\vcenter{\hbox{\makecell[c]{\textbf{Stage 2}\\[-1.5pt]{\tiny Diff.\ Sampler}}}}$ \\
\midrule
\groupheader{8}{Training Simulators}
\textbf{LIBERO}~\cite{liu2023libero} & MuJoCo (EGL) & $1\times$ 7-DoF Franka Panda & 2 & Cartesian impedance servo & 4 & \fireicon & \fireicon \\
\textbf{RoboLab-120}~\cite{yang2026robolab} & IsaacLab (PhysX 5 / RTX) & $1\times$ 7-DoF Franka + Robotiq 2F-85 & 2 & TCP servo + binary jaw & 4 & \fireicon & \fireicon \\
\textbf{ManiSkill 3}~\cite{tao2024maniskill3} & SAPIEN (Vulkan) & Panda, WidowX-AI, 5-DoF SO-100, Stick, $2\times$ Panda & 1--3 & Joint / Cartesian PD servo & 4 & \fireicon & \fireicon \\
\textbf{Meta-World}~\cite{yu2019metaworld} & MuJoCo (EGL) & $1\times$ Sawyer (4-DoF XYZ+jaw) & 2 & Position-only XYZ servo & 4 & \fireicon & \fireicon \\
\textbf{ArkPaint}~\cite{agentark2026} & Unity AgentArk & $1\times$ 7-DoF Panda flange + brush & $2^{\ast}$ & Timed continuous trajectory & 16 & \fireicon & \fireicon \\
\textbf{RoboTwin 2.0}~\cite{chen2025robotwin2} & SAPIEN + cuRobo~\cite{sundaralingam2023curobo} & $2\times$ 6-DoF Aloha-AgileX bimanual & 3 & Collision-free cuRobo planner & 4 & \iceicon & \fireicon \\
\textbf{RoboDojo}~\cite{robodojo2026} & Isaac Sim + cuRobo & $2\times$ 6-DoF ARX-X5 bimanual & 3 & Bimanual cuRobo planner & 4 & \iceicon & \fireicon \\
\midrule
\groupheader{8}{Zero-Shot Evaluation Benchmarks \& Physical Platforms}
\textbf{LIBERO-PRO}~\cite{zhou2025liberopro} & MuJoCo (EGL) & $1\times$ 7-DoF Franka Panda & 2 & Cartesian impedance servo & 4 & \iceicon & \iceicon \\
\textbf{RoboUniverse}~\cite{liu2026robouniverse} & Isaac Sim (Omniverse RTX) & $1\times$ 7-DoF Franka \& $2\times$ 6-DoF AgileX Piper & 2 & Bounded multi-start IK + settle & 4 & \iceicon & \iceicon \\
\textbf{Physical Robots} & Real Hardware & Single/Dual Franka FR3, Bimanual ARX X5, Single-Arm YAM & 2--3 & 10 Hz Slerp impedance / joint servo & 4 & \iceicon & \iceicon \\
\bottomrule
\end{tabularx}
\end{table}

\subsection{Embodied RUA Workflow Formulation}
\label{sec:harness_formulation}

We model closed-loop robot control across heterogeneous simulators $\mathcal{E}$ as a multi-turn partially observable Markov decision process (POMDP) over a structured tool interface.
Sampling a simulator $e \in \mathcal{E}$ and a task instance $q = (g, o_0) \sim \mathcal{D}_e$ provides a language goal $g$ and an initial multimodal observation $o_0 = (I_0, s_0)$.
Here $s_0$ is the canonical robot proprioceptive state, and $I_0 = \{(I_{0,v}^{\mathrm{rgb}}, D_{0,v})\}_{v \in \mathcal{V}_e}$ is the set of calibrated multi-view RGB-D frames across simulator $e$'s camera views $\mathcal{V}_e$, pairing each RGB image $I_{0,v}^{\mathrm{rgb}}$ with its aligned metric depth map $D_{0,v}$.
Over closed-loop interaction turns $t = 1, \dots, H$ (up to horizon limit $H_{\max}$), an episode produces a trajectory
\begin{equation}
  \tau = \Big(g,\; o_0,\; \big(z_1, u_1, o_1\big),\; \dots,\; \big(z_H, u_H, o_H\big)\Big),
  \label{eq:dual_pomdp}
\end{equation}
where $h_t = \big(g, o_0, (z_k, u_k, o_k)_{k=1}^{t-1}\big)$ denotes the full interaction history prior to turn $t$.
Because multi-camera histories grow rapidly on long-horizon tasks, a dynamic context compaction operator $\mathcal{C}$ maps $h_t$ to a bounded prompt $\tilde{h}_t = \mathcal{C}(h_t)$ whose length stays within token budget $B_{\mathrm{comp}}$.

Conditioned on $\tilde{h}_t$, the VLM policy $\piTheta(z_t, u_t \mid \tilde{h}_t)$ generates a concise reasoning trace $z_t$ and a single structured tool call $u_t$ from a disjoint \textbf{dual decision space}:
\begin{equation}
  \mathcal{U} = \Uperc \sqcup \Uact.
  \label{eq:dual_space}
\end{equation}
\textbf{Active Information Acquisition} ($u_t \in \Uperc$) performs read-only camera refreshes or 3D geometric queries on cached RGB-D frames without advancing physics, returning a spatial measurement observation $o_t$.
\textbf{Chunked Physical Actuation} ($u_t \in \Uact$) executes an ordered sequence of physical motions paired with selective post-motion camera capture, advancing physics to return an updated observation $o_t$ containing structured execution feedback, proprioception $s_t$, and requested views $I_t$.

\subsection{Cross-Simulator Coordinate and State Unification}
\label{sec:harness_layer1}

Across five simulation stacks (MuJoCo, IsaacLab, SAPIEN with and without cuRobo~\cite{sundaralingam2023curobo}, Isaac~Sim, and Unity AgentArk) and four physical robot platforms, embodiments range from Sawyer ($4$-DoF Cartesian control) and $5$-DoF SO-100 arms to $6$/$7$-DoF single-arm, bimanual, and brush manipulators (Table~\ref{tab:env_spectrum}).
Native simulators differ arbitrarily in world-axis directions, wrist-flange offsets, and gripper units, which would otherwise force a policy to memorize simulator-specific coordinate conventions.
To enable direct cross-morphology transfer, \ruaharness{} unifies coordinate frames, control points, gripper states, and execution feedback across every platform $e \in \mathcal{E}$ (Figure~\ref{fig:method}a):
\begin{enumerate}
  \item \textbf{Canonical Mounting-Base Frame:} Each simulator or robot workstation $e$ defines a rigid base transform $(R_{\mathrm{base}}, o_{\mathrm{base}}) \in \mathrm{SO}(3)\times\R^3$ and constant tool-axis alignment $R_{\mathrm{tool\_align}} \in \mathrm{SO}(3)$, mapping native world position $p^{\mathrm{world}} \in \R^3$ and rotation $R^{\mathrm{world}} \in \mathrm{SO}(3)$ into canonical robot-frame position $p^{\mathrm{can}}$ and orientation $R^{\mathrm{can}}$:
  \begin{equation}
    p^{\mathrm{can}} = R_{\mathrm{base}}^{\top}\big(p^{\mathrm{world}} - o_{\mathrm{base}}\big), \qquad R^{\mathrm{can}} = R_{\mathrm{base}}^{\top}\, R^{\mathrm{world}}\, R_{\mathrm{tool\_align}},
    \label{eq:world_canonical}
  \end{equation}
  with $+X$ forward, $+Y$ left, and $+Z$ upward against gravity. Model-facing positions and sizes are expressed uniformly in centimeters ($\mathrm{cm}$), and orientations $R^{\mathrm{can}}$ use fixed-axis $(\mathrm{roll}, \mathrm{pitch}, \mathrm{yaw})$ angles in radians with $+Z_{\mathrm{tool}}$ along the approach direction and $+X_{\mathrm{tool}}$ along finger closure. On single-arm robots, $o_{\mathrm{base}}$ is the mounting-base center; on bimanual platforms, $o_{\mathrm{base}} = \frac{1}{2}(o_L + o_R)$ is the midpoint between both arm bases so $+Y$ naturally separates left ($Y>0$) and right ($Y<0$) workspaces.
  \item \textbf{Inner-Pad Grasp-Center TCP:} Rather than controlling wrist flanges whose link lengths vary across arms, we place the tool center point (TCP) at the \emph{inner-pad contact centroid} between opposing fingers. Commanding \texttt{move\_to} to a localized 3D object coordinate positions the grasp pads directly around the target without embodiment-specific flange offsets.
\begin{algorithm}[!t]
\caption{\ruarone{} Closed-Loop Interaction Workflow}
\label{alg:harness_exec}
\small
\begin{algorithmic}[1]
\Require Robot or simulator session $e \in \mathcal{E}$, task goal and initial anchor $(g, o_0)$, turn limit $H_{\max}$, compaction budget $B_{\mathrm{comp}}$
\State Initialize history $h_1 \leftarrow (g, o_0)$, active context $\tilde{h}_1 \leftarrow h_1$, and turn retry allowance $c_{\mathrm{retry}} \leftarrow 1$
\For{turn $t = 1, \dots, H_{\max}$}
  \State Sample reasoning trace and single tool decision $(z_t, u_t) \sim \piTheta(\cdot \mid \tilde{h}_t)$ over $\mathcal{U} = \Uperc \sqcup \Uact$
  \If{single-turn token limit exceeded ($\mathrm{truncated}$)}
    \State \Return TruncatedTermination$(\text{reward} = r_{\mathrm{trunc}})$
  \ElsIf{$u_t = \varnothing$ \textbf{or} SchemaInvalid$(u_t)$}
    \If{$c_{\mathrm{retry}} > 0$}
      \State $c_{\mathrm{retry}} \leftarrow 0$;\; $o_t \leftarrow \text{ValidationFeedback}(u_t)$;\; append $(z_t, u_t, o_t)$ to $h_t$ and $\tilde{h}_t$;\; \textbf{continue}
    \Else
      \State \Return FinalizeAndGrade$(e)$
    \EndIf
  \EndIf
  \State $c_{\mathrm{retry}} \leftarrow 1$
  \If{$u_t \in \Uperc$ (\texttt{view\_env}, \texttt{segment}, or \texttt{back\_project})}
    \State Execute read-only perception over cached frames to obtain $o_t$
  \ElsIf{$u_t \in \Uact$ (\texttt{execute\_actions}$(a_{1:K}, \texttt{observe})$, or \texttt{submit\_painting} in ArkPaint)}
    \For{$k = 1, \dots, K$}
      \State $\mathrm{fb}_k \leftarrow e.\text{StepAction}(a_k)$
      \If{$e.\text{TaskSucceeded}()$} \textbf{break} \EndIf
      \If{$a_k$ is \texttt{move\_to} \textbf{and} $\mathrm{fb}_k.\text{status} \in \{\texttt{partial}, \texttt{error}\}$} \textbf{break} \EndIf
    \EndFor
    \State Form observation $o_t$ from action feedback $\mathrm{fb}_{1:k}$, updated state $s_t$, and requested \texttt{observe} views $I_t$
    \If{$e.\text{TaskSucceeded}()$} \Return FinalizeAndGrade$(e)$ \EndIf
  \EndIf
  \State Append turn $(z_t, u_t, o_t)$ to full history $h_{t+1}$ and active context $\tilde{h}_{t+1} \leftarrow \tilde{h}_t \oplus (z_t, u_t, o_t)$
  \If{$\operatorname{TokenCount}(\tilde{h}_{t+1}) > B_{\mathrm{comp}}$}
    \State Seal pre-compaction active prefix chain;\; set $\tilde{h}_{t+1} \leftarrow \mathcal{C}(h_{t+1})$ pinning $(g, o_0)$ to open new chain
  \EndIf
\EndFor
\State \Return FinalizeAndGrade$(e)$
\end{algorithmic}
\end{algorithm}
  \item \textbf{Normalized Aperture and Persistent Holding:} Gripper aperture uses $\mathrm{opening}\in[0,1]$ ($0=\text{closed}$, $1=\text{open}$) paired with physical jaw clearance feedback (\texttt{jaw\_mm}), enabling reliable empty-grasp detection. Commanded arm and gripper targets persist across turns so inactive bimanual arms hold posture against gravity.
  \item \textbf{Structured Execution Feedback:} Every physical command returns its measured post-action pose, tracking residual, and termination status (\texttt{reached}, \texttt{partial}, or \texttt{error}) in $o_t$, giving the VLM explicit physical cues to diagnose collisions, reach limits, or missed grasps.
\end{enumerate}

\subsection{Minimal 3D Geometric Perception}
\label{sec:harness_perception}

Privileged simulator object states cannot transfer to physical hardware, whereas raw RGB images lack metric depth.
\ruaharness{} bridges this gap by instantiating $\Uperc$ with explicit camera capture (\texttt{view\_env}) alongside two calibrated RGB-D perception tools across all 3D manipulation benchmarks that run identically on simulated depth buffers and physical RGB-D sensors:
\begin{itemize}
  \item \textbf{Semantic Segmentation with Direct 3D Grounding (\texttt{segment}):} Given a text \texttt{prompt} or 2D \texttt{point} on camera view $v \in \mathcal{V}_e$, \texttt{segment} queries a frozen SAM3~\cite{carion2025sam3} service to localize instance masks (\texttt{m0}, \texttt{m1}, \dots). Using calibrated camera intrinsics, camera-to-base extrinsics, and depth map $D_{t,v}$, it unprojects valid mask pixels into canonical 3D base-frame points and returns compact JSON containing 2D bounding boxes and four outlier-robust 3D surface summaries: coordinate-wise median centroid (\texttt{world\_xyz}), $95$th-percentile top surface height (\texttt{top\_z\_cm}), $5$th-to-$95$th percentile 3D extent (\texttt{size\_xyz\_cm}) in centimeters, and principal horizontal orientation (\texttt{axis\_yaw}) in radians. Returning structured 3D geometry directly in JSON avoids injecting redundant mask-overlay images into the VLM context.
  \item \textbf{Targeted RGB-D Unprojection (\texttt{back\_project}):} Given a 2D \texttt{pixel}, bounding \texttt{box}, or cached \texttt{mask\_id} with an optional height filter \texttt{z\_range\_cm}, \texttt{back\_project} unprojects the queried depth region into the same canonical 3D summary fields to inspect local grasp points, placement clearances, or support heights on demand.
\end{itemize}

\paragraph{Single-Tool Turn Discipline.}
Because initial \texttt{step=0} camera views are included in $o_0$, the policy $\piTheta$ can directly call \texttt{segment}, \texttt{back\_project}, or \texttt{execute\_actions} on turn~$1$.
Emitting exactly one tool call per turn ($u_t \in \Uperc \sqcup \Uact$) prevents blind open-loop chaining across unverified coordinates while keeping visual turn payloads compact.

\subsection{Chunked Actuation and Context Scheduling}
\label{sec:harness_chunk_context}

\paragraph{Contact-Non-Blocking Action Chunking.}
To avoid paying a VLM inference round for every elementary waypoint, \texttt{execute\_actions} in $\Uact$ dispatches an ordered chunk $a_{1:K} = (a_1, \dots, a_K)$ of $1 \le K \le K_{\max}$ primitives (\texttt{move\_to} and \texttt{set\_gripper}), paired with selective post-chunk cameras $\texttt{observe} \subseteq \mathcal{V}_e$ (Algorithm~\ref{alg:harness_exec}).
Crucially, chunk execution distinguishes kinematic motion failure from normal grasp contact: if \texttt{move\_to} terminates early with \texttt{partial} (collision or reach limit) or \texttt{error}, remaining actions halt immediately for closed-loop recovery; conversely, when \texttt{set\_gripper} closes onto an object (\texttt{partial} due to finger contact with nonzero jaw clearance), execution proceeds directly into subsequent lift motions, allowing complete four-action approach-descend-grasp-lift sequences in one turn.

\paragraph{Bounded Dynamic Context Compaction.}
Unpruned multi-camera histories $h_t$ grow linearly with episode horizon $H$, inflating KV-cache latency and exhausting model context on long tasks.
\ruaharness{} implements $\mathcal{C}$ as a lazy sliding-window scheduler triggered only when the active context exceeds $\operatorname{TokenCount}(\tilde{h}_{t+1}) > B_{\mathrm{comp}}$ (Figure~\ref{fig:method}a).
Between triggers, $\tilde{h}_t$ grows strictly by prefix append to preserve KV-cache reuse; upon triggering, $\mathcal{C}(h_{t+1})$ seals the pre-compaction active prompt as an immutable RL training chain and constructs a fresh active prefix $\tilde{h}_{t+1}$ pinning $(g, o_0)$ alongside a trailing window of recent messages, images, and reasoning traces (replayed context tokens in the new chain carry zero loss mask).

% sections/03_async_rl.tex — Section 3: DAGPO (3.1 Reward and Advantage Design -> 3.2 Asynchronous Training Objective -> 3.3 Hierarchical Heterogeneous Curriculum)

\section{\texorpdfstring{\dagpo{}}{DAGPO}: Decoupled Asynchronous Group Policy Optimization}
\label{sec:async_rl}

Building on the unified interface of Section~\ref{sec:harness}, scaling demonstration-free online RL across heterogeneous simulators $\mathcal{E}$ faces two coupled algorithmic challenges across asynchronous optimization and multi-simulator sampling.
First, because closed-loop episode durations vary by $20\times$ across physics and rendering engines, synchronous group-relative RL~\cite{shao2024deepseekmath} incurs severe straggler barriers; switching to asynchronous rollout collection removes these barriers, yet long multi-turn episodes then span multiple policy updates, introducing off-policy staleness and gradient instability.
Second, naive sampling across heterogeneous simulators fails at two levels simultaneously: across simulators, fast lightweight engines finish up to $20\times$ faster and flood first-in-first-out asynchronous batches, starving slow bimanual domains and collapsing training back toward single-domain shortcuts (Appendix~\ref{app:proof_prop1_epistemic}); within each simulator, unmastered bimanual tasks ($0\%$ success) and mastered tabletop skills ($100\%$ success) collapse to zero within-group variance and yield no gradient.

We address these challenges with \textbf{\dagpo{}} (\emph{Decoupled Asynchronous Group Policy Optimization}; Figure~\ref{fig:method}b), comprising reward and advantage design (Section~\ref{sec:rl_reward}), an asynchronous training objective with three-policy ratio decoupling (Section~\ref{sec:rl_objective}), and a hierarchical heterogeneous curriculum that balances cross-simulator batch quotas and within-simulator skill frontiers (Section~\ref{sec:rl_curriculum}).

\subsection{Reward and Advantage Design}
\label{sec:rl_reward}

\paragraph{Reward Design.}
For each sampled task $q = (g, o_0)$, we collect a group of $G$ closed-loop rollouts $\{\tau_1, \dots, \tau_G\}$.
Each rollout receives a raw physical task score $\Rtask(\tau_i) \in [0, 1]$ from the simulator, covering binary $\{0, 1\}$ completion predicates as well as continuous subgoal progress (equal to $1$ upon completion and capped at $0.5$ on incomplete episodes during RL training) and $[0, 1]$ canvas similarity scores.
To discourage verbose VLM overthinking without suppressing diagnostic recovery, given turn token count $L_{i,t}$ across turns $t = 1, \dots, H_i$, we softly penalize turns exceeding $L_{\mathrm{soft}}$ via normalized peak excess $\ell_i = \max_{1 \le t \le H_i} \clip\!\big((L_{i,t} - L_{\mathrm{soft}}) / (L_{\max} - L_{\mathrm{soft}}),\, 0,\, 1\big)$ with weight $\beta \in (0, 1]$, and assign a hard penalty $r_{\mathrm{trunc}} < 0$ if any turn truncates at $L_{\max}$ ($\mathrm{truncated}_i$, where $\Rtask(\tau_i)=0$):
\begin{equation}
  R_i = R(\tau_i) = \begin{cases}
    r_{\mathrm{trunc}}, & \text{if } \mathrm{truncated}_i, \\
    \max\!\big(0,\; \Rtask(\tau_i) - \beta \ell_i\big), & \text{otherwise.}
  \end{cases}
  \label{eq:shaped_reward}
\end{equation}
For rare turns that trigger a JSON schema retry, sign-gated turn masking zeroes that turn's gradient mask when the trajectory advantage is non-negative while retaining negative suppression on failed episodes.

\paragraph{Advantage Estimation.}
Filtering constant-reward groups on shaped returns $\{R_i\}_{i=1}^{G}$ would assign spurious positive advantages to non-truncated failures in all-zero physical failure groups ($\Rtask(\tau_i) = 0$ for all $i$) whenever a subset truncates ($R_i = r_{\mathrm{trunc}} < 0$).
We therefore discard zero-variance groups whenever all raw physical scores $\{\Rtask(\tau_i)\}_{i=1}^{G}$ are identical.
Furthermore, dividing mean-centered returns by the within-group standard deviation as in standard GRPO~\cite{shao2024deepseekmath} amplifies gradient noise when group variance is small.
Motivated by Dr.GRPO~\cite{liu2025drgrpo}, we omit standard-deviation division and compute mean-centered advantages:
\begin{equation}
  A_i = R_i - \frac{1}{G}\sum_{m=1}^{G} R_m,
  \label{eq:advantage}
\end{equation}
which are applied across all valid assistant tokens in trajectory $\tau_i$.

\subsection{Asynchronous Training Objective}
\label{sec:rl_objective}

Let $P_{\mathrm{cur}}(\mathcal{E})$ denote the cross-simulator batch distribution over active training simulators $\mathcal{E}$, and let $P_{\mathrm{front}}(\mathcal{D}_e)$ denote the within-simulator task distribution over $\mathcal{D}_e$ (Section~\ref{sec:rl_curriculum}).
\dagpo{} optimizes $\piTheta$ to maximize expected shaped return across closed-loop trajectories $\tau \sim \mathbb{P}_{\piTheta, e}(\cdot \mid q)$:
\begin{equation}
  \max_{\theta}\; \E_{e \sim P_{\mathrm{cur}}(\mathcal{E}),\; q \sim P_{\mathrm{front}}(\mathcal{D}_e),\; \tau \sim \mathbb{P}_{\piTheta, e}(\cdot \mid q)}\big[R(\tau)\big].
  \label{eq:joint_rl_obj}
\end{equation}
Under asynchronous collocated rollout collection, an in-flight multi-turn trajectory $\tau_i$ may pause across an actor weight update and resume subsequent turns on the newly synchronized snapshot, while context compaction $\mathcal{C}$ partitions $\tau_i$ into one or more sealed prefix chains $\mathcal{J}(\tau_i)$ (Section~\ref{sec:harness_chunk_context}), where chain $j \in \mathcal{J}(\tau_i)$ is a token sequence $y_j = (y_{j,1}, \dots, y_{j,|y_j|})$ with preceding multimodal context $x_{j,<t}$.
For every generated token $y_{j,t}$, let $\piBehav(y_{j,t} \mid x_{j,<t})$ denote the exact generation-time probability cached by the behavior policy snapshot that sampled that turn.
To optimize Eq.~\eqref{eq:joint_rl_obj} stably via a filtered, clipped surrogate loss over retained non-constant rollout groups, \dagpo{} combines three mechanisms:
\begin{itemize}
  \item \textbf{Staleness-Bounded Three-Policy Decoupling:} We first bound historical policy drift by evicting any rollout group whose earliest turn version lags the learner beyond a fixed staleness bound. Even within this bound, each learner step updates $\piTheta$ across multiple mini-batches, so a single PPO ratio $\piTheta / \piBehav$ conflates historical rollout lag with within-step parameter updates. Building on decoupled proximal-behavior policy optimization~\cite{hilton2022batch,yu2025rlinf}, \dagpo{} freezes a proximal anchor snapshot $\piRecomp$ in one forward pass at the start of each learner step, factoring token probability ratios into an off-policy lag ratio $w_{j,t}$ and a proximal optimization ratio $r_{j,t}(\theta)$:
  \begin{equation}
    w_{j,t} = \frac{\piRecomp(y_{j,t} \mid x_{j,<t})}{\piBehav(y_{j,t} \mid x_{j,<t})}, \qquad r_{j,t}(\theta) = \frac{\piTheta(y_{j,t} \mid x_{j,<t})}{\piRecomp(y_{j,t} \mid x_{j,<t})}.
    \label{eq:three_policy_ratios}
  \end{equation}
  \item \textbf{Bilateral Trust Gating and Importance Truncation:} Across asynchronous policy updates and compaction boundaries, severe distribution mismatch in either tail of $w_{j,t}$ ($w_{j,t} \ll 1$ or $w_{j,t} \gg 1$) injects stale gradient bias, while upward spikes inflate variance. Motivated by IcePop~\cite{ling2025ring} and IMPALA~\cite{espeholt2018impala}, we mask out severely drifted tokens outside bilateral trust band $[\rho_{\min}, \rho_{\max}]$ via $b_{j,t} = \I\big[w_{j,t} \in [\rho_{\min}, \rho_{\max}]\big]$, cap surviving importance weights at $\tilde{w}_{j,t} = \min(w_{j,t}, \Ctis)$ to form $\hat{A}_{j,t} = \tilde{w}_{j,t} A_i$, and apply asymmetric proximal clipping~\cite{schulman2017ppo,yu2025dapo} $(\epsilon_{\mathrm{low}}, \epsilon_{\mathrm{high}})$ on $r_{j,t}(\theta)$.
  \item \textbf{Pre-Filter Token Normalization:} Let $m_{j,t} \in \{0, 1\}$ mark valid assistant tokens in chain $j$, with pre-filter token count $n_j = \max(1, \sum_{t=1}^{|y_j|} m_{j,t})$ and trajectory total $N_i = \sum_{j'\in\mathcal{J}(\tau_i)} n_{j'}$. If a drifted chain has most tokens masked out by $b_{j,t}$, dividing by its \emph{post-filter} surviving token count would artificially inflate gradients on the few remaining tokens, while uniform chain averaging would over-weight compacted episodes. Over a mini-batch of $G_k$ trajectories, \dagpo{} weights chain $j$ by its length share $n_j / N_i$ and normalizes by its \emph{pre-filter} count $n_j$:
  \begin{equation}
    \mathcal{L}_{\mathrm{DAGPO}}(\theta) = -\frac{1}{G_k}\sum_{i=1}^{G_k}\sum_{j\in\mathcal{J}(\tau_i)} \frac{n_j}{N_i} \cdot \frac{1}{n_j} \sum_{t=1}^{|y_j|} m_{j,t}\, b_{j,t}\, \min\!\Big(r_{j,t}(\theta)\hat{A}_{j,t},\; \clip\!\big(r_{j,t}(\theta), 1-\epsilon_{\mathrm{low}}, 1+\epsilon_{\mathrm{high}}\big)\hat{A}_{j,t}\Big).
    \label{eq:actor_loss}
  \end{equation}
  Canceling $n_j$ bounds every surviving token's normalization coefficient at $1/(G_k N_i)$ and each trajectory's total normalization mass at $1/G_k$ (attaining equality $1/G_k$ when no tokens are gated out, while naturally attenuating drifted chains by their surviving token fraction; Appendix~\ref{app:proof_icepop_ipw} and KL telemetry in Appendix~\ref{app:dagpo_dynamics}).
\end{itemize}

\subsection{Hierarchical Heterogeneous Curriculum}
\label{sec:rl_curriculum}

To prevent fast simulators from dominating asynchronous updates while keeping task difficulty informative as the policy improves~\cite{yu2025dapo,ada2023humantimescale}, \dagpo{} regulates the simulator distribution $P_{\mathrm{cur}}(\mathcal{E})$ and within-simulator task distribution $P_{\mathrm{front}}(\mathcal{D}_e)$ across two levels (Figure~\ref{fig:overview}a and Figure~\ref{fig:method}b).

\paragraph{Two-Stage Simulator Curriculum.}
Launching coordinated bimanual tasks directly from an untuned VLM produces predominantly all-zero rollout groups that yield no gradient while occupying the slowest ray-traced workers.
Training therefore proceeds in two stages (Table~\ref{tab:env_spectrum}, right): \textbf{Stage~1} trains directly from \qwenbase{} without SFT demonstrations across five simulators focused primarily on single-arm manipulation to build reliable 3D grounding and action chunking; \textbf{Stage~2} expands to all seven training simulators by introducing coordinated bimanual manipulation tasks once foundational control is established.

\paragraph{Cross-Simulator Batch Balancing.}
Because episode completion times vary by $20\times$ across active simulators and group filtering removes different fractions of constant-score groups per domain, assembling updates in raw completion order would skew $P_{\mathrm{cur}}(\mathcal{E})$ heavily toward fast tabletop simulators and erode cross-simulator diversity (Proposition~\ref{prop:epistemic_heterogeneity}, Appendix~\ref{app:proof_prop1_epistemic}).
Instead, each update step assembles a global batch of $B_{\mathrm{step}}$ valid rollout groups by assigning each active simulator $e \in \mathcal{E}$ a minimum group quota $G_{\min}^{(e)}$ and a maximum cap $G_{\max}^{(e)}$ satisfying $\sum_{e\in\mathcal{E}} G_{\min}^{(e)} \le B_{\mathrm{step}} \le \sum_{e\in\mathcal{E}} G_{\max}^{(e)}$ (Table~\ref{tab:train_curriculum}).
Let $B_e$ denote the number of valid, non-stale groups currently buffered from simulator $e$.
An actor update triggers as soon as every active simulator reaches its minimum floor and their capped buffered groups can fill a complete batch:
\begin{equation}
  B_e \ge G_{\min}^{(e)} \quad (\forall e \in \mathcal{E}), \qquad \sum_{e \in \mathcal{E}} \min\!\big(B_e,\; G_{\max}^{(e)}\big) \ge B_{\mathrm{step}}.
  \label{eq:quota_trigger}
\end{equation}
Upon triggering, batch assembly first draws the earliest $G_{\min}^{(e)}$ groups from each simulator to guarantee minimum domain representation, and then fills the remaining $B_{\mathrm{step}} - \sum_{e\in\mathcal{E}} G_{\min}^{(e)}$ slots in arrival order without exceeding any simulator's cap $G_{\max}^{(e)}$.

\paragraph{Frontier Difficulty Sampling.}
Within each simulator ($P_{\mathrm{front}}(\mathcal{D}_e)$), Stage~1 samples tasks uniformly, whereas Stage~2 activates frontier difficulty sampling over skill buckets $b \in \mathcal{B}_e$ so mastered tabletop tasks do not flood batches with all-success zero-variance groups (Section~\ref{sec:exp_scaling}).
For each skill bucket $b$, the sampler tracks two online statistics: $\hat{p}_b \in [0, 1]$, the exponential moving average of task success rate, and $z_b \in \{0, 1, 2, \dots\}$, the number of consecutive all-zero rollout groups observed.
Buckets inside the active learning band $[p_{\mathrm{low}}, p_{\mathrm{high}}]$ receive full weight $1$; mastered buckets ($\hat{p}_b > p_{\mathrm{high}}$) are down-weighted to $w_{\mathrm{mast}} \in (0, 1)$; and unmastered buckets ($\hat{p}_b < p_{\mathrm{low}}$) receive exploration weight $w_{\mathrm{exp}} \in (0, 1)$, backing off to $w_{\mathrm{cold}} \in (0, w_{\mathrm{exp}})$ once consecutive all-zero groups reach $z_b \ge z_{\min}$:
\begin{equation}
  w_b = \begin{cases}
    1, & \text{if } \hat{p}_b \in [p_{\mathrm{low}}, p_{\mathrm{high}}] \quad \text{(active learning frontier)}, \\
    w_{\mathrm{exp}}, & \text{else if } \hat{p}_b < p_{\mathrm{low}} \text{ and } z_b < z_{\min} \quad \text{(unmastered exploration)}, \\
    w_{\mathrm{cold}}, & \text{else if } \hat{p}_b < p_{\mathrm{low}} \text{ and } z_b \ge z_{\min} \quad \text{(cold-zero backoff)}, \\
    w_{\mathrm{mast}}, & \text{if } \hat{p}_b > p_{\mathrm{high}} \quad \text{(mastered retention)}.
  \end{cases}
  \label{eq:frontier_sampler}
\end{equation}
Simulator $e$ then samples skill bucket $b \in \mathcal{B}_e$ with normalized probability $q_b = w_b / \sum_{b'\in\mathcal{B}_e} w_{b'}$.
Keeping a strictly positive floor $w_b \ge w_{\mathrm{cold}} > 0$ preserves exploration on hard tasks while enabling asymptotically consistent online population monitoring via self-normalized inverse-probability weighting without entering the actor gradient (Appendices~\ref{app:dagpo_dynamics} and~\ref{app:proof_icepop_ipw}).

% sections/04_hybrid_infra.tex — Section 4: RUA-Infra (Semantics-Preserving Hybrid GPU Placement & Non-Blocking Backpressure Execution)

\section{\texorpdfstring{\ruainfra{}}{RUA-Infra}: Scalable RL Infrastructure for Heterogeneous Simulators}
\label{sec:infra}

Executing \dagpo{}'s asynchronous multi-simulator updates and quota-balanced batches (Section~\ref{sec:async_rl}) across seven concurrent simulation stacks poses two systems bottlenecks beyond digital agent RL~\cite{zhang2025agentrl}:
(i)~stateful GPU physics and ray-tracing workers must run alongside rollout serving ($\piBehav$) and actor training ($\piTheta$) despite orders-of-magnitude disparities in per-worker VRAM footprint; and
(ii)~a $20\times$ median end-to-end episode duration skew across simulators (Table~\ref{tab:runtime_skew}, Appendix~\ref{app:training_details}) causes severe worker-slot idling inside rollout groups and rollout-inference starvation for slow bimanual pools.
Built upon \rlinf{}~\cite{yu2025rlinf} and \rpent{}, \textbf{\ruainfra{}} (Figure~\ref{fig:method}c; Appendix~\ref{app:training_details}) provides a scalable RL training infrastructure for heterogeneous simulators, resolving these hardware bottlenecks without altering \dagpo{}'s gradient or sampling semantics through hybrid GPU placement and non-blocking backpressure flow control.

\subsection{Hybrid Placement and Runtime Isolation}
\label{sec:infra_isolation}

Stateful GPU simulators retain persistent scene graphs, ray-tracing acceleration structures, and rendering contexts across turns, whereas VLM serving and training engines require contiguous high-bandwidth VRAM for batched tensor execution.
Placing physics simulators on the same GPUs as VLM engines causes severe memory contention, while splitting RL GPUs into static actor-only and rollout-only partitions leaves hardware underutilized as episode lengths and simulator mixtures shift across stages~\cite{sheng2024hybridflow,yu2025rlinf}.

\ruainfra{} resolves this tension with a \textbf{hybrid GPU placement architecture} aligned with statefulness boundaries (Figure~\ref{fig:method}c):
\begin{itemize}
  \item \textbf{Collocated Actor and Rollout GPUs:} Following collocated hybrid-engine execution~\cite{sheng2024hybridflow,yu2025rlinf}, dedicated RL nodes time-share one unified GPU pool between rollout serving and actor updates via pause-and-resume scheduling. Once Section~\ref{sec:rl_curriculum}'s quota conditions are met, the runner pauses generation without waiting for slower in-flight episodes, offloads rollout states, updates $\piTheta$, synchronizes updated weights locally, and resumes paused episodes on the new snapshot while preserving each prior turn's cached behavior log-probabilities under Section~\ref{sec:rl_objective}'s per-token off-policy correction. With only $2.1\%$ phase-transition overhead (Appendix~\ref{app:training_details}), every RL GPU serves both generation and training at high utilization without synchronous straggler barriers or cross-node weight transfers.
  \item \textbf{Disaggregated Runtime-Isolated Simulator GPUs:} Dedicated simulation nodes remain spatially disaggregated from RL nodes so persistent physics workers stay warm across policy updates without scene reloads. Within simulation nodes, heavy PhysX~5 ray-traced pools (\texttt{RoboLab-120} in IsaacLab and \texttt{RoboDojo} in Isaac~Sim) occupy dedicated GPUs, while the five lighter manipulation pools share remaining simulation GPUs alongside cuRobo~\cite{sundaralingam2023curobo} and frozen SAM3~\cite{carion2025sam3} under live VRAM admission control and periodic worker recycling.
\end{itemize}

\subsection{Non-Blocking Execution and Backpressure}
\label{sec:infra_flow}

To supply Section~\ref{sec:rl_curriculum}'s per-simulator batch quotas $[G_{\min}^{(e)}, G_{\max}^{(e)}]$ at high throughput under a $20\times$ episode duration skew, \ruainfra{} eliminates both \emph{intra-group tail holding} (finished episodes holding simulator slots idle while waiting for slow group siblings) and \emph{fast-pool inference monopolization} (fast tabletop pools consuming VLM rollout bandwidth after already filling their quota):
\begin{enumerate}
  \item \textbf{Clean-Trajectory Early Slot Release:} Conventional group scheduling releases simulator capacity at \emph{group granularity}, holding all $G$ worker slots until the slowest rollout in the group finishes. Instead, \ruainfra{} releases capacity at \emph{episode granularity}: as soon as any individual episode finishes cleanly without schema retries, it immediately grades its reward, closes its simulator session, and returns that worker slot to the pool while sibling episodes continue running, freeing $35.7\%$ of in-flight slots ahead of group stragglers so $G$ freed slots across groups immediately launch a new rollout group.
  \item \textbf{Quota-Driven Ready-Buffer Backpressure:} The rollout dispatcher prioritizes simulator pools whose buffered valid groups $B_e$ remain below their target floor $G_{\min}^{(e)}$. Once a fast pool accumulates $B_e \ge \lceil 1.3\, G_{\max}^{(e)} \rceil$ ready groups, \ruainfra{} pauses new surplus launches for pool $e$ while allowing already in-flight episodes to finish. Throttling saturated fast pools redirects VLM rollout serving bandwidth to slower ray-traced bimanual pools so they reach $G_{\min}^{(e)}$ rapidly while preventing fast pools from hoarding stale trajectories.
\end{enumerate}

% sections/05_experiments.tex — Section 5: Experiments (Streamlined, Crisp Captions, Restrained Bolding, Conclusion-Driven Prose, paper-v10)

\section{Experiments}
\label{sec:experiments}

We conduct extensive experiments across nine simulation benchmarks, controlled simulator-scaling studies, closed-loop efficiency analyses, general multimodal and reasoning benchmarks, zero-shot physical robot deployments, and emergent manipulation behaviors to evaluate \ruarone{}.
Section~\ref{sec:exp_setup} describes our training setup, simulation evaluation benchmarks, and baseline methods.
Our empirical study addresses six core questions:
\begin{itemize}
  \item \textbf{How does demonstration-free \ruarone{} compare against existing open-weight robot-use agents and proprietary frontier models?} Section~\ref{sec:exp_main} compares \ruarone{} against untuned \qwenbase{}, trajectory-supervised Lento~1.0, and proprietary cloud planning across nine simulation benchmarks.
  \item \textbf{How does scaling online RL across heterogeneous simulators improve generalization?} Section~\ref{sec:exp_scaling} examines how increasing simulator diversity curbs OOD drops, accelerates target-domain sample efficiency, and strengthens closed-loop error recovery.
  \item \textbf{How do \ruaharness{} and \dagpo{} improve inference efficiency and OOD test-time scaling?} Section~\ref{sec:exp_behavior_system} analyzes adaptive reasoning compression, four-action chunking, and expanded test-time interaction scaling.
  \item \textbf{Does pure embodied RL preserve general multimodal and reasoning capabilities?} Section~\ref{sec:exp_general} compares the base model, Lento~1.0, and \ruarone{} on seven general benchmarks.
  \item \textbf{Can simulation-trained \ruarone{} transfer zero-shot to diverse physical robots?} Section~\ref{sec:exp_real} evaluates direct sim-to-real deployment across four single- and dual-arm robot platforms.
  \item \textbf{Can reusable manipulation strategies emerge through demonstration-free RL?} Section~\ref{sec:exp_adaptive_grasping} analyzes how outcome-driven RL enables \ruarone{} to discover reusable side-grasping strategies for upright objects, transferring seamlessly across single- and dual-arm manipulation.
\end{itemize}

\subsection{Experimental Setup}
\label{sec:exp_setup}

\textbf{Training.}
We post-train \ruarone{} directly from \qwenbase{}~\cite{qwen2026qwen38} via \dagpo{} without any SFT trajectory demonstrations.
Both stages use a constant learning rate of $1.0\times 10^{-6}$, rollout group size $G=8$, global batch size $B_{\mathrm{step}}=128$ valid groups ($1{,}024$ post-filter episodes per step), a $40$-turn default closed-loop horizon ($60$ turns in RoboDojo and $80$ turns in ArkPaint), soft single-turn length threshold $L_{\mathrm{soft}}=3{,}072$ ($\beta=0.15$) with hard truncation penalty $r_{\mathrm{trunc}}=-0.1$ at $L_{\max}=8{,}192$, and $48\text{k}$-token dynamic context compaction.
Training proceeds in two sequential stages (Figure~\ref{fig:overview}a): Stage~1 (Steps~$1\text{--}\stepsSOne{}$) builds foundational 3D grounding across five single-arm-centric and brushwork simulators (LIBERO, RoboLab-120, ManiSkill~3, Meta-World, and ArkPaint), and Stage~2 (Steps~$66\text{--}\stepsSTwo{}$) continues directly from Stage~1 across all seven training simulators by adding bimanual RoboTwin~2.0 and RoboDojo under frontier difficulty band $[0.10, 0.85]$.

\textbf{Simulation Evaluation.}
We evaluate all unified-suite models under an identical closed-loop deployment protocol across nine simulation benchmarks:
(1)~LIBERO~\cite{liu2023libero} (single-arm Franka Panda),
(2)~RoboTwin~2.0~\cite{chen2025robotwin2} (bimanual Aloha-AgileX),
(3)~RoboDojo~\cite{robodojo2026} (bimanual ARX-X5),
(4)~RoboLab-120~\cite{yang2026robolab} (single-arm Franka with Robotiq~2F-85),
(5)~Meta-World~\cite{yu2019metaworld} (single-arm Sawyer),
(6)~ManiSkill~3~\cite{tao2024maniskill3} (multi-morphology single- and dual-arm manipulators),
(7)~ArkPaint (continuous brushwork painting on Unity AgentArk~\cite{agentark2026} with a single-arm Panda brush and two live RGB views),
(8)~LIBERO-PRO~\cite{zhou2025liberopro} (four-axis OOD perturbation suite on Franka Panda), and
(9)~RoboUniverse~\cite{liu2026robouniverse} (unseen OpenUSD benchmark spanning single-arm Franka and unseen bimanual AgileX Piper).
Detailed decoding parameters, task splits, and evaluation seeds appear in Appendix~\ref{app:eval_details}.

\begin{table}[h]
\centering
\caption{\textbf{Main Simulation Results Across Nine Benchmarks.} We report task success rates (\%) for eight manipulation benchmarks and mean canvas visual similarity ($0\text{--}100$) for \textbf{ArkPaint}. \emph{Avg.} averages all nine benchmarks, and \emph{Post-Train} lists demonstration counts and RL training steps. Shaded cells denote out-of-distribution benchmarks unseen during each model's training.}
\label{tab:main_sim}
\scriptsize
\setlength{\tabcolsep}{2.65pt}
{\setlength{\aboverulesep}{0pt}\setlength{\belowrulesep}{0pt}\renewcommand{\arraystretch}{1.30}%
\begin{tabularx}{\textwidth}{@{}l@{\hspace{5.5pt}}>{\raggedright\arraybackslash}Xcccccccccc}
\toprule
\textbf{Method} & \textbf{Post-Train} & \textbf{Avg.} & \textbf{LIBERO} & \textbf{RoboTwin} & \textbf{RoboDojo} & \textbf{RoboLab} & \textbf{MetaW.} & \textbf{ManiSk.} & \textbf{ArkPaint} & \textbf{LIB-PRO} & \textbf{RoboUniv.} \\
\midrule
\multicolumn{12}{@{}l}{\textbf{\color{ruaPurpleDark}Baselines}} \\
\textcolor{ruaMuted}{GPT-6 Astra$^{\dagger}$} & \textcolor{ruaMuted}{\na} & \textcolor{ruaMuted}{74.7} & \oursbg \textcolor{ruaMuted}{94.0} & \oursbg \textcolor{ruaMuted}{78.0} & \oursbg \textcolor{ruaMuted}{39.5} & \oursbg \textcolor{ruaMuted}{77.9} & \oursbg \textcolor{ruaMuted}{92.0} & \oursbg \textcolor{ruaMuted}{80.5} & \oursbg \textcolor{ruaMuted}{54.3} & \oursbg \textcolor{ruaMuted}{92.9} & \oursbg \textcolor{ruaMuted}{63.0} \\
Lento 1.0 (27B) & SFT (6.6k) & 43.5 & 85.4 & \textbf{64.0} & \oursbg $9.5^{\ast}$ & \oursbg 63.3 & \oursbg $36.4^{\ast}$ & \oursbg $33.2^{\ast}$ & \oursbg $9.2^{\ast}$ & \oursbg 81.3 & \oursbg $9.5^{\ast}$ \\
\midrule
\multicolumn{12}{@{}l}{\textbf{\color{ruaPurpleDark}\ruaharness{} \& \ruarone{}}} \\
Qwen3.8 (27B, \ruaharness{}) & Base & 19.7 & \oursbg 13.0 & \oursbg 26.1 & \oursbg 3.0 & \oursbg 25.4 & \oursbg 18.2 & \oursbg 40.0 & \oursbg 25.7 & \oursbg 15.0 & \oursbg 10.5 \\
\ruarone{} [Stage 1] & RL (\stepsSOne{}) & 52.2 & 78.5 & \oursbg 47.0 & \oursbg 12.2 & 65.0 & 68.2 & 63.6 & 37.9 & \oursbg 73.2 & \oursbg 24.0 \\
\textbf{\ruarone{} [Stage 2]} & \textbf{RL (\stepsSTwo{})} & \textbf{57.3} & \textbf{89.0} & 60.2 & \textbf{13.7} & \textbf{66.7} & \textbf{69.6} & \textbf{64.5} & \textbf{42.0} & \oursbg \textbf{83.8} & \oursbg \textbf{26.5} \\
\bottomrule
\end{tabularx}}%
\vspace{2pt}
{\scriptsize \raggedright \textit{Notes.} $^{\dagger}$Closed-source cloud model evaluated under \ruaharness{} (excluded from open-weight bolding). $^{\ast}$Evaluated by us using Lento~1.0's native interface and perception stack; unmarked baseline scores reuse official published results (evaluation protocols in Appendix~\ref{app:eval_details}; cross-protocol comparisons with additional RUA systems in Appendix~\ref{app:cross_protocol}).\par}
\end{table}

\textbf{Baselines.}
We compare \ruarone{} against protocol-aligned baselines across three reference points:
(1)~untuned \qwenbase{} evaluated under the identical \ruaharness{} interface, isolating the cold-start capability provided by \ruaharness{} and the gains of Stage~1 and Stage~2 online RL;
(2)~open-weight trajectory-supervised RUA Lento~1.0~\cite{zhang2026lento} ($6.6\text{k}$ SFT trajectories); and
(3)~proprietary cloud frontier model GPT-6~Astra~\cite{openai2026astra} run under \ruaharness{} as an upper-bound planner reference.
Table~\ref{tab:main_sim} reuses official published scores on benchmarks evaluated in Lento~1.0's paper and marks our single-pass evaluations under its native interface and perception stack on the remaining benchmarks with an asterisk (full protocols, tasks, and seeds in Appendix~\ref{app:eval_details}; cross-protocol comparisons with additional RUA systems adopting different low-level controller and step-budget conventions appear in Appendix~\ref{app:cross_protocol}).

\begin{figure}[!t]
  \centering
  \includegraphics[width=\textwidth]{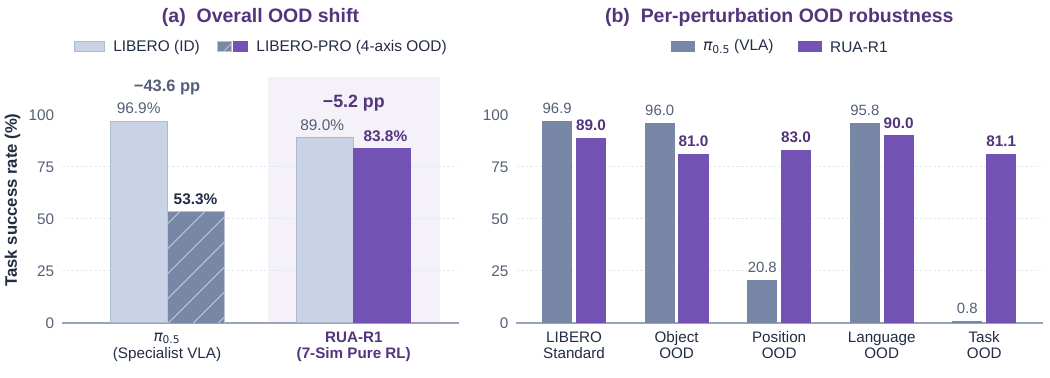}
  \caption{\textbf{Zero-Shot Four-Axis OOD Generalization from Standard LIBERO to LIBERO-PRO.}
  We compare \ruarone{} against specialist VLA \pizero{} across standard in-domain LIBERO and all four unseen OOD perturbation dimensions of LIBERO-PRO.
  \textbf{(a)} Overall in-domain LIBERO versus zero-shot LIBERO-PRO task success and within-policy OOD shift.
  \textbf{(b)} Per-perturbation robustness across standard LIBERO and Object, Position, Language, and Task OOD perturbations.}
  \label{fig:scaling_laws}
\end{figure}

\subsection{Main Simulation Results}
\label{sec:exp_main}

Table~\ref{tab:main_sim} summarizes evaluation results across all nine simulation benchmarks.
Most decisively, on \textbf{RoboUniverse}, an unseen OpenUSD benchmark with an unseen AgileX Piper embodiment excluded from both training stages, two-stage online RL without demonstrations lifts zero-shot success consistently from $10.5\%$ (\qwenbase{} under \ruaharness{}) to $24.0\%$ in Stage~1 ($+13.5\text{ pp}$) and $\mathbf{26.5\%}$ in Stage~2 ($+16.0\text{ pp}$), raising single-arm Franka manipulation from $16.0\%$ to $36.0\%$ in Stage~1 while Stage~2's bimanual expansion further lifts unseen bimanual AgileX coordination across $5.0\% \to 12.0\% \to 17.0\%$ (Appendix~\ref{app:extended_results}).
A parallel monotonic progression holds on zero-shot four-axis LIBERO-PRO ($15.0\% \to 73.2\% \to \mathbf{83.8\%}$, a $-5.2\text{ pp}$ shift from in-pool in-domain LIBERO at $\mathbf{89.0\%}$).
Compared with specialist VLA \pizero{} ($-43.6\text{ pp}$, $96.9\% \to 53.3\%$) across all four unseen perturbation axes (Figure~\ref{fig:scaling_laws}), \ruarone{} ($-5.2\text{ pp}$) avoids \pizero{}'s collapse under Position swaps ($83.0\%$ vs.\ $20.8\%$) and Task re-composition ($81.1\%$ vs.\ $0.8\%$), maintaining $81.0\%\text{--}90.0\%$ accuracy across every perturbation dimension.
Across all nine simulation benchmarks, \ruarone{} climbs from $19.7\%$ on untuned \qwenbase{} to $52.2\%$ in Stage~1 ($+32.5\text{ pp}$) and $\mathbf{57.3\%}$ in Stage~2 ($\mathbf{+37.6\text{ pp}}$ over Base), surpassing trajectory-supervised Lento~1.0 by $\mathbf{+13.8\text{ pp}}$ ($43.5\%$) without demonstrations and ranking first among the open-weight models in Table~\ref{tab:main_sim} on eight of the nine benchmarks.

Table~\ref{tab:main_sim} and Figure~\ref{fig:methodology_roadmap} (Axis~I) also highlight the cold-start foundation provided by \ruaharness{}.
Equipped with calibrated RGB-D unprojection, frozen SAM3 segmentation, and canonical base frames, untuned \qwenbase{} achieves a $19.7\%$ zero-shot average across all nine benchmarks ($13.0\%\text{--}40.0\%$ across tabletop, multi-morphology, bimanual, and brushwork domains), supplying non-trivial initial task completions and informative group reward variance to bootstrap demonstration-free online RL across diverse embodiments.

\ruafinding{1}{Equipped with \ruaharness{}, untuned \qwenbase{} reaches a $19.7\%$ zero-shot cold-start average across nine benchmarks to seed online exploration, from which two-stage heterogeneous RL climbs to $52.2\%$ in Stage~1 and $57.3\%$ in Stage~2, surpassing trajectory-supervised Lento~1.0 ($43.5\%$) without demonstrations and consistently improving zero-shot transfer on unseen RoboUniverse ($10.5\% \to 24.0\% \to 26.5\%$).}

\subsection{Heterogeneous Simulator Scaling}
\label{sec:exp_scaling}

\begin{table}[!htbp]
\centering
\caption{\textbf{Four-Axis Physical Heterogeneity and Realized Target-Domain Batch Allocation.} Simulator-scaling regimes hold global post-filter batch size fixed and share identical \texttt{LIBERO Spatial/Object/Goal} training instances; columns report distinct simulation stacks, robot arm morphologies, distinct tasks, total training scene instances, and mean realized steady-state \texttt{LIBERO} batch share.}
\label{tab:scaling_axes}
\footnotesize
\setlength{\tabcolsep}{5.2pt}
\renewcommand{\arraystretch}{1.17}
\begin{tabularx}{\textwidth}{@{}L{4.78cm}YYYYY@{}}
\toprule
\textbf{Scaling Regime} & \textbf{Sim.\ Stacks} & \textbf{Morphologies} & \textbf{Tasks} & \textbf{Training Scenes} & \textbf{\texttt{LIBERO} Share (\%)} \\
\midrule
1-Sim (\texttt{LIBERO-Only}) & 1 & 1 & 30 & 1,500 & 100.0 \\
2-Sim (\texttt{LIBERO + RoboDojo-2Tasks}) & 2 & 2 & 32 & 1,818 & 63.8 \\
5-Sim & 4 & 8 & 218 & 7,650 & 36.9 \\
\oursrow \textbf{7-Sim (\ruarone{})} & \textbf{5} & \textbf{10} & \textbf{332} & \textbf{13,890} & \textbf{32.3} \\
\bottomrule
\end{tabularx}
\end{table}

\begin{figure}[!t]
  \centering
  \includegraphics[width=\textwidth]{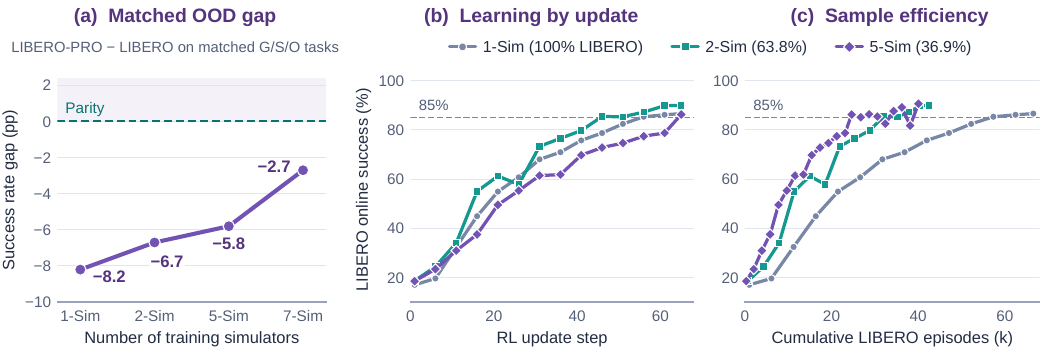}
  \caption{\textbf{Controlled Heterogeneous Simulator Scaling and Target-Domain Sample Efficiency.}
  \textbf{(a)} Matched-suite OOD generalization gap (\texttt{LIB-PRO G/S/O} minus \texttt{LIB ID G/S/O}; \texttt{5-Sim} plotted at matched target-domain experience, $104$ steps).
  \textbf{(b)} \texttt{LIBERO} training success rate versus global RL update steps.
  \textbf{(c)} \texttt{LIBERO} training success rate versus cumulative post-filter \texttt{LIBERO} episodes entering actor updates.}
  \label{fig:env_scaling_empirical}
\end{figure}

\paragraph{Controlled Scaling Protocol.}
We first examine how expanding simulator diversity affects target-domain sample efficiency and OOD transfer across \texttt{1-Sim} (\texttt{LIBERO-Only}), \texttt{2-Sim} (\texttt{LIBERO + RoboDojo-2Tasks}), and \texttt{5-Sim}, and then evaluate how our Stage~2 curriculum (\texttt{7-Sim}, \ruarone{}) extends generalization beyond fixed-pool uniform training (Figure~\ref{fig:methodology_roadmap}, Axis~II).
All trained tiers share the exact same $1{,}500$ \texttt{LIBERO Spatial/Object/Goal} training scenes (excluding \texttt{LIB-10} from both in-pool ID and zero-shot OOD metrics in Table~\ref{tab:env_scaling} to eliminate suite-addition confounding on the evaluation side), while \texttt{1-Sim}, \texttt{2-Sim}, and \texttt{5-Sim} further hold fixed zero-SFT initialization from \qwenbase{}, identical \ruaharness{} tools, global batch size $B_{\mathrm{step}}=128$, and uniform task sampling as \texttt{LIBERO}'s steady-state batch share shrinks across $100.0\% \to 63.8\% \to 36.9\%$ (Table~\ref{tab:scaling_axes}).
To separate fixed global updates from matched target-domain experience, Table~\ref{tab:env_scaling} reports \texttt{5-Sim} at three checkpoints: $65$ steps (\ruarone{} [Stage~1], matching the global step count of \texttt{1-Sim} and \texttt{2-Sim} while consuming $2.7\times$ fewer \texttt{LIBERO} episodes, $24.7\text{k}$ vs.\ $66.6\text{k}$), $104$ steps (matching \texttt{2-Sim}'s target-domain \texttt{LIBERO} experience at $39.3\text{k}$ vs.\ $42.5\text{k}$ episodes, $41\%$ below \texttt{1-Sim}), and $130$ steps ($2\times$ uniform Stage~1 continuation; full four-suite breakdowns appear in Appendix~\ref{app:extended_results}, Table~\ref{tab:app_libero_scaling}).
As shown in Table~\ref{tab:env_scaling} and Figure~\ref{fig:env_scaling_empirical}(a), single-simulator \texttt{1-Sim (65 steps)} suffers a $-8.2\text{ pp}$ OOD drop on zero-shot perturbed \texttt{LIB-PRO G/S/O} ($85.1\%$ vs.\ $93.3\%$).
Adding $2$ tasks from a second simulator (\texttt{2-Sim}, $65$ steps) cuts \texttt{LIBERO}'s batch share by $36.2\text{ pp}$ ($100.0\% \to 63.8\%$), yet narrows the matched OOD gap to $-6.7\text{ pp}$ and lifts \texttt{LIB-PRO G/S/O} to $86.6\%$ at the same $93.3\%$ ID accuracy.
At $65$ steps, \texttt{5-Sim (65 steps)} sees only $24.7\text{k}$ \texttt{LIBERO} episodes, yet already reaches $84.9\%$ on \texttt{LIB-PRO G/S/O}, narrows the matched OOD gap to $-7.8\text{ pp}$ (vs.\ $-8.2\text{ pp}$ on \texttt{1-Sim}), and lifts empty-grasp recovery monotonically ($59.3\% \to 62.6\% \to 67.3\%$; Appendix~\ref{sec:disc_patterns}).
Once \texttt{5-Sim} reaches comparable target-domain experience at $104$ steps ($39.3\text{k}$ \texttt{LIBERO} episodes across $4$ simulation stacks and $8$ morphologies), \texttt{LIB-PRO G/S/O} climbs to $89.5\%$ and the matched OOD gap narrows to $-5.8\text{ pp}$.

\begin{table}[t]
\centering
\caption{\textbf{Heterogeneous Simulator Scaling on Matched In-Domain and OOD Suites.} Task success rate (\%) across the three shared in-pool training suites (\textbf{LIB ID G/S/O}: \texttt{Spatial}, \texttt{Object}, and \texttt{Goal}, $150$ episodes), their strictly unseen four-perturbation counterparts (\textbf{LIB-PRO G/S/O}, $590$ episodes), cumulative post-filter \textbf{\texttt{LIBERO} Eps} entering actor updates, and within-policy generalization shift (\textbf{OOD Gap}, $\Delta\text{ pp}$).}
\label{tab:env_scaling}
\footnotesize
\setlength{\tabcolsep}{4.3pt}
\renewcommand{\arraystretch}{1.18}
\begin{tabularx}{\textwidth}{@{}L{4.65cm}cccYYc@{}}
\toprule
\textbf{Training Configuration} & \textbf{Sims} & \textbf{Steps} & \textbf{\texttt{LIBERO} Eps} & \textbf{LIB ID G/S/O} & \textbf{LIB-PRO G/S/O} & \textbf{OOD Gap ($\Delta\text{ pp}$)} \\
\midrule
\qwenbase{} Base & 0 & 0 & 0 & 17.3 & 18.3 & $+$1.0 \\
1-Sim (LIBERO-Only) & 1 & 65 & 66.6k & 93.3 & 85.1 & $-$8.2 \\
2-Sim (LIBERO + RoboDojo-2Tasks) & 2 & 65 & 42.5k & 93.3 & 86.6 & $-$6.7 \\
5-Sim (\ruarone{} [Stage 1]) & 5 & 65 & 24.7k & 92.7 & 84.9 & $-$7.8 \\
5-Sim (104 steps) & 5 & 104 & 39.3k & 95.3 & 89.5 & $-$5.8 \\
5-Sim (130 steps) & 5 & 130 & 49.1k & \textbf{98.7} & 89.7 & $-$9.0 \\
\oursrow \textbf{7-Sim (\ruarone{})} & \textbf{7} & \textbf{\stepsSTwo{}} & \textbf{69.3k$^{\ast}$} & 93.3 & \textbf{90.7} & \textbf{$-$2.7} \\
\bottomrule
\end{tabularx}
\vspace{2pt}
{\scriptsize \raggedright \textit{Notes:} \texttt{RoboDojo-2Tasks} selects two foundational bimanual tasks (\texttt{general\_pickup} and \texttt{align\_blocks}). $^{\ast}$Stage~2 (\texttt{7-Sim}) additionally includes standard \texttt{LIB-10} and frontier difficulty sampling within its \texttt{LIBERO} batch share (full four-suite breakdowns in Table~\ref{tab:app_libero_scaling}).\par}
\end{table}

\paragraph{Sample Efficiency and Curriculum Progression.}
Figure~\ref{fig:env_scaling_empirical}(b--c) tracks pre-filter online \texttt{LIBERO} rollout accuracy ($5$-step trailing mean) to test whether multi-simulator OOD gains merely reflect extra target-domain data.
Plotted against global update steps at fixed batch size $B_{\mathrm{step}}=128$ (Figure~\ref{fig:env_scaling_empirical}b), \texttt{2-Sim} crosses $85\%$ online \texttt{LIBERO} accuracy at Step~$46$, $10$ steps earlier than \texttt{1-Sim} (Step~$56$), despite allocating $36.2\%$ of every batch to \texttt{RoboDojo}.
Plotted against cumulative post-filter \texttt{LIBERO} episodes entering gradient updates (Figure~\ref{fig:env_scaling_empirical}c), target-domain learning curves steepen monotonically from \texttt{1-Sim} to \texttt{2-Sim} and \texttt{5-Sim}: around $25\text{k}$ \texttt{LIBERO} episodes, accuracy rises from $60.7\%$ (\texttt{1-Sim}) to $76.5\%$ (\texttt{2-Sim}) and $\mathbf{86.2\%}$ (\texttt{5-Sim} at Step~$65$, $24.7\text{k}$ \texttt{LIBERO} episodes out of $66.6\text{k}$ total five-simulator episodes), cutting the effective post-filter \texttt{LIBERO} episodes needed to reach $85\%$ by $\mathbf{2.3\times}$ ($57.3\text{k} \to 24.7\text{k}$).
Conversely, continuing uniform RL updates on the fixed \texttt{5-Sim} pool from Step~$104$ to \texttt{5-Sim (130 steps)} (Table~\ref{tab:env_scaling} and hatched bar in Figure~\ref{fig:methodology_roadmap}, Axis~II) drives overall zero-variance group drops to a peak $10$-step bin mean of $62.7\%$ on Steps~$111\text{--}120$ ($60.8\%$ on Steps~$121\text{--}130$, with \texttt{LIBERO} all-success drops reaching $67.2\%$ on Steps~$101\text{--}110$; Appendix~\ref{app:dagpo_dynamics}): extra uniform updates push in-pool \texttt{LIB ID G/S/O} from $95.3\%$ to $98.7\%$ while zero-shot \texttt{LIB-PRO G/S/O} stalls ($89.5\% \to 89.7\%$, full \texttt{LIBERO-PRO} $76.8\% \to 78.8\%$), re-widening the matched OOD gap to $-9.0\text{ pp}$.
Stage~2 (\texttt{7-Sim}, \ruarone{}) overcomes this fixed-pool saturation through a joint curriculum expansion across Steps~$66\text{--}200$ (adding bimanual domains across $13{,}890$ scenarios at $32.3\%$ \texttt{LIBERO} batch share, introducing standard \texttt{LIB-10} long-horizon tasks, and activating hierarchical frontier difficulty sampling), which holds zero-variance drops to $33.1\%\text{--}38.7\%$.
Together, this Stage~2 recipe curbs in-pool ID overfitting ($93.3\%$ on \texttt{LIB ID G/S/O}) while lifting shared \texttt{LIB-PRO G/S/O} to $\mathbf{90.7\%}$ ($\mathbf{-2.7\text{ pp}}$ matched gap, a $68\%$ reduction relative to \texttt{1-Sim}'s $-8.2\text{ pp}$), drives full four-suite zero-shot \texttt{LIBERO-PRO} to $\mathbf{83.8\%}$ primarily via zero-shot transfer to unseen \texttt{LIB-10} perturbations ($45.3\% \to 62.6\%$), and improves zero-shot transfer on unseen bimanual \texttt{RoboUniverse} ($12.0\% \to 17.0\%$).

\begin{table}[!htbp]
\centering
\caption{\textbf{Action Chunking and Reasoning Compression at Matched Update Budget on OOD LIBERO-PRO.} All trained policies run under an identical $65$-step update budget from \qwenbase{} Base. \emph{\texttt{LIBERO} Eps}: cumulative post-filter \texttt{LIBERO} episodes entering actor updates; \emph{4-Act (\%)}: share of \texttt{execute\_actions} calls dispatching a full four-action chunk; \emph{Act / Call}: mean actions dispatched per \texttt{execute\_actions} call; \emph{Tok / Turn} and \emph{Tok / Ep.}: mean generated completion tokens per turn and per episode across OOD LIBERO-PRO.}
\label{tab:micro_emergence}
\footnotesize
\setlength{\tabcolsep}{4.8pt}
\renewcommand{\arraystretch}{1.17}
\begin{tabularx}{\textwidth}{@{}L{5.10cm}YYYYYY@{}}
\toprule
\textbf{Controlled Regime} & \textbf{Steps} & \textbf{\texttt{LIBERO} Eps} & \textbf{4-Act (\%)} & \textbf{Act / Call} & \textbf{Tok / Turn} & \textbf{Tok / Ep.} \\
\midrule
0-Sim (\qwenbase{} Base) & 0 & 0 & 11.7 & 1.88 & 1,597 & 40.8k \\
1-Sim (\texttt{LIBERO-Only}) & 65 & 66.6k & 40.3 & 2.92 & 482 & 16.5k \\
2-Sim (\texttt{LIBERO + RoboDojo-2Tasks}) & 65 & 42.5k & 42.4 & 2.93 & 445 & 15.6k \\
\oursrow \textbf{5-Sim (\ruarone{} [Stage 1])} & \textbf{65} & \textbf{24.7k} & \textbf{67.3} & \textbf{3.50} & \textbf{366} & \textbf{13.7k} \\
\bottomrule
\end{tabularx}
\end{table}

\paragraph{Cross-Simulator Behavioral Analysis.}
Table~\ref{tab:micro_emergence} reveals the behavioral mechanism behind this positive cross-simulator transfer by comparing \texttt{0-Sim}, \texttt{1-Sim}, \texttt{2-Sim}, and \texttt{5-Sim} (\ruarone{} [Stage~1]) at a matched $65$-step budget on OOD \texttt{LIBERO-PRO}.
Even though \texttt{5-Sim} consumes $62.9\%$ fewer \texttt{LIBERO} episodes than \texttt{1-Sim} ($24.7\text{k}$ vs.\ $66.6\text{k}$), full four-action chunking climbs monotonically from $11.7\%$ (\texttt{Base}) and $40.3\%$ (\texttt{1-Sim}) to $42.4\%$ (\texttt{2-Sim}) and $\mathbf{67.3\%}$ (\texttt{5-Sim}, $3.50$ actions dispatched per \texttt{execute\_actions} call), while per-turn output compresses monotonically from $1{,}597$ to $482$, $445$, and $\mathbf{366}$ tokens ($40.8\text{k} \to 16.5\text{k} \to 15.6\text{k} \to \mathbf{13.7\text{k}}$ tokens per episode).
Consistent with our conditional contextual-POMDP analysis (Proposition~\ref{prop:epistemic_heterogeneity}, Appendix~\ref{app:proof_prop1_epistemic}), training one policy across diverse visual appearances, camera geometries, and arm kinematics discourages narrow single-domain micro-stepping habits, promoting canonical 3D action chunking and closed-loop recovery after motion stalls and missed grasps (Appendix~\ref{sec:disc_patterns}).

\ruafinding{2}{Diversifying training simulators accelerates target-domain sample efficiency, curbs single-domain OOD degradation, and strengthens closed-loop error recovery. Once uniform training on a fixed pool saturates, progressively expanding simulator and task coverage with frontier difficulty sampling sustains further generalization gains.}

\subsection{Inference Efficiency and Test-Time Scaling}
\label{sec:exp_behavior_system}

\begin{table}[!t]
\centering
\caption{\textbf{Inference Efficiency, Action-Chunk Granularity, and Test-Time Scaling on OOD LIBERO-PRO.} \emph{SR (\%)}: task success rate; \emph{Avg Turns}: mean closed-loop interaction turns per episode; \emph{Tok / Turn}: mean generated completion tokens per turn; \emph{Tok / Ep.}: mean total generated completion tokens per episode; \emph{Act / Call}: mean actions dispatched per \texttt{execute\_actions} call; \emph{Comp.\ (\%)}: percentage of episodes triggering dynamic context compaction; \emph{Inv.\ (\%)}: turn-level JSON schema validation retry rate.}
\label{tab:harness_behavior}
\footnotesize
\setlength{\tabcolsep}{4.4pt}
\renewcommand{\arraystretch}{1.17}
\begin{tabularx}{\textwidth}{@{}L{4.50cm}YYYYYYY@{}}
\toprule
\textbf{Model / Protocol Variant} & \textbf{SR (\%)} & \textbf{Avg Turns} & \textbf{Tok / Turn} & \textbf{Tok / Ep.} & \textbf{Act / Call} & \textbf{Comp.\ (\%)} & \textbf{Inv.\ (\%)} \\
\midrule
\groupheader{8}{Reasoning Compression \& Closed-Loop Efficiency}
\qwenbase{} & 15.0 & 25.6 & 1,597 & 40.8k & 1.88 & 14.5 & 4.9 \\
\oursrow \ruarone{} [Stage 1] & 73.2 & 37.5 & 366 & 13.7k & 3.50 & 27.2 & 0.0 \\
\oursrow \ruarone{} [Stage 2] & 83.8 & 27.7 & 498 & 13.8k & 3.01 & 13.2 & 0.0 \\
\midrule
\groupheader{8}{\ruarone{} Action-Chunk Granularity \& Test-Time Scaling}
$K_{\max}=1$ & 78.3 & 38.0 & 267 & 10.1k & 1.00 & 0.9 & 1.9 \\
$K_{\max}=2$ & 77.3 & 39.7 & 385 & 15.3k & 1.77 & 10.5 & 0.3 \\
$K_{\max}=4$, $64\text{k}$, $40$ Turns & 74.0 & 18.3 & 359 & 6.6k & 3.05 & 12.7 & 0.0 \\
\oursrow $K_{\max}=4$, $128\text{k}$, $100$ Turns & 83.8 & 27.7 & 498 & 13.8k & 3.01 & 13.2 & 0.0 \\
\bottomrule
\end{tabularx}
\vspace{2pt}
{\scriptsize \raggedright \textit{Notes:} All rows evaluate under \ruaharness{}. $K_{\max}\in\{1,2,4\}$ share the deployment $128\text{k}$-context ($115\text{k}$ \texttt{keep=10/4/4} compaction), $100$-turn protocol, whereas ($K_{\max}=4$, $64\text{k}$, $40$ Turns) uses the RL training $48\text{k}$ \texttt{keep=6/2/2} compaction configuration. Full nine-benchmark efficiency statistics appear in Appendix~\ref{app:extended_results} (Table~\ref{tab:app_9env_efficiency}).\par}
\end{table}

\begin{figure}[!htbp]
  \centering
  \includegraphics[width=\textwidth]{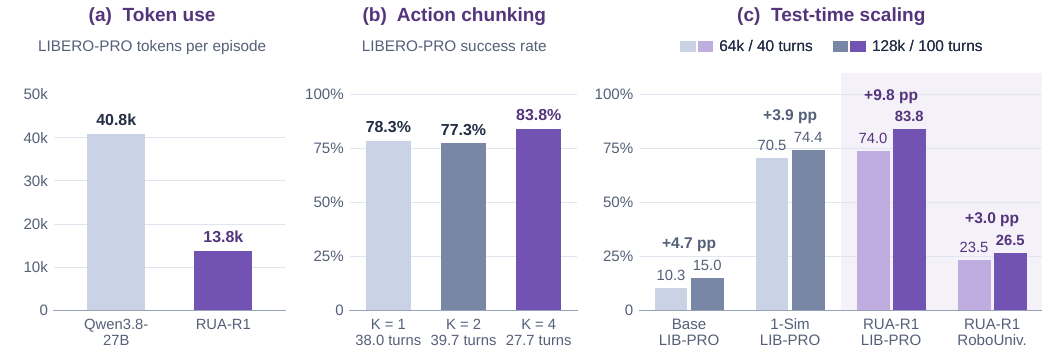}
  \caption{\textbf{Token Efficiency, Action-Chunk Granularity, and OOD Test-Time Scaling.}
  \textbf{(a)} Mean completion tokens per episode comparing untuned \qwenbase{} and \ruarone{} under \ruaharness{} on OOD LIBERO-PRO.
  \textbf{(b)} Same-checkpoint action-chunk limit ablation across one-, two-, and four-action chunking on OOD LIBERO-PRO.
  \textbf{(c)} OOD test-time scaling under fixed sampling parameters under an expanded test-time interaction budget from the RL training horizon to deployment.}
  \label{fig:efficiency_telemetry}
\end{figure}

\paragraph{Reasoning Compression and Action Chunking.}
Table~\ref{tab:harness_behavior}, Figure~\ref{fig:efficiency_telemetry}(a--b), and the right-hand token trajectory of Figure~\ref{fig:methodology_roadmap} show how online RL transforms verbose zero-shot deliberation into concise closed-loop execution.
Before RL post-training, untuned \qwenbase{} under \ruaharness{} averages $1{,}597$ tokens/turn ($40.8\text{k}$ tokens/episode) on LIBERO-PRO with a $4.9\%$ schema retry rate, failing predominantly via $8{,}192$-token single-turn overthinking truncation.
By contrast, online RL compresses episode completion cost by $3.0\times$ to $13.7\text{k}$ tokens in Stage~1 and $13.8\text{k}$ tokens in Stage~2, where \ruarone{} reduces overthinking truncations across all nine suites to $1.0\%$ and solves LIBERO-PRO at $83.8\%$ using only $498$ tokens/turn ($3.2\times$ lower than Base) with $<0.1\%$ schema retries.
Rather than suppressing diagnostic thought, RL compresses routine reasoning by $4.0\times$ while preserving event-triggered diagnostic expansion ($+25\%$) immediately after a \texttt{partial} stall or empty grasp (Appendix~\ref{sec:disc_patterns}).
At the actuation level, same-checkpoint ablation across $K_{\max}\in\{1,2,4\}$ under an identical $128\text{k}$-context, $100$-turn budget shows that four-action chunking ($K_{\max}=4$) improves OOD LIBERO-PRO accuracy by $\mathbf{+5.5\text{ pp}}$ over single-action execution ($83.8\%$ vs.\ $78.3\%$) and by $+6.5\text{ pp}$ over two-action chunking while reducing mean interaction turns by $27.1\%$ ($38.0 \to 27.7$ across all episodes and $23.3 \to 14.2$ on successes; mean episode completion tokens are $13.8\text{k}$ vs.\ $10.1\text{k}$ at $K_{\max}=1$, or $4.4\text{k}$ on successful episodes, as each turn emits multi-step JSON arguments while saving camera-capture and prefill rounds).
Consistent gains hold beyond tabletop Franka tasks (Figure~\ref{fig:methodology_roadmap}, Axis~III): $K_{\max}=4$ outperforms $K_{\max}=1$ by $+6.4\text{ pp}$ on bimanual RoboTwin~2.0 ($60.2\%$ vs.\ $53.8\%$) and by $+3.8\text{ pp}$ on RoboLab-120 ($66.7\%$ vs.\ $62.9\%$, including $+11.8\text{ pp}$ on Complex clutter) while cutting successful-episode turns by $1.4{\times}\text{--}1.6{\times}$.
Offloading 3D localization to \ruaharness{} and executing complete approach-grasp-lift action chunks thus improves both closed-loop accuracy and multi-turn interaction efficiency.

\paragraph{OOD Test-Time Scaling.}
Holding checkpoint weights and sampling parameters fixed under a joint training-to-deployment budget expansion from the RL training configuration ($64\text{k}$ context with $48\text{k}$ \texttt{keep=6/2/2} compaction, $40$ turns) to deployment ($128\text{k}$ context with $115\text{k}$ \texttt{keep=10/4/4} compaction, $100$ turns) links simulator scaling to test-time self-correction (Figure~\ref{fig:efficiency_telemetry}c and Figure~\ref{fig:methodology_roadmap}).
On OOD LIBERO-PRO, untuned Base gains $+4.7\text{ pp}$ ($10.3\% \to 15.0\%$) and single-simulator \texttt{1-Sim} gains $+3.9\text{ pp}$ ($70.5\% \to 74.4\%$), whereas seven-simulator \ruarone{} achieves the largest observed gain of $\mathbf{+9.8\text{ pp}}$ ($74.0\% \to 83.8\%$, $2.5\times$ the increment of single-simulator RL).
Across manipulation suites, test-time budget expansion grows with task complexity, improving accuracy by $+1.5\text{ pp}$ on in-domain LIBERO ($87.5\% \to 89.0\%$), $+5.2\text{ pp}$ on bimanual RoboTwin~2.0 ($55.0\% \to 60.2\%$), and $\mathbf{+10.0\text{ pp}}$ on RoboLab-120 ($56.7\% \to 66.7\%$, lifting Complex clutter by $+14.7\text{ pp}$ from $35.3\%$ to $50.0\%$).
On the unseen RoboUniverse benchmark, where Base gains $+0.5\text{ pp}$ ($10.0\% \to 10.5\%$), \ruarone{} gains $+3.0\text{ pp}$ ($23.5\% \to 26.5\%$), lifting zero-shot bimanual AgileX accuracy from $10.0\%$ to $17.0\%$.
These results indicate that expanded test-time context and turn budgets yield substantially larger OOD gains once heterogeneous RL has equipped the agent with closed-loop recovery skills.

\ruafinding{3}{Contact-non-blocking action chunking improves OOD manipulation accuracy while reducing closed-loop interaction turns over single-action control. In addition, expanding the test-time interaction budget delivers substantially larger OOD gains for \ruarone{} than for untuned or single-simulator policies.}

\subsection{General Multimodal and Reasoning Capabilities}
\label{sec:exp_general}

\begin{figure}[!htbp]
  \centering
  \includegraphics[width=\textwidth]{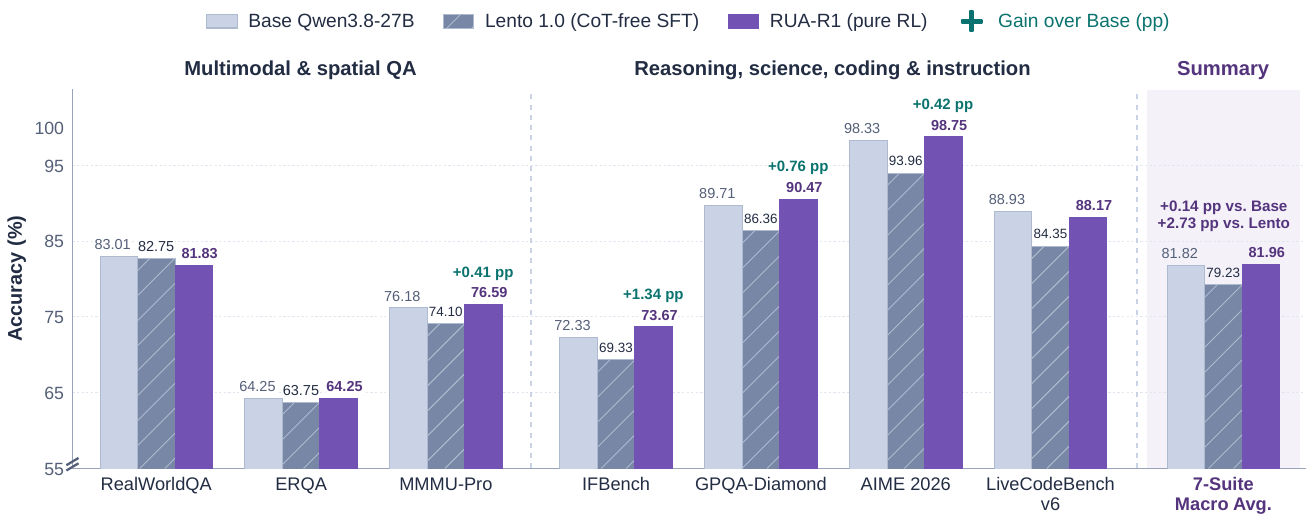}
  \caption{\textbf{General Multimodal, Spatial, Reasoning, Coding, and Instruction-Following Capabilities.}
  Stateless zero-tool evaluation across seven general benchmarks comparing untuned \qwenbase{} Base, CoT-free SFT Lento~1.0~\cite{zhang2026lento}, and pure-RL \ruarone{}.}
  \label{fig:general_capabilities}
\end{figure}

Post-training a foundation VLM for physical manipulation risks degrading its broader visual understanding and symbolic reasoning.
We evaluate untuned \qwenbase{}, Lento~1.0, and \ruarone{} under the unified seven-benchmark protocol in Appendix~\ref{app:eval_details} (Figure~\ref{fig:general_capabilities}).

Across all seven benchmarks, \ruarone{} achieves a mean score of $\mathbf{81.96\%}$, matching and slightly improving upon the untuned base model ($81.82\%$, $+0.14\text{ pp}$, with gains on four of the seven suites).
By contrast, trajectory-supervised Lento~1.0 drops to $79.23\%$ ($-2.59\text{ pp}$ below Base), placing \ruarone{} ahead by $\mathbf{+2.73\text{ pp}}$ while learning manipulation purely through online RL.

\ruafinding{4}{After two stages of online robot training, \ruarone{} retains the base model's average performance on seven general multimodal and reasoning benchmarks.}

\subsection{Zero-Shot Physical Deployment}
\label{sec:exp_real}

We next deploy simulation-trained \ruarone{} strictly zero-shot onto four physical robot platforms (Single-Arm Franka~FR3, Dual-Arm Franka~FR3, Bimanual ARX~X5, and Single-Arm YAM) without any physical demonstrations or task-specific simulation fine-tuning.
Each hardware workstation connects directly to \ruaharness{} by specifying only its mounting-base transform, inner-pad grasp TCP, and RGB-D camera calibration, exposing the exact same tool-use interface used in simulation.

\begin{figure}[!htbp]
  \centering
  {\setlength{\fboxsep}{0pt}\setlength{\fboxrule}{0.35pt}\setlength{\tabcolsep}{3.0pt}%
  \begin{tabular}{@{}ccc@{}}
    \fcolorbox{black!16}{white}{\includegraphics[width=0.318\textwidth]{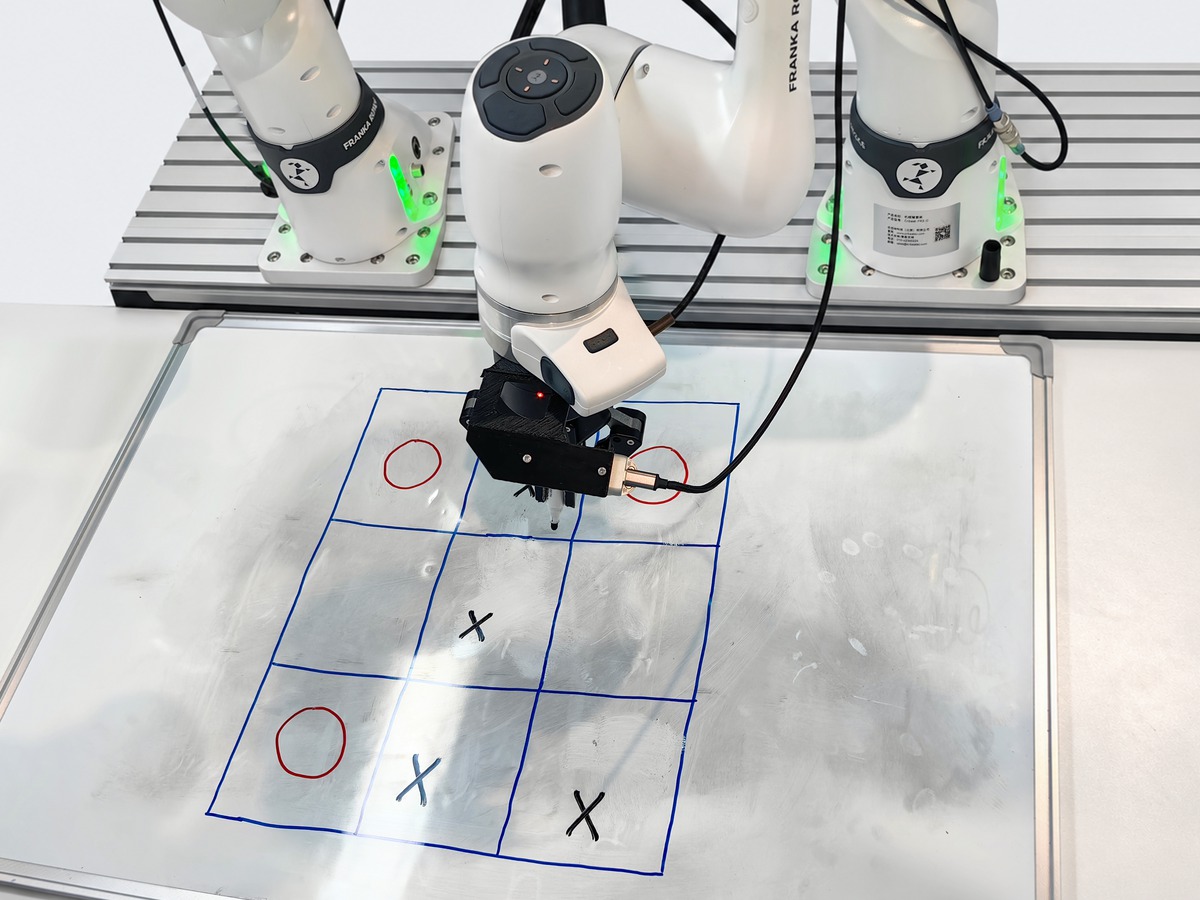}} &
    \fcolorbox{black!16}{white}{\includegraphics[width=0.318\textwidth]{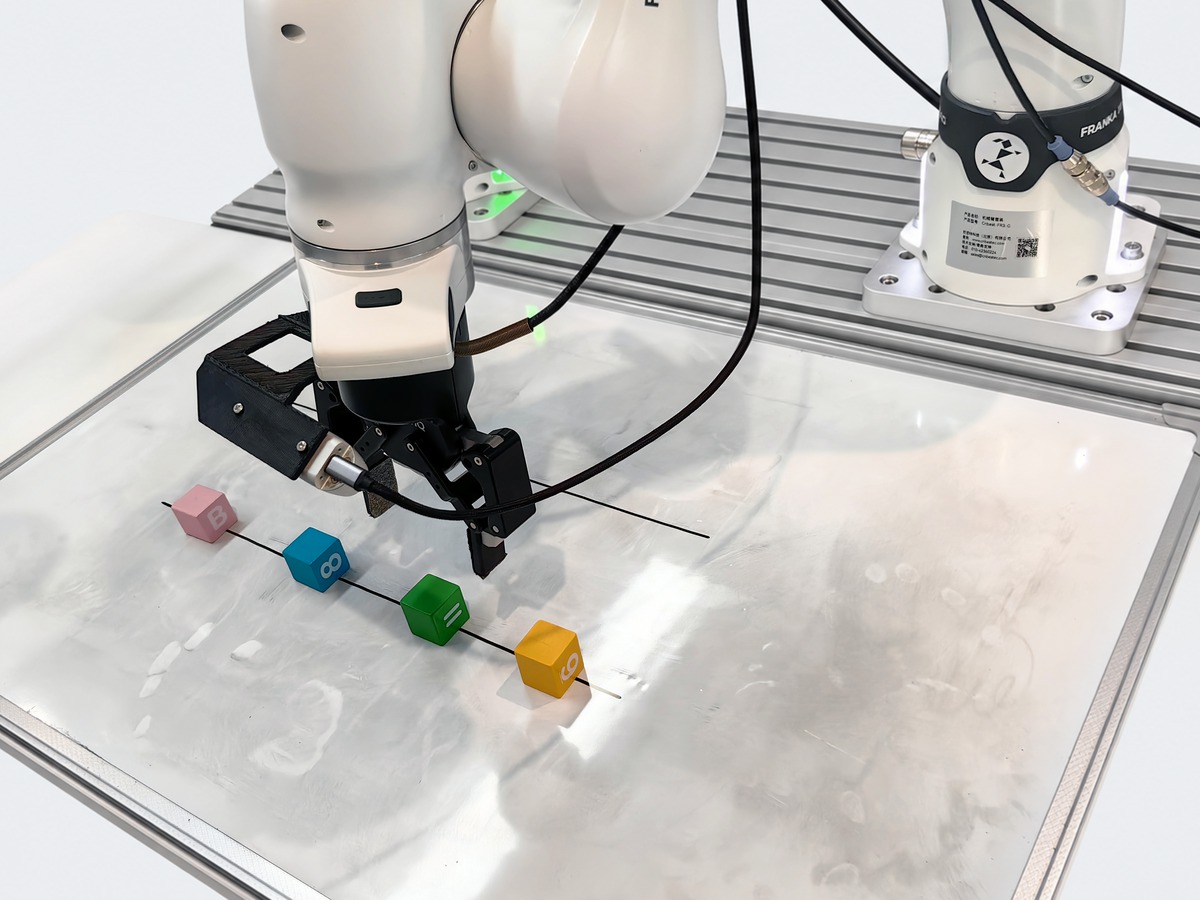}} &
    \fcolorbox{black!16}{white}{\includegraphics[width=0.318\textwidth]{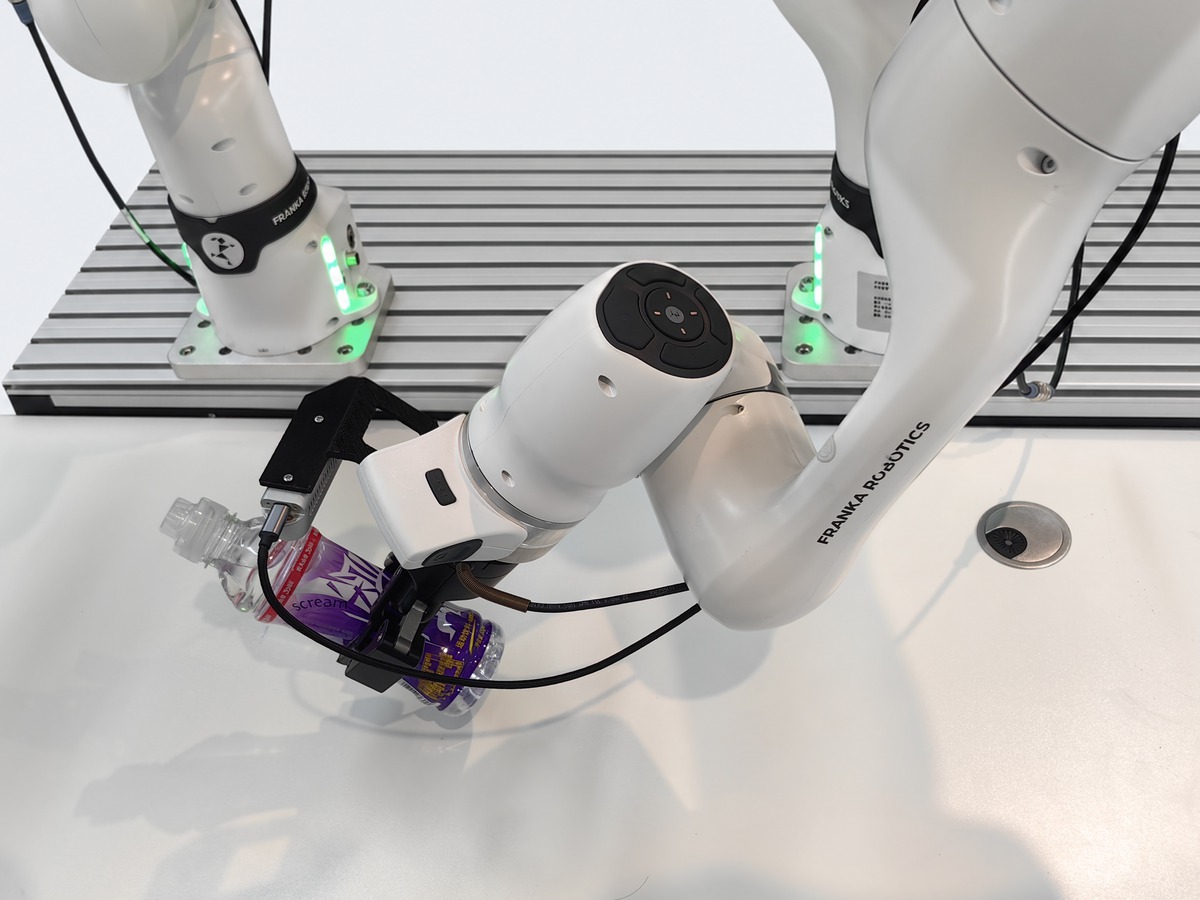}} \\[3.5pt]
    \fcolorbox{black!16}{white}{\includegraphics[width=0.318\textwidth]{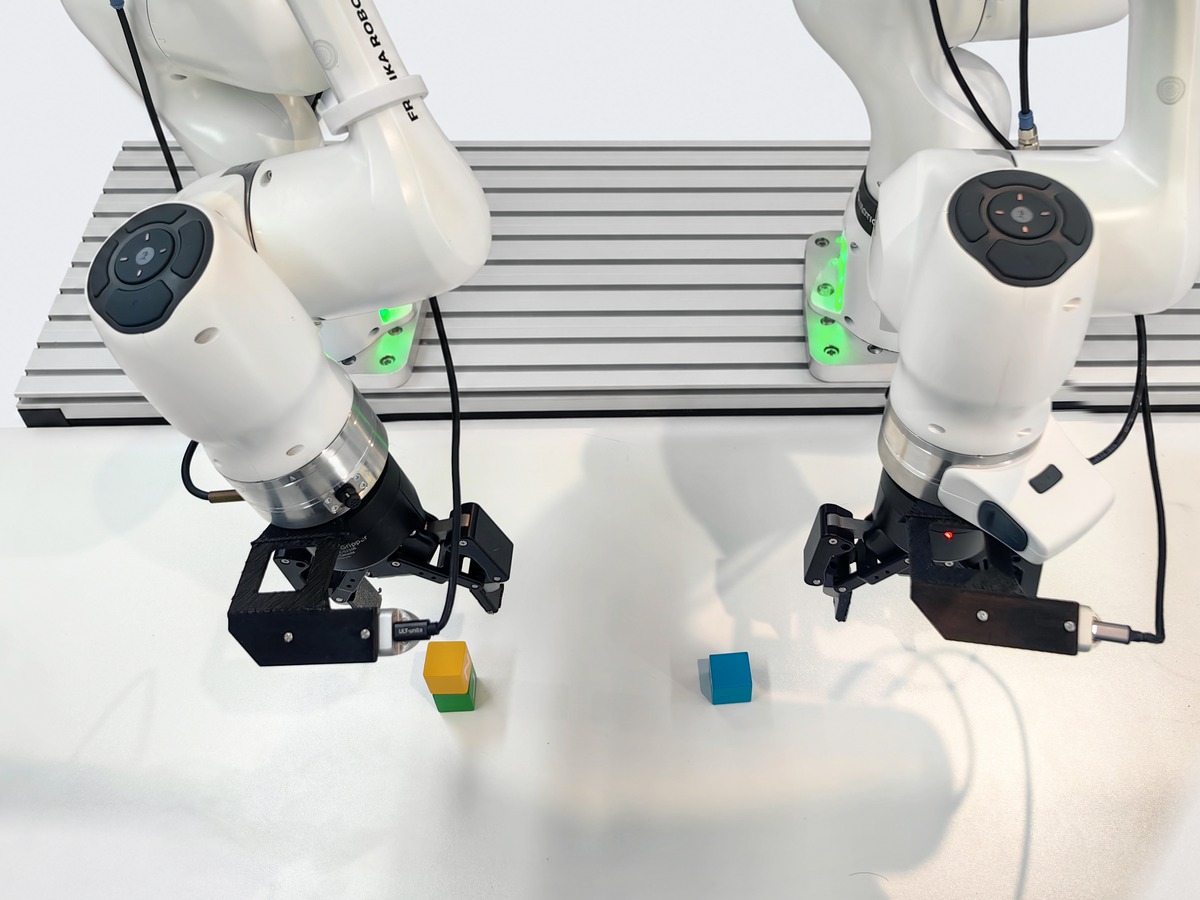}} &
    \fcolorbox{black!16}{white}{\includegraphics[width=0.318\textwidth]{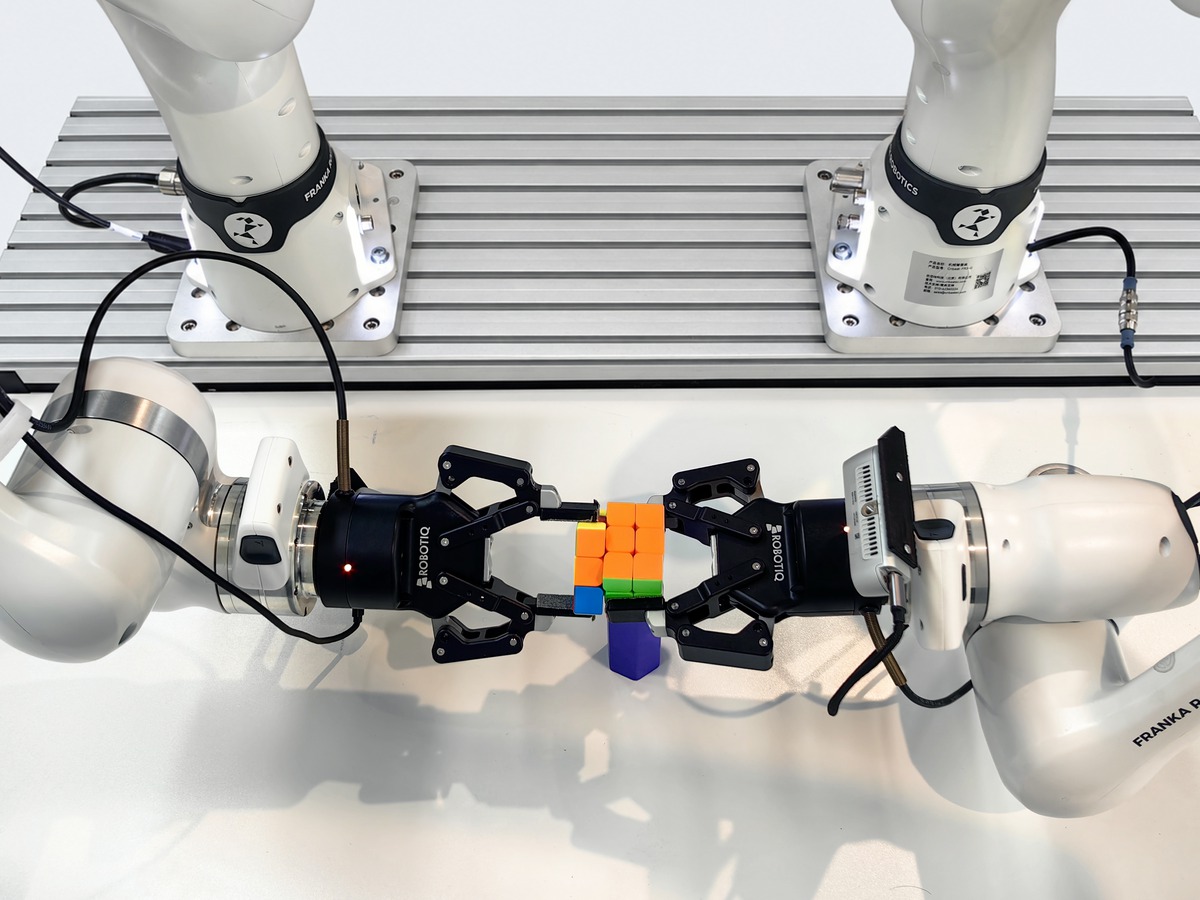}} &
    \fcolorbox{black!16}{white}{\includegraphics[width=0.318\textwidth]{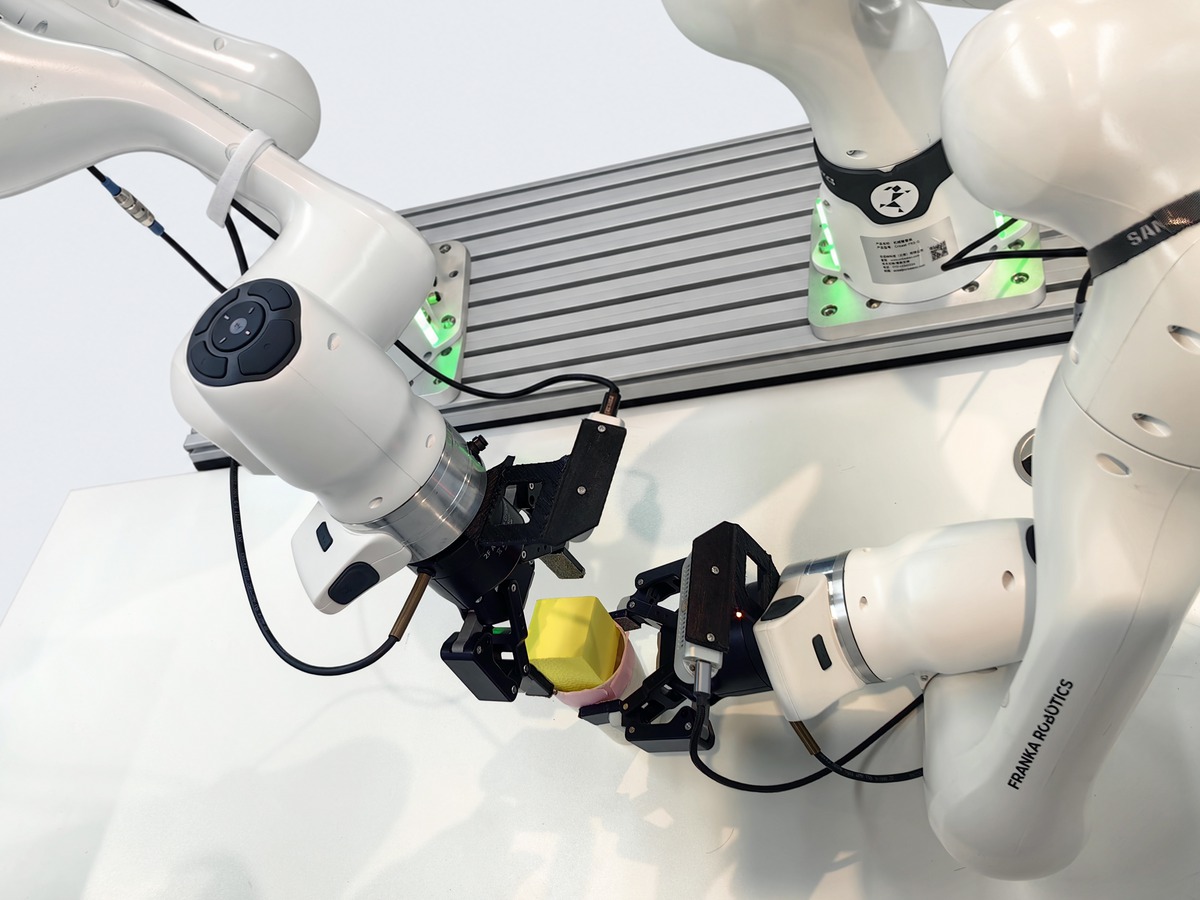}} \\[3.5pt]
    \fcolorbox{black!16}{white}{\includegraphics[width=0.318\textwidth]{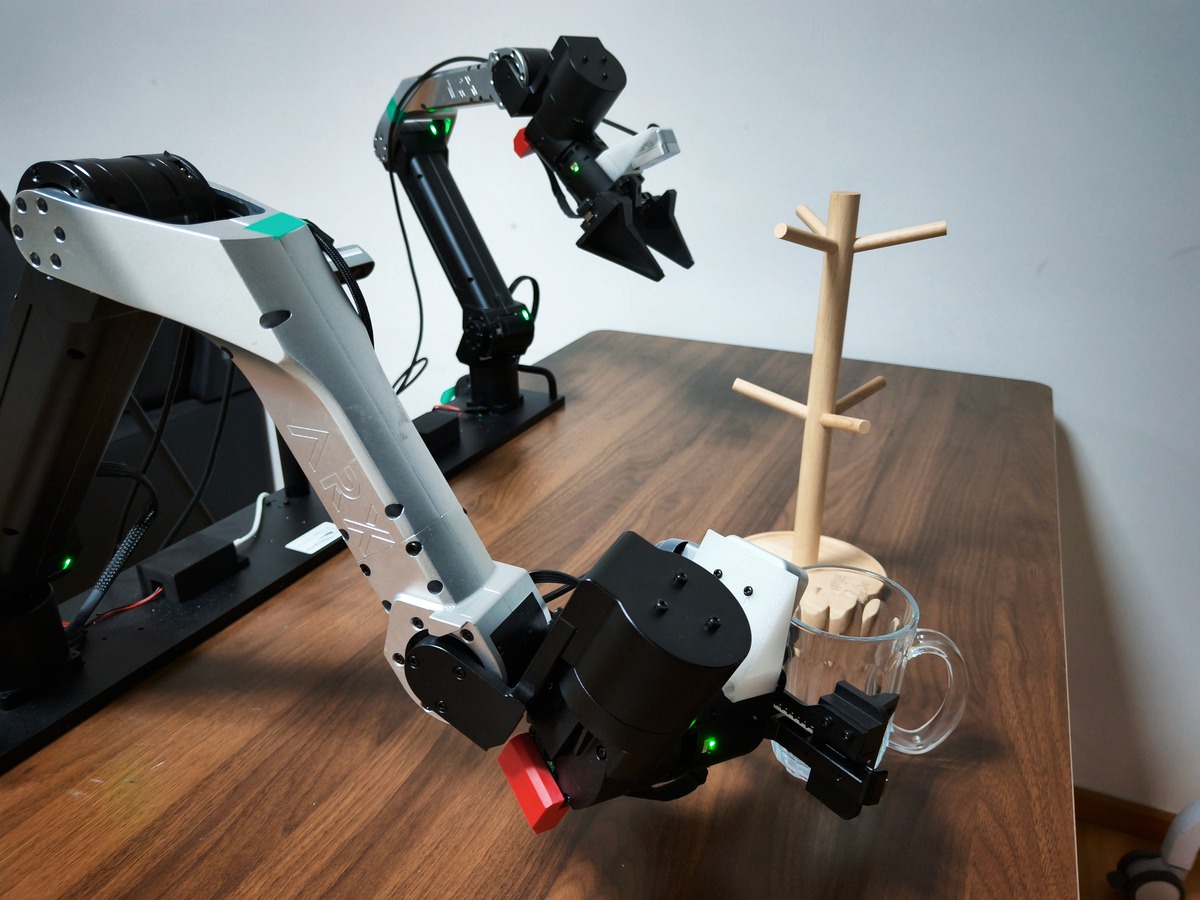}} &
    \fcolorbox{black!16}{white}{\includegraphics[width=0.318\textwidth]{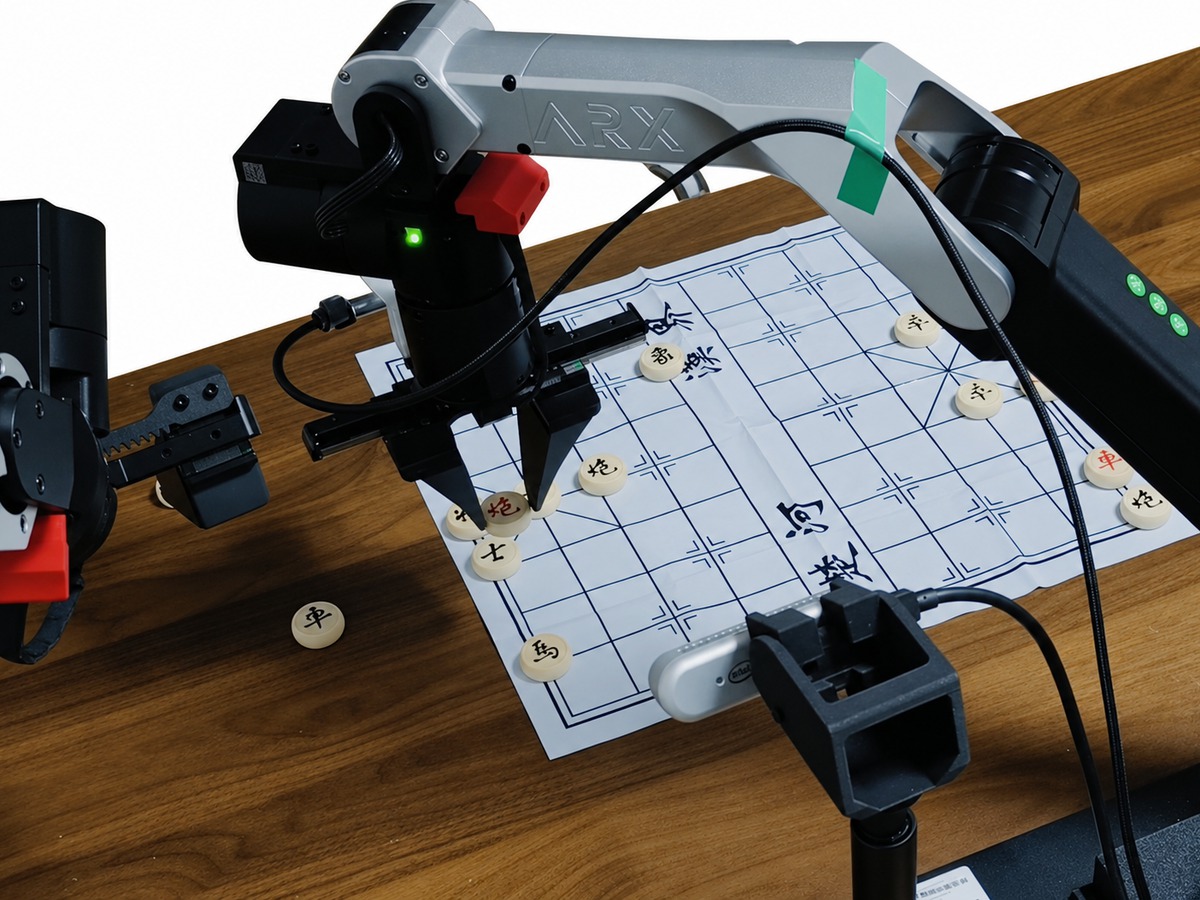}} &
    \fcolorbox{black!16}{white}{\includegraphics[width=0.318\textwidth]{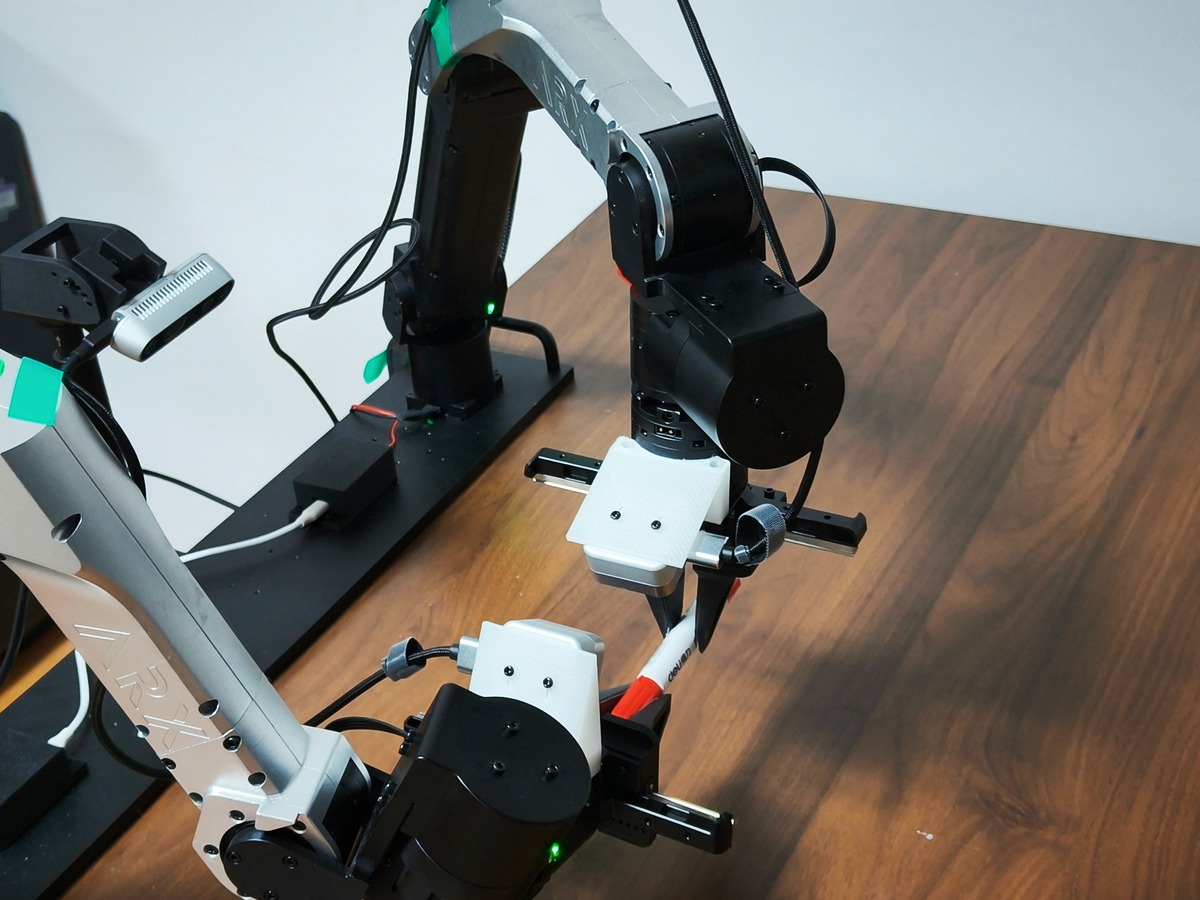}} \\[3.5pt]
    \fcolorbox{black!16}{white}{\includegraphics[width=0.318\textwidth]{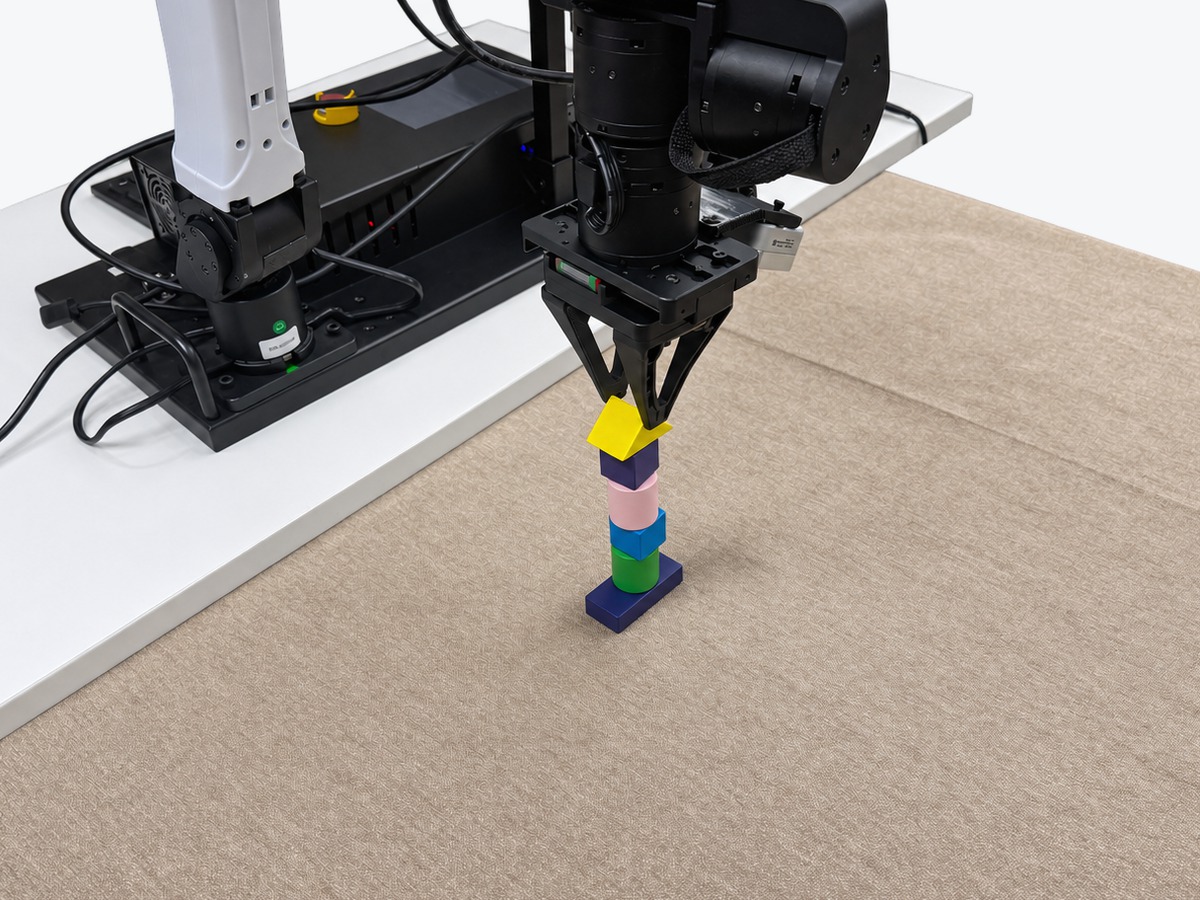}} &
    \fcolorbox{black!16}{white}{\includegraphics[width=0.318\textwidth]{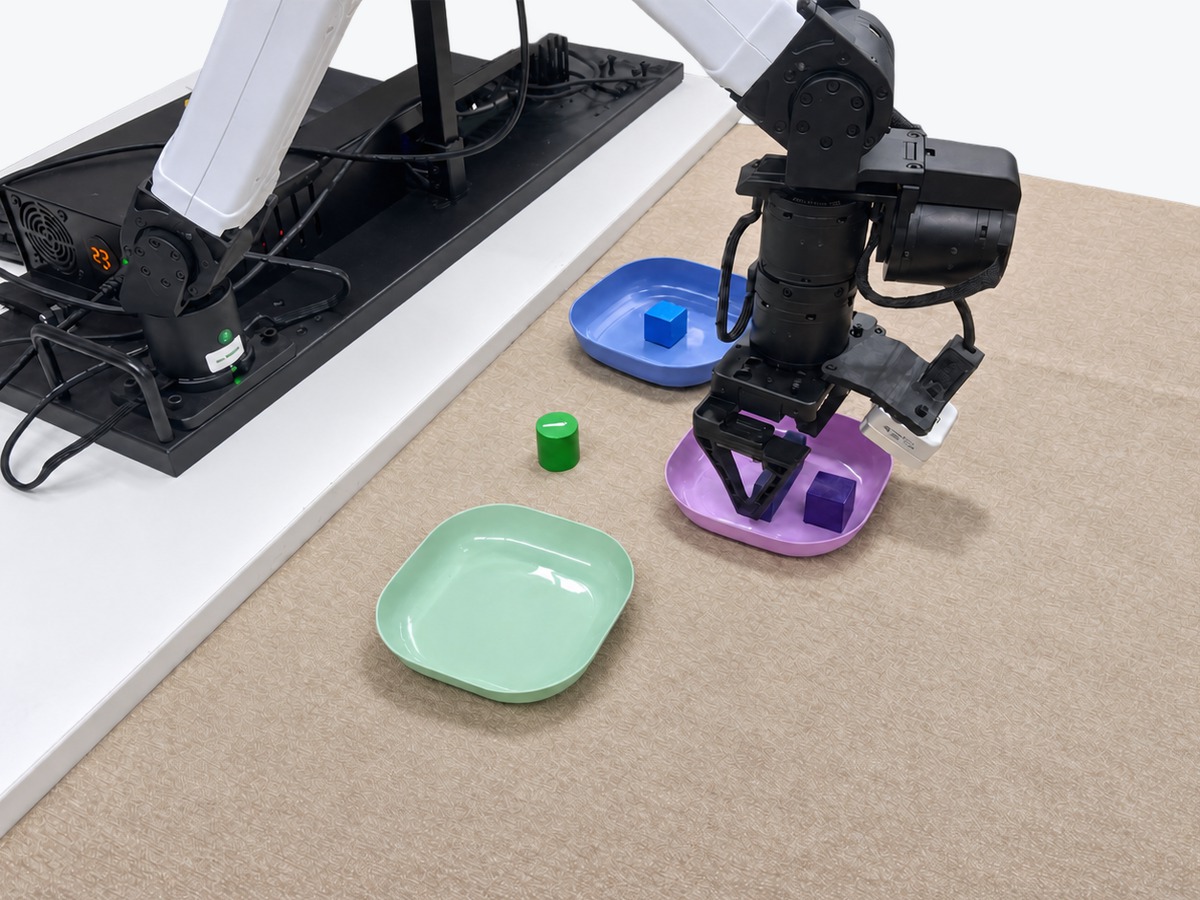}} &
    \fcolorbox{black!16}{white}{\includegraphics[width=0.318\textwidth]{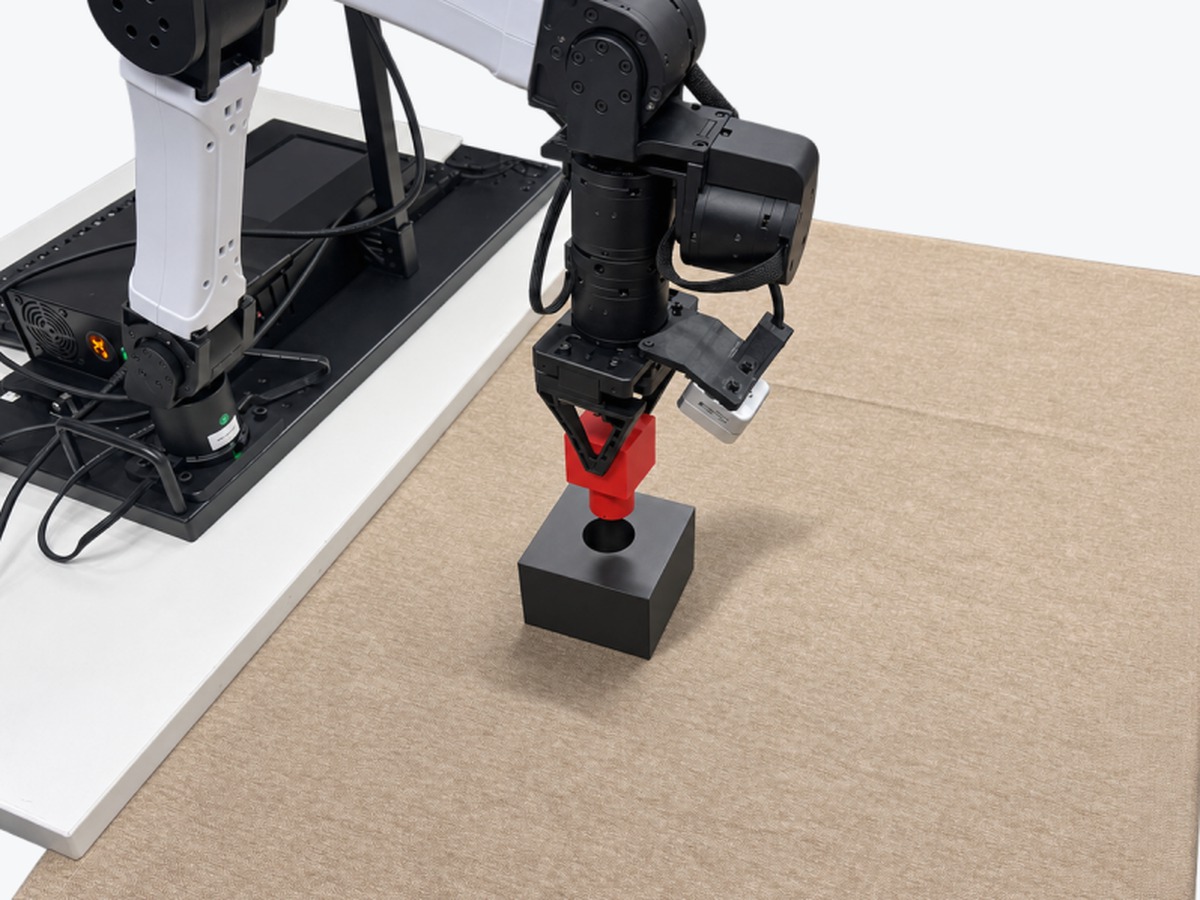}}
  \end{tabular}}
  \caption{\textbf{Zero-Shot Cross-Embodiment Physical Generalization Across Four Robot Platforms and Twelve Open-World Tasks.}
  All tasks are executed strictly zero-shot without task-specific simulation training or physical demonstrations:
  \textbf{Row~1 (Single-Arm Franka~FR3):} \emph{Play tic-tac-toe}, \emph{Reorder blocks and restore their original arrangement}, and \emph{Stand a fallen bottle upright}.
  \textbf{Row~2 (Dual-Arm Franka~FR3):} \emph{Stack yellow, green, and blue blocks in order}, \emph{Solve a Rubik's Cube}, and \emph{Extract the yellow block from the cup}.
  \textbf{Row~3 (Bimanual ARX~X5):} \emph{Hang a mug}, \emph{Endgame checkmate}, and \emph{Remove a pen cap}.
  \textbf{Row~4 (Single-Arm YAM):} \emph{Build a six-layer block tower}, \emph{Sort the blocks by color}, and \emph{Insert the peg into the hole}.}
  \label{fig:real_rollouts}
\end{figure}

\paragraph{Cross-Embodiment Generalization and Cognitive-Dexterous Capabilities.}
Figure~\ref{fig:real_rollouts} showcases representative zero-shot physical rollouts across twelve tasks spanning all four embodiments without any physical demonstrations or hardware-specific simulation fine-tuning, highlighting three capabilities:
\begin{itemize}
  \item \textbf{Fine-Grained Contact and Dexterous Bimanual Coordination:} Canonical inner-pad TCP grounding and closed-loop tactile-free pose feedback allow \ruarone{} to execute contact-rich single- and dual-arm skills out of the box, including uprighting a fallen bottle, executing closed-loop bimanual face rotations to solve a low-depth scrambled Rubik's Cube without external solvers, extracting an object from inside a cup, hanging a mug handle onto a narrow rack, bimanually uncapping a pen, and completing tight-clearance peg-in-hole insertion.
  \item \textbf{Multi-Stage Planning and Visual Anchor Referencing:} Referencing the pinned opening view across multi-turn execution without context overflow, \ruarone{} records the initial left-to-right order of four blocks, rearranges them along one marked line, and restores their original order along a second line. It also executes ordered three-color stacking, six-layer block-tower assembly, and multi-tray color sorting.
  \item \textbf{Interactive Board-Game Reasoning:} We also deploy \ruarone{} in live multi-turn board games. In \emph{Play tic-tac-toe}, the agent plays full games against a human opponent, visually tracking board updates to block immediate threats and complete winning lines; in \emph{Endgame checkmate}, it parses the physical chess endgame state and executes the checkmate move.
\end{itemize}

\begin{figure}[!t]
    \centering
    \includegraphics[width=\linewidth]{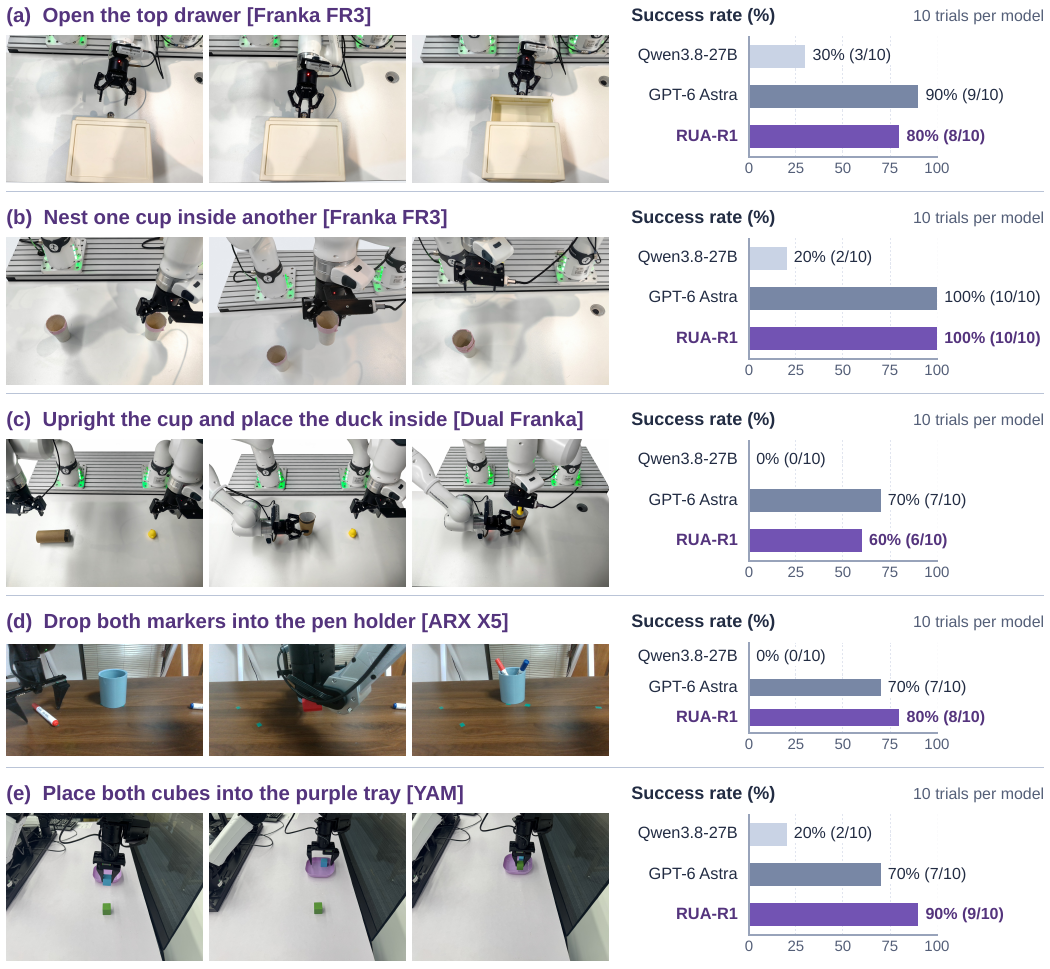}
    \caption{\textbf{Zero-Shot Task Success Across Four Physical Robot Platforms.}
    Each row shows the left-to-right temporal progression across five evaluation tasks spanning Single-Arm Franka~FR3 (\textbf{a}~\emph{Open the top drawer}; \textbf{b}~\emph{Nest one cup inside another}), Dual-Arm Franka~FR3 (\textbf{c}~\emph{Upright the cup and place the duck inside}), Bimanual ARX~X5 (\textbf{d}~\emph{Drop both markers into the pen holder}), and Single-Arm YAM (\textbf{e}~\emph{Place both cubes into the purple tray}).
    Horizontal bars report task success rates over $10$ matched trials per model per task ($50$ trials per model in total).}
    \label{fig:real-success}
\end{figure}

\begin{figure}[!t]
    \centering
    \includegraphics[width=\linewidth]{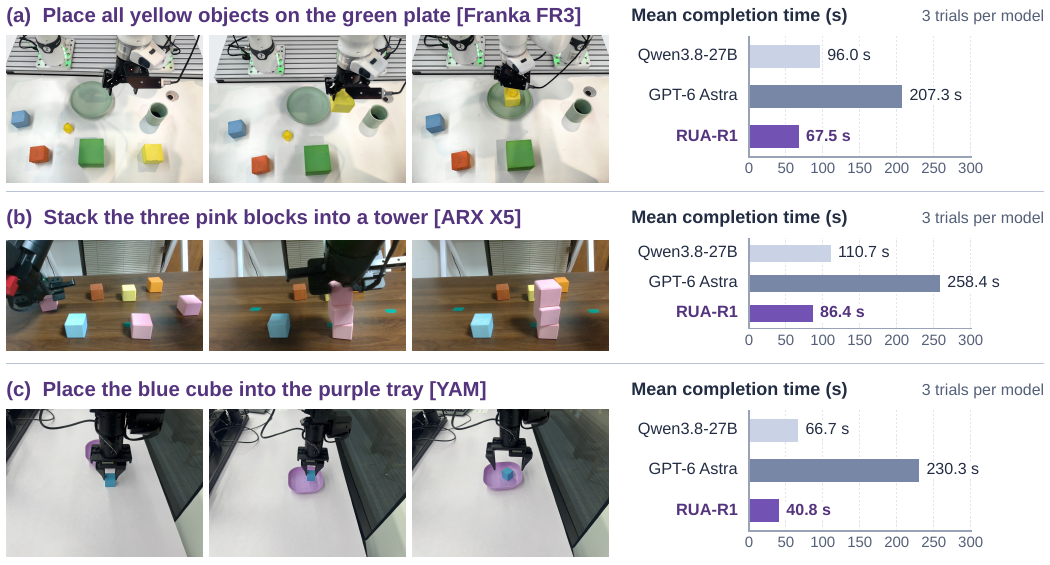}
    \caption{\textbf{End-to-End Execution Latency Across Three Physical Robot Platforms.}
    Each row shows the temporal progression of (\textbf{a})~\emph{Place all yellow objects on the green plate} on Single-Arm Franka~FR3, (\textbf{b})~\emph{Stack the three pink blocks into a tower} on Bimanual ARX~X5, and (\textbf{c})~\emph{Place the blue cube into the purple tray} on Single-Arm YAM.
    Horizontal bars report mean end-to-end wall-clock completion time over three successful trials per model per task ($27/27$ trials succeeded, avoiding failure-cutoff bias).}
    \label{fig:real-time}
\end{figure}

\paragraph{Quantitative Success Rate and End-to-End Latency.}
We quantitatively evaluate task success rate and end-to-end execution latency across all four physical robot configurations under matched initial workspace placements, comparing \ruarone{} against untuned \qwenbase{} and cloud frontier model GPT-6~Astra (Figures~\ref{fig:real-success} and~\ref{fig:real-time}).
Across five manipulation tasks ($10$ trials per model per task, $50$ trials per model in total; Figure~\ref{fig:real-success}), \ruarone{} achieves an $\mathbf{82.0\%}$ overall success rate ($\mathbf{41/50}$), outperforming untuned \qwenbase{} ($14.0\%$, $7/50$) by nearly $6\times$ and slightly surpassing closed-source GPT-6~Astra ($80.0\%$, $40/50$).
Across three latency evaluation tasks spanning Single-Arm Franka~FR3, Bimanual ARX~X5, and Single-Arm YAM ($3$ trials per model per task, with all $27/27$ trials succeeding to avoid failure-cutoff bias; Figure~\ref{fig:real-time}), \ruarone{} achieves mean completion times of $\mathbf{67.5\text{ s}}$, $\mathbf{86.4\text{ s}}$, and $\mathbf{40.8\text{ s}}$ (overall mean $\mathbf{64.9\text{ s}}$), delivering $1.4\times$, $1.3\times$, and $1.6\times$ speedups over local \qwenbase{} ($96.0\text{ s}$, $110.7\text{ s}$, and $66.7\text{ s}$; overall mean $91.1\text{ s}$, $\mathbf{1.4\times}$ faster) and $3.1\times$, $3.0\times$, and $5.6\times$ speedups over cloud GPT-6~Astra ($207.3\text{ s}$, $258.4\text{ s}$, and $230.3\text{ s}$; overall mean $232.0\text{ s}$, $\mathbf{3.6\times}$ faster).

\ruafinding{5}{By unifying diverse robot embodiments under \ruaharness{}, policies trained purely via heterogeneous simulation RL deploy zero-shot across four physical single- and dual-arm platforms, matching cloud frontier planner reliability while accelerating end-to-end physical execution by $3.0{\times}\text{--}5.6{\times}$.}

\subsection{Emergent Adaptive Side Grasping}
\label{sec:exp_adaptive_grasping}

\begin{figure}[!htbp]
  \centering
  \includegraphics[width=\textwidth,keepaspectratio]{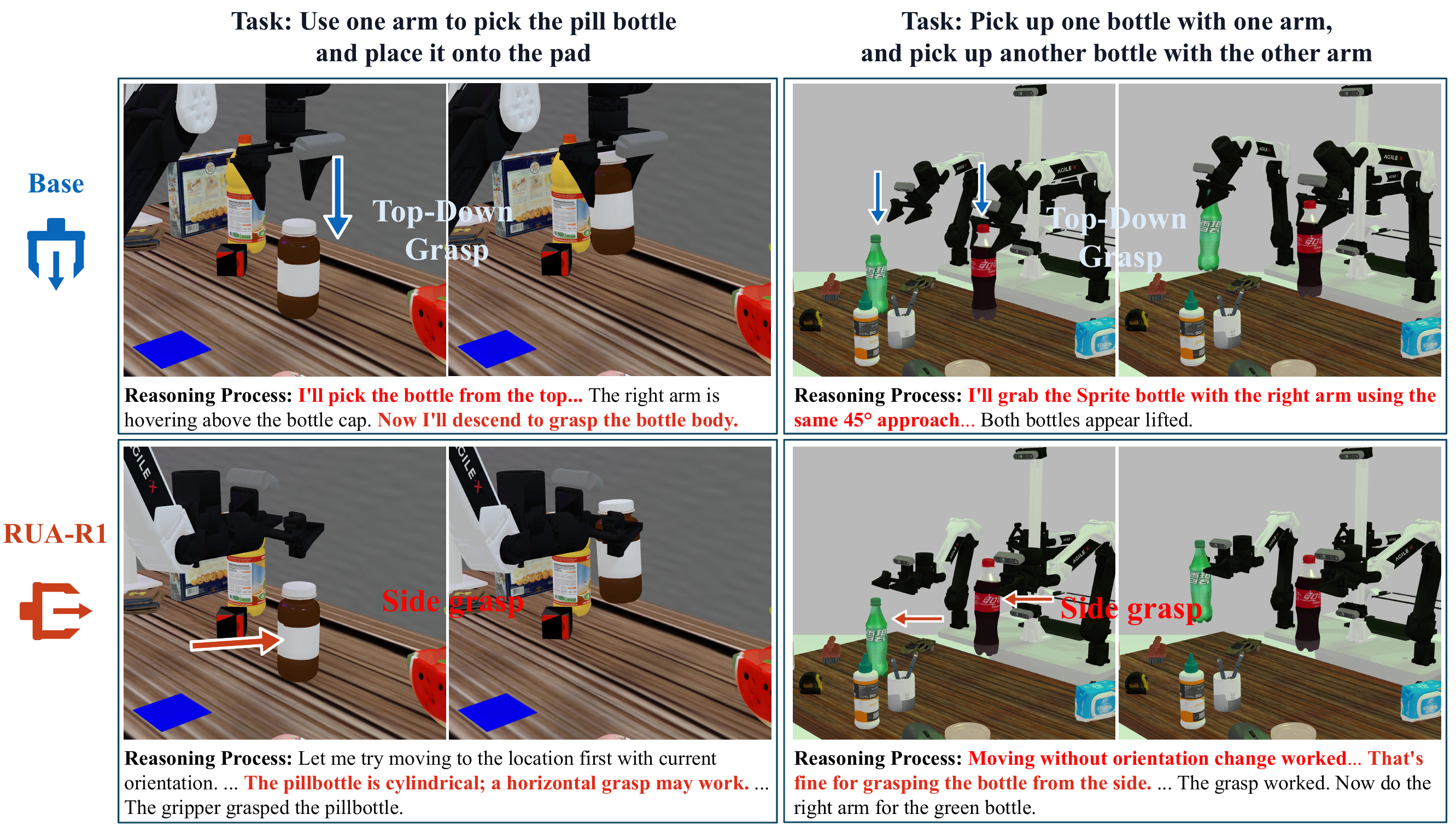}
  \caption{\textbf{Emergent Adaptive Side Grasping.}
  \textbf{Left} (\emph{Move Pillbottle Pad}): Base rotates the gripper into a top-down pose above the bottle cap before descending, whereas \ruarone{} keeps the gripper horizontal and grasps the cylindrical body directly from the side.
  \textbf{Right} (\emph{Pick Dual Bottles}): Base approaches both beverage bottles at a downward $45^{\circ}$ pitch from above, whereas \ruarone{} executes coordinated horizontal side grasps with both arms simultaneously.}
  \label{fig:adaptive_side_grasping}
\end{figure}

Beyond quantitative benchmark gains, demonstration-free online RL gives rise to reusable physical manipulation strategies that depart from the untuned VLM's default priors, exemplified by \emph{adaptive side grasping} on upright cylindrical containers (Figure~\ref{fig:adaptive_side_grasping}).
Across both single-arm placement and coordinated bimanual lifting, untuned \qwenbase{} defaults to top-down or downward-pitched approaches over the bottle caps, whereas \ruarone{} maintains a horizontal wrist posture and grasps the cylindrical bodies directly from the side without wrist reorientation.

Specifically, in \emph{Move Pillbottle Pad} (Figure~\ref{fig:adaptive_side_grasping}, left), where one arm must pick up an upright pill bottle and place it onto a target pad, Base consistently hovers directly above the cap and pitches the wrist vertically downward to execute a top-down grasp.
By contrast, \ruarone{} explicitly notes in its reasoning trace that the cylindrical body admits a lateral grasp under its current wrist orientation, translates horizontally to bracket the bottle body, closes the fingers, and transports the bottle onto the pad without an intermediate downward rotation.
A parallel pattern appears in \emph{Pick Dual Bottles} (Figure~\ref{fig:adaptive_side_grasping}, right), which requires lifting two beverage bottles with opposing arms: whereas Base approaches both bottles from above at a $45^{\circ}$ downward angle, \ruarone{} applies the same rotation-free horizontal side grasp across both arms to secure and lift the red and green bottles by their bodies, showing that this lateral grasping behavior transfers across single-arm transport and bimanual coordination.

This qualitative observation illustrates how outcome-driven online RL explores beyond the untuned VLM's default priors.
Because outcome-level task rewards evaluate only final task completion rather than prescribing intermediate wrist orientations, closed-loop trial-and-error leaves room for the policy to discover and reuse alternative approach geometries that satisfy physical contact constraints reliably.
Further quantitative and turn-by-turn analyses of closed-loop behavioral shifts appear in Appendix~\ref{app:behavioral_analysis}.
% sections/06_related_work.tex — Section 6: Related Work (3 Paradigm Subsections + RL Generalization Grounding, paper-v8)

\section{Related Work}
\label{sec:related}

\subsection{Vision-Language-Action and World-Action Models}
\label{sec:related_vla}

Vision-language-action models~\cite{zitkovich2023rt2,kim2025openvla,black2025pi05,bjorck2025gr00t,gemini2025robotics} map visual observations and language to robot actions. World-action models such as DreamZero~\cite{dreamzero2026} also predict future observations. Embodied chain-of-thought methods~\cite{zawalski2025ecot} add intermediate reasoning about the task and scene.
Learning from demonstrations can require new trajectories when a robot's kinematics or camera placement changes.
LIBERO-PRO~\cite{zhou2025liberopro} shows that several policies trained on LIBERO struggle when objects swap positions or goals change in familiar scenes.
\ruarone{} eliminates trajectory demonstrations altogether, offloading projective geometry into \ruaharness{} while training a general-purpose VLM purely via online RL across heterogeneous simulators.

\subsection{Proprietary Robot-Use Agents}
\label{sec:related_proprietary_rua}

Robot-use agents~\cite{isola2026rua} interleave reasoning and action~\cite{yao2023react} through interfaces that expose robot observations and controls~\cite{liang2023codeaspolicies}. Interface design also affects software agents, as demonstrated by SWE-agent~\cite{yang2024sweagent}.
MotorMind~\cite{li2026motormind} provides a manipulation scaffold, whereas OpenRUA~\cite{chu2026openrua} lets coding agents use native robot interfaces. Harness VLA~\cite{zhang2026harnessvla} exposes frozen policies as skills, and PyRUA-Lean~\cite{si2026pyrualean} groups primitives into executable Python cells.
In our experiments, GPT-6~Astra~\cite{openai2026astra} serves as a cloud planner with the same robot tools as \ruarone{}. Section~\ref{sec:exp_real} compares their success rates and end-to-end execution times on physical robots.

\subsection{Post-Training VLMs for Robot Use}
\label{sec:related_posttrain_rua}

To post-train open-weight VLM backbones~\cite{bai2025qwen3vl,qwen2026qwen38} into dedicated robot-use agents, recent methods follow demonstration-bootstrapped or demonstration-free paths.
Guava~\cite{liu2026guava} and Lento~1.0~\cite{zhang2026lento} use supervised fine-tuning on demonstration trajectories. CaPtain~\cite{fan2026captain}, RoMA~\cite{hu2026roma}, Fast-RUA~\cite{guo2026fastrua}, PyRUA-Coder~\cite{si2026pyruacoder}, and Native-RUA~\cite{wang2026nativerua} further refine the policy with RL.
Prior work documents differences between SFT and RL in generalization to new rules and visual variants~\cite{chu2025sftmemorizes}. We examine transfer to new simulators and retention of general reasoning capabilities separately (Sections~\ref{sec:exp_scaling} and~\ref{sec:exp_general}).
Outcome-based RL has been studied in mathematical and cross-domain reasoning~\cite{deepseek2025r1,shao2024deepseekmath,liu2025drgrpo,yu2025dapo,cheng2025guru} and in digital environments~\cite{bai2024digirl,qi2025webrl,zhang2025agentrl}. For GUI agents, UI-TARS~\cite{qin2025uitars} uses preference optimization, while UI-TARS-2~\cite{wang2025uitars2} uses multi-turn RL.
In robotics, Neso~\cite{li2026neso}, PEAR~\cite{tang2026pear}, and PRIME~\cite{qiu2026prime} learn from simulation outcomes without demonstrations. PRIME scales to 512 procedural environments within a single tabletop setup. We study how scaling across diverse simulators, camera geometries, and robot embodiments affects transfer when policies can exploit single-domain shortcuts~\cite{ghosh2021epistemic,song2020observational}.
Distributed RL systems~\cite{espeholt2018impala,sheng2024hybridflow} coordinate policy updates and rollouts, and serving engines~\cite{kwon2023vllm,zheng2024sglang} manage batched inference. Our scheduler additionally accounts for simulator-specific runtimes and the fraction of rollout groups retained for training.
Built upon \rlinf{}~\cite{yu2025rlinf} and \rpent{}, \ruarone{} co-designs \ruaharness{}, \dagpo{}, and \ruainfra{} to scale demonstration-free online RL across seven training simulators, with evaluation spanning eight simulators and eleven robot morphologies.

% sections/07_limitations.tex — Section 7: Limitations and Future Outlook (PEAR-Style Bulleted Structure, paper-v8)

\section{Limitations and Future Outlook}
\label{sec:limitations}

Despite strong zero-shot generalization across unseen simulators, OOD perturbations, general reasoning benchmarks, and physical single- and dual-arm robots, \ruarone{} has several limitations that point to promising directions for future research:
\begin{itemize}
  \item \textbf{Expanding \ruaharness{} to Humanoids, Dexterous Hands, and Tactile Feedback:} Our current \ruaharness{} canonicalizes rigid-arm end-effector poses and normalized parallel-jaw apertures across tabletop and bimanual manipulators. Extending this native interface to high-degree-of-freedom embodiments such as whole-body humanoid robots and multi-fingered dexterous hands, paired with fine-grained force and tactile feedback signals, will be essential for contact-rich assembly, deformable-object manipulation, and compliant loco-manipulation.
  \item \textbf{Closing the Inference Latency Gap to Specialist VLAs:} Through minimal 3D geometric perception, RL-induced reasoning compression, multi-step action chunking, and dynamic context scheduling, \ruarone{} enables a 27B open-weight VLM to execute closed-loop physical tasks at practical speeds. Even so, a non-trivial inference latency gap remains compared with lightweight feed-forward VLA policies. Bridging this gap through policy distillation into compact onboard models, low-bit quantization, concise reasoning, and speculative decoding is an important systems direction.
  \item \textbf{Open-World Self-Verifying Curricula:} \dagpo{} currently relies on programmatic task-completion predicates exposed by heterogeneous physics simulators. Pairing our hierarchical frontier difficulty sampler with learned multimodal reward verifiers and autonomous task-generation curricula would enable demonstration-free RL to scale beyond pre-specified simulation tasks toward continuous self-improvement in open-world environments.
\end{itemize}

% sections/08_conclusion.tex — Section 8: Conclusion (Concise, High-Level Synthesis Without Redundant Numbers, paper-v10)

\section{Conclusion}
\label{sec:conclusion}

In this work, we examined how narrow-domain embodied post-training can overfit to domain-specific visual shortcuts and showed that scaling online reinforcement learning across heterogeneous simulators enables generalizable, low-latency robot-use agents without trajectory demonstrations.
We realized this paradigm in \textbf{\ruarone{}} through three co-designed pillars: \textbf{\ruaharness{}}, which unifies diverse simulators and robot morphologies under canonical 3D perception, multi-step action chunking, and bounded context scheduling; \textbf{\dagpo{}}, which stabilizes asynchronous policy optimization via decoupled off-policy correction, pre-filter cross-chain normalization, and a hierarchical quota-balanced frontier curriculum; and \textbf{\ruainfra{}}, an RL training infrastructure that sustains high-throughput learning across heterogeneous simulators under severe memory and episode-duration skews.
Across nine simulation benchmarks, \ruarone{} reaches a $57.3\%$ mean score, surpassing evaluated open-weight demonstration-supervised and RL baselines without using any demonstrations. In controlled experiments, simulator diversity accelerates target-domain sample efficiency, reduces matched-suite OOD degradation, and strengthens closed-loop recovery from failed actions, while retaining the base model's average performance across seven general benchmarks.
Zero-shot deployment across four single- and dual-arm physical robot platforms, matching cloud frontier task reliability while accelerating end-to-end execution by $3.0{\times}\text{--}5.6{\times}$, further demonstrates that pairing a native 3D interaction harness with large-scale heterogeneous simulator RL offers a scalable path toward general-purpose physical manipulation.

\clearpage

\bibliographystyle{unsrtnat}
\bibliography{references}

@misc{tang2026pear,
  author       = {Jiaming Tang and Zhuoyang Zhang and Junxian Guo and Fangzhou Zhao and Yilong Zhao and Zekai Li and others},
  title        = {Training Reasoning Models in Simulation to Natively Use Real Robots},
  year         = {2026},
  howpublished = {arXiv:2611.18562},
  url          = {https://arxiv.org/abs/2611.18562},
  note         = {Preprint}
}

@misc{si2026pyruacoder,
  author       = {Ruiyang Si and Guodong Lv and Jiayu Huang and Haoqing Wang and Xiaoyi Zhang and Kewei Zhang and others},
  title        = {{PyRUA-Coder} 1.0: Towards a Real-Time Open-World Robot-Use Agent},
  year         = {2026},
  howpublished = {arXiv:2612.17172},
  url          = {https://arxiv.org/abs/2612.17172},
  note         = {Preprint}
}

@inproceedings{todorov2012mujoco,
  title={{MuJoCo}: A physics engine for model-based control},
  author={Todorov, Emanuel and Erez, Tom and Tassa, Yuval},
  booktitle={2012 IEEE/RSJ International Conference on Intelligent Robots and Systems},
  pages={5026--5033},
  year={2012},
  organization={IEEE},
  doi={10.1109/IROS.2012.6386109},
  url={https://doi.org/10.1109/IROS.2012.6386109}
}

@misc{li2026neso,
  author       = {Kehan Li and Kun Xiang and Zesen Cheng and Pengchong Qiao and Minghao Zhu and Bohan Hou and others},
  title        = {Neso: Unlocking Robot-Use Capability in {LLMs} Efficiently via Reinforcement Learning},
  year         = {2026},
  howpublished = {arXiv:2612.02557},
  url          = {https://arxiv.org/abs/2612.02557},
  note         = {Preprint}
}

@misc{liu2026robouniverse,
  author       = {Jinkun Liu and Yingze Wang and Situ Wang and Deyao Hong and Mingju Gao and Wenyi Li and others},
  title        = {{RoboUniverse-10K}: Toward the Scaling Era of Agentic Robotics via Real-to-Sim Environments},
  year         = {2026},
  howpublished = {arXiv:2611.31002},
  url          = {https://arxiv.org/abs/2611.31002},
  note         = {Preprint}
}

@misc{yu2025rlinf,
  author       = {Chao Yu and Yuanqing Wang and Zhen Guo and Hao Lin and Si Xu and Hongzhi Zang and others},
  title        = {{RLinf}: Flexible and Efficient Large-scale Reinforcement Learning via Macro-to-Micro Flow Transformation},
  year         = {2025},
  howpublished = {arXiv:2509.15965},
  url          = {https://arxiv.org/abs/2509.15965},
  note         = {Preprint}
}

@misc{zhou2025liberopro,
  author       = {Xueyang Zhou and Yangming Xu and Guiyao Tie and Yongchao Chen and Guowen Zhang and Duanfeng Chu and others},
  title        = {{LIBERO-PRO}: Towards Robust and Fair Evaluation of Vision-Language-Action Models Beyond Memorization},
  year         = {2025},
  howpublished = {arXiv:2510.03827},
  url          = {https://arxiv.org/abs/2510.03827},
  note         = {Preprint}
}

@misc{chen2025robotwin2,
  author       = {Tianxing Chen and Zanxin Chen and Baijun Chen and Zijian Cai and Yibin Liu and Zixuan Li and others},
  title        = {{RoboTwin} 2.0: A Scalable Data Generator and Benchmark with Strong Domain Randomization for Robust Bimanual Robotic Manipulation},
  year         = {2025},
  howpublished = {arXiv:2506.18088},
  url          = {https://arxiv.org/abs/2506.18088},
  note         = {Preprint}
}

@misc{robodojo2026,
  author       = {Tianxing Chen and Yue Chen and Zixuan Li and Junyuan Tang and Kailun Su and Haoran Lu and others},
  title        = {{RoboDojo}: A Unified Sim-and-Real Benchmark for Comprehensive Evaluation of Generalist Robot Manipulation Policies},
  year         = {2026},
  howpublished = {arXiv:2607.04434},
  url          = {https://arxiv.org/abs/2607.04434},
  note         = {Preprint}
}

@inproceedings{tao2024maniskill3,
  author    = {Stone Tao and Fanbo Xiang and Arth Shukla and Yuzhe Qin and Xander Hinrichsen and Xiaodi Yuan and others},
  title     = {Demonstrating {GPU} Parallelized Robot Simulation and Rendering for Generalizable Embodied {AI} with {ManiSkill3}},
  booktitle = {Proceedings of Robotics: Science and Systems (RSS)},
  year      = {2025},
  doi       = {10.15607/RSS.2025.XXI.021},
  url       = {https://roboticsproceedings.org/rss21/p021.html}
}

@inproceedings{yu2019metaworld,
  author    = {Tianhe Yu and Deirdre Quillen and Zhanpeng He and Ryan Julian and Karol Hausman and Chelsea Finn and others},
  title     = {{Meta-World}: A Benchmark and Evaluation for Multi-Task and Meta Reinforcement Learning},
  booktitle = {Proceedings of the 3rd Conference on Robot Learning (CoRL)},
  volume    = {100},
  pages     = {1094--1100},
  year      = {2020},
  url       = {https://proceedings.mlr.press/v100/yu20a.html}
}

@misc{sundaralingam2023curobo,
  author       = {Balakumar Sundaralingam and Siva Kumar Sastry Hari and Adam Fishman and Caelan Garrett and {Van Wyk}, Karl and Valts Blukis and others},
  title        = {{cuRobo}: Parallelized Collision-Free Minimum-Jerk Robot Motion Generation},
  year         = {2023},
  howpublished = {arXiv:2310.17274},
  url          = {https://arxiv.org/abs/2310.17274},
  note         = {Preprint}
}

@inproceedings{carion2025sam3,
  author    = {Nicolas Carion and Laura Gustafson and Yuan-Ting Hu and Shoubhik Debnath and Ronghang Hu and {Suris Coll-Vinent}, Didac and others},
  title     = {{SAM 3}: Segment Anything with Concepts},
  booktitle = {International Conference on Learning Representations (ICLR)},
  year      = {2026},
  url       = {https://proceedings.iclr.cc/paper_files/paper/2026/hash/e0982cbc81401df3430ee1ff780dc7a2-Abstract-Conference.html}
}

@article{deepseek2025r1,
  author  = {Daya Guo and Dejian Yang and Haowei Zhang and Junxiao Song and Peiyi Wang and Qihao Zhu and others},
  title   = {{DeepSeek-R1} incentivizes reasoning in {LLMs} through reinforcement learning},
  journal = {Nature},
  volume  = {645},
  pages   = {633--638},
  year    = {2025},
  doi     = {10.1038/s41586-025-09422-z},
  url     = {https://www.nature.com/articles/s41586-025-09422-z}
}

@misc{shao2024deepseekmath,
  author       = {Zhihong Shao and Peiyi Wang and Qihao Zhu and Runxin Xu and Junxiao Song and Xiao Bi and others},
  title        = {{DeepSeekMath}: Pushing the Limits of Mathematical Reasoning in Open Language Models},
  year         = {2024},
  howpublished = {arXiv:2402.03300},
  url          = {https://arxiv.org/abs/2402.03300},
  note         = {Preprint}
}

@inproceedings{liu2025drgrpo,
  author    = {Zichen Liu and Changyu Chen and Wenjun Li and Penghui Qi and Tianyu Pang and Chao Du and others},
  title     = {Understanding {R1-Zero}-Like Training: A Critical Perspective},
  booktitle = {Conference on Language Modeling (COLM)},
  year      = {2025},
  url       = {https://openreview.net/pdf/c2d5be4ed491c133ce7e6d094ae2d7a1a3dd7476.pdf}
}

@inproceedings{yu2025dapo,
  author    = {Qiying Yu and Zheng Zhang and Ruofei Zhu and Yufeng Yuan and Xiaochen Zuo and Yu Yue and others},
  title     = {{DAPO}: An Open-Source {LLM} Reinforcement Learning System at Scale},
  booktitle = {Advances in Neural Information Processing Systems (NeurIPS)},
  volume    = {38},
  pages     = {113222--113244},
  year      = {2025},
  url       = {https://proceedings.neurips.cc/paper_files/paper/2025/hash/a4277440d50f1f15d2cb4c14f7e0c0d2-Abstract-Conference.html}
}

@misc{schulman2017ppo,
  author       = {John Schulman and Filip Wolski and Prafulla Dhariwal and Alec Radford and Oleg Klimov},
  title        = {Proximal Policy Optimization Algorithms},
  year         = {2017},
  howpublished = {arXiv:1707.06347},
  url          = {https://arxiv.org/abs/1707.06347},
  note         = {Preprint}
}

@inproceedings{hilton2022batch,
  author    = {Jacob Hilton and Karl Cobbe and John Schulman},
  title     = {Batch Size-Invariance for Policy Optimization},
  booktitle = {Advances in Neural Information Processing Systems (NeurIPS)},
  volume    = {35},
  pages     = {17086--17098},
  year      = {2022},
  url       = {https://proceedings.neurips.cc/paper_files/paper/2022/hash/6ceb6c2150bbf46fd75528a6cd6be793-Abstract-Conference.html}
}

@inproceedings{sheng2024hybridflow,
  author    = {Guangming Sheng and Chi Zhang and Zilingfeng Ye and Xibin Wu and Wang Zhang and Ru Zhang and others},
  title     = {{HybridFlow}: A Flexible and Efficient {RLHF} Framework},
  booktitle = {Proceedings of the 20th European Conference on Computer Systems (EuroSys)},
  pages     = {1279--1297},
  year      = {2025},
  doi       = {10.1145/3689031.3696075},
  url       = {https://doi.org/10.1145/3689031.3696075}
}

@misc{shoeybi2019megatron,
  author       = {Mohammad Shoeybi and Mostofa Patwary and Raul Puri and Patrick LeGresley and Jared Casper and Bryan Catanzaro},
  title        = {{Megatron-LM}: Training Multi-Billion Parameter Language Models Using Model Parallelism},
  year         = {2019},
  howpublished = {arXiv:1909.08053},
  url          = {https://arxiv.org/abs/1909.08053},
  note         = {Preprint}
}

@inproceedings{shah2024fa3,
  author    = {Jay Shah and Ganesh Bikshandi and Ying Zhang and Vijay Thakkar and Pradeep Ramani and Tri Dao},
  title     = {{FlashAttention-3}: Fast and Accurate Attention with Asynchrony and Low-precision},
  booktitle = {Advances in Neural Information Processing Systems (NeurIPS)},
  volume    = {37},
  pages     = {68658--68685},
  year      = {2024},
  url       = {https://proceedings.neurips.cc/paper_files/paper/2024/hash/7ede97c3e082c6df10a8d6103a2eebd2-Abstract-Conference.html}
}

@inproceedings{yang2024gateddeltanet,
  author    = {Songlin Yang and Jan Kautz and Ali Hatamizadeh},
  title     = {{Gated Delta Networks}: Improving {Mamba2} with Delta Rule},
  booktitle = {International Conference on Learning Representations (ICLR)},
  year      = {2025},
  url       = {https://proceedings.iclr.cc/paper_files/paper/2025/hash/4904fad153f6434a7bcf04465d4be2cc-Abstract-Conference.html}
}

@misc{fan2026captain,
  author       = {Yijia Fan and Xilin He and Yilei Jiang and Dongming Wu and Jiaxu Wang and Xiangyu Yue},
  title        = {{CaPtain}: Post-Training Open Robot-Use Agents with a Physics Critic},
  year         = {2026},
  howpublished = {arXiv:2610.40799},
  url          = {https://arxiv.org/abs/2610.40799},
  note         = {Preprint}
}

@misc{hu2026roma,
  author       = {Siyuan Hu and Haiwen Diao and Kairui Hu and Weichen Fan and Ziwei Liu},
  title        = {{RoMA}: {VLM} as Universal Robot Policy via Environment Scaling},
  year         = {2026},
  howpublished = {arXiv:2611.41797},
  url          = {https://arxiv.org/abs/2611.41797},
  note         = {Preprint}
}

@misc{liu2026guava,
  author       = {Haowen Liu and Xirui Li and Shaoxiong Yao and Peng Shi and Tianyi Zhou and Jia-Bin Huang and others},
  title        = {Guava: Distilling Frontier {VLMs} into a Compact Agent through a Robotic Manipulation Harness},
  year         = {2026},
  howpublished = {arXiv:2606.18363},
  url          = {https://arxiv.org/abs/2606.18363},
  note         = {Preprint}
}

@misc{li2026motormind,
  author       = {Bingxuan Li and Siqi Song and Yizhuo Wu and Jiarui Yao and Tong Zhang and Huan Zhang},
  title        = {{MotorMind}: Scaffolding General Vision Language Models for Zero-Shot Robot Manipulation},
  year         = {2026},
  howpublished = {arXiv:2609.38078},
  url          = {https://arxiv.org/abs/2609.38078},
  note         = {Preprint}
}

@misc{chu2026openrua,
  author       = {Zhaoyang Chu and Earl T. Barr and {Le Goues}, Claire and Peter O'Hearn and Mark Harman and Federica Sarro and others},
  title        = {{OpenRUA}: Robot-Use Agents Are Zero-Shot Visuomotor Policies},
  year         = {2026},
  howpublished = {arXiv:2610.02459},
  url          = {https://arxiv.org/abs/2610.02459},
  note         = {Preprint}
}

@misc{zhang2026harnessvla,
  author       = {Yixian Zhang and Huanming Zhang and Feng Gao and Xiao Li and Zhihao Liu and Yi Nie and others},
  title        = {{Harness VLA}: Steering Frozen {VLAs} into Reliable Manipulation Primitives via Memory-Guided Agents},
  year         = {2026},
  howpublished = {arXiv:2607.08448},
  url          = {https://arxiv.org/abs/2607.08448},
  note         = {Preprint}
}

@misc{si2026pyrualean,
  author       = {Ruiyang Si and Jianxin Bi and Shunyu Yang and Rui Ni and Wenbo Huang and Qiang Wang and others},
  title        = {Fewer Tokens, Better Action: {GPT-6 Astra} Robot Agents with 14\% Higher Success Rate but 65\% Fewer Tokens},
  year         = {2026},
  howpublished = {arXiv:2610.01939},
  url          = {https://arxiv.org/abs/2610.01939},
  note         = {Preprint}
}

@misc{dreamzero2026,
  author       = {Seonghyeon Ye and Yunhao Ge and Kaiyuan Zheng and Shenyuan Gao and Sihyun Yu and George Kurian and others},
  title        = {World Action Models are Zero-shot Policies},
  year         = {2026},
  howpublished = {arXiv:2602.15922},
  url          = {https://arxiv.org/abs/2602.15922},
  note         = {Preprint}
}

@misc{bjorck2025gr00t,
  author       = {Johan Bjorck and Fernando Castañeda and Nikita Cherniadev and Xingye Da and Runyu Ding and Linxi "Jim" Fan and others},
  title        = {{GR00T N1}: An Open Foundation Model for Generalist Humanoid Robots},
  year         = {2025},
  howpublished = {arXiv:2503.14734},
  url          = {https://arxiv.org/abs/2503.14734},
  note         = {Preprint}
}

@misc{gemini2025robotics,
  author       = {{Gemini Robotics Team} and Saminda Abeyruwan and Joshua Ainslie and Jean-Baptiste Alayrac and Montserrat Gonzalez Arenas and Travis Armstrong and others},
  title        = {{Gemini Robotics}: Bringing {AI} into the Physical World},
  year         = {2025},
  howpublished = {arXiv:2503.20020},
  url          = {https://arxiv.org/abs/2503.20020},
  note         = {Preprint}
}

@misc{bai2025qwen3vl,
  author       = {Shuai Bai and Yuxuan Cai and Ruizhe Chen and Keqin Chen and Xionghui Chen and Zesen Cheng and others},
  title        = {{Qwen3-VL} Technical Report},
  year         = {2025},
  howpublished = {arXiv:2511.21631},
  url          = {https://arxiv.org/abs/2511.21631},
  note         = {Preprint}
}

@misc{qwen2026qwen38,
  author       = {{Qwen Team}},
  title        = {{Qwen3.8-27B}},
  year         = {2026},
  url          = {https://huggingface.co/Qwen/Qwen3.8-27B}
}

@misc{qin2025uitars,
  author       = {Yujia Qin and Yining Ye and Junjie Fang and Haoming Wang and Shihao Liang and Shizuo Tian and others},
  title        = {{UI-TARS}: Pioneering Automated {GUI} Interaction with Native Agents},
  year         = {2025},
  howpublished = {arXiv:2501.12326},
  url          = {https://arxiv.org/abs/2501.12326},
  note         = {Preprint}
}

@misc{wang2025uitars2,
  author       = {Haoming Wang and Haoyang Zou and Huatong Song and Jiazhan Feng and Junjie Fang and Junting Lu and others},
  title        = {{UI-TARS-2} Technical Report: Advancing {GUI} Agent with Multi-Turn Reinforcement Learning},
  year         = {2025},
  howpublished = {arXiv:2509.02544},
  url          = {https://arxiv.org/abs/2509.02544},
  note         = {Preprint}
}

@inproceedings{liang2023codeaspolicies,
  author    = {Jacky Liang and Wenlong Huang and Fei Xia and Peng Xu and Karol Hausman and Brian Ichter and others},
  title     = {{Code as Policies}: Language Model Programs for Embodied Control},
  booktitle = {IEEE International Conference on Robotics and Automation (ICRA)},
  pages     = {9493--9500},
  publisher = {IEEE},
  year      = {2023},
  doi       = {10.1109/ICRA48891.2023.10160591},
  url       = {https://doi.org/10.1109/ICRA48891.2023.10160591}
}

@inproceedings{kwon2023vllm,
  author    = {Woosuk Kwon and Zhuohan Li and Siyuan Zhuang and Ying Sheng and Lianmin Zheng and Cody Hao Yu and others},
  title     = {Efficient Memory Management for Large Language Model Serving with {PagedAttention}},
  booktitle = {Proceedings of the 29th Symposium on Operating Systems Principles (SOSP)},
  pages     = {611--626},
  publisher = {ACM},
  year      = {2023},
  doi       = {10.1145/3600006.3613165},
  url       = {https://doi.org/10.1145/3600006.3613165}
}

@misc{agentark2026,
  author       = {{AgentArk Contributors}},
  title        = {{AgentArk}: An Open-Ended Training and Evaluation Environment for Multimodal Agents},
  year         = {2026},
  url          = {https://github.com/P90-RushB/AgentArk},
  note         = {Task 107 ({RobotPainting})}
}

@misc{zhang2026lento,
  author       = {Yixian Zhang and Yi Nie and Zuojun Li and Huanming Zhang and Jing Wei and Zhipeng Hu and others},
  title        = {Lento 1.0: Unlocking Real-time Generalist Robot-Use Agents via Minimal-Complete Interfaces},
  year         = {2026},
  howpublished = {arXiv:2612.18627v2},
  url          = {https://arxiv.org/abs/2612.18627v2},
  note         = {Preprint}
}

@misc{qiu2026prime,
  author       = {Xiaowen Qiu and Qinhong Zhou and Diyi Hu and Keyue Jiang and Zeyuan Yang and Yuncong Yang and others},
  title        = {Scaling Robotic Problem Solving Agents through {RL} in Programmable Physical Worlds},
  year         = {2026},
  howpublished = {arXiv:2612.33800},
  url          = {https://arxiv.org/abs/2612.33800},
  note         = {Preprint}
}

@misc{guo2026fastrua,
  author       = {Yanjiang Guo and Haodong Yan and Zhide Zhong and Tun Ban and Jingyue Gao and Xiang Ji and others},
  title        = {Fast-{RUA}: Post-Training a Real-Time Robot-Use Agent},
  year         = {2026},
  howpublished = {arXiv:2612.06021},
  url          = {https://arxiv.org/abs/2612.06021},
  note         = {Preprint}
}

@misc{wang2026nativerua,
  author       = {Zidong Wang and Bolun Wang and Zile Wang and Runjia Qian and Guanjie Chen and Fan Xie and others},
  title        = {Native-{RUA}: Learning to Use Robots Beyond Action Policies},
  year         = {2026},
  howpublished = {arXiv:2612.28879},
  url          = {https://arxiv.org/abs/2612.28879},
  note         = {Preprint}
}

@misc{openai2026astra,
  author       = {{OpenAI}},
  title        = {{GPT-6 Astra}: A New Generation of Intelligence},
  year         = {2026},
  url          = {https://openai.com/index/gpt-6-astra/}
}

@misc{claude2026fable,
  author       = {{Anthropic}},
  title        = {Introducing {Claude Fable 5.2} and {Claude Mythos 5.2}},
  year         = {2026},
  url          = {https://www.anthropic.com/claude-fable-and-mythos-5-2}
}

@misc{isola2026rua,
  author       = {Phillip Isola},
  title        = {Robot-Use Agents},
  year         = {2026},
  url          = {https://web.mit.edu/phillipi/www/writing/robot-use-agents.html}
}

@inproceedings{liu2023libero,
  author    = {Bo Liu and Yifeng Zhu and Chongkai Gao and Yihao Feng and Qiang Liu and Yuke Zhu and others},
  title     = {{LIBERO}: Benchmarking Knowledge Transfer for Lifelong Robot Learning},
  booktitle = {Advances in Neural Information Processing Systems (NeurIPS)},
  volume    = {36},
  pages     = {44776--44791},
  year      = {2023},
  url       = {https://proceedings.neurips.cc/paper_files/paper/2023/hash/8c3c666820ea055a77726d66fc7d447f-Abstract-Datasets_and_Benchmarks.html},
  note      = {Datasets and Benchmarks Track}
}

@inproceedings{yang2026robolab,
  author    = {Xuning Yang and Rishit Dagli and Alex Zook and Hugo Hadfield and Ankit Goyal and Stan Birchfield and others},
  title     = {{RoboLab}: A High-Fidelity Simulation Benchmark for Analysis of Task Generalist Policies},
  booktitle = {Proceedings of Robotics: Science and Systems (RSS)},
  year      = {2026},
  doi       = {10.15607/RSS.2026.XXII.096},
  url       = {https://www.roboticsproceedings.org/rss22/p096.html}
}

@inproceedings{black2025pi05,
  author    = {Kevin Black and Noah Brown and James Darpinian and Karan Dhabalia and Danny Driess and Adnan Esmail and others},
  title     = {$\pi_{0.5}$: A Vision-Language-Action Model with Open-World Generalization},
  booktitle = {Proceedings of the 9th Conference on Robot Learning (CoRL)},
  volume    = {305},
  pages     = {17--40},
  year      = {2025},
  url       = {https://proceedings.mlr.press/v305/black25a.html}
}

@inproceedings{kim2025openvla,
  author    = {Moo Jin Kim and Karl Pertsch and Siddharth Karamcheti and Ted Xiao and Ashwin Balakrishna and Suraj Nair and others},
  title     = {{OpenVLA}: An Open-Source Vision-Language-Action Model},
  booktitle = {Proceedings of the 8th Conference on Robot Learning (CoRL)},
  volume    = {270},
  pages     = {2679--2713},
  year      = {2025},
  url       = {https://proceedings.mlr.press/v270/kim25c.html}
}

@inproceedings{zitkovich2023rt2,
  author    = {Brianna Zitkovich and Tianhe Yu and Sichun Xu and Peng Xu and Ted Xiao and Fei Xia and others},
  title     = {{RT-2}: Vision-Language-Action Models Transfer Web Knowledge to Robotic Control},
  booktitle = {Proceedings of the 7th Conference on Robot Learning (CoRL)},
  volume    = {229},
  pages     = {2165--2183},
  year      = {2023},
  url       = {https://proceedings.mlr.press/v229/zitkovich23a.html}
}

@inproceedings{zawalski2025ecot,
  author    = {Micha{\l} Zawalski and William Chen and Karl Pertsch and Oier Mees and Chelsea Finn and Sergey Levine},
  title     = {Robotic Control via Embodied Chain-of-Thought Reasoning},
  booktitle = {Proceedings of the 8th Conference on Robot Learning (CoRL)},
  volume    = {270},
  pages     = {3157--3181},
  year      = {2025},
  url       = {https://proceedings.mlr.press/v270/zawalski25a.html}
}

@inproceedings{yao2023react,
  author    = {Shunyu Yao and Jeffrey Zhao and Dian Yu and Nan Du and Izhak Shafran and Karthik Narasimhan and others},
  title     = {{ReAct}: Synergizing Reasoning and Acting in Language Models},
  booktitle = {International Conference on Learning Representations (ICLR)},
  year      = {2023},
  url       = {https://openreview.net/forum?id=WE_vluYUL-X}
}

@inproceedings{zheng2024sglang,
  author    = {Lianmin Zheng and Liangsheng Yin and Zhiqiang Xie and Chuyue Sun and Jeff Huang and Cody H. Yu and others},
  title     = {{SGLang}: Efficient Execution of Structured Language Model Programs},
  booktitle = {Advances in Neural Information Processing Systems (NeurIPS)},
  volume    = {37},
  pages     = {62557--62583},
  year      = {2024},
  url       = {https://proceedings.neurips.cc/paper_files/paper/2024/hash/724be4472168f31ba1c9ac630f15dec8-Abstract-Conference.html}
}

@inproceedings{leviathan2023speculative,
  author    = {Yaniv Leviathan and Matan Kalman and Yossi Matias},
  title     = {Fast Inference from Transformers via Speculative Decoding},
  booktitle = {Proceedings of the 40th International Conference on Machine Learning (ICML)},
  volume    = {202},
  pages     = {19274--19286},
  year      = {2023},
  url       = {https://proceedings.mlr.press/v202/leviathan23a.html}
}

@inproceedings{yang2024sweagent,
  author    = {John Yang and Carlos Jimenez and Alexander Wettig and Kilian Lieret and Shunyu Yao and Karthik Narasimhan and others},
  title     = {{SWE-agent}: Agent-Computer Interfaces Enable Automated Software Engineering},
  booktitle = {Advances in Neural Information Processing Systems (NeurIPS)},
  volume    = {37},
  pages     = {50528--50652},
  year      = {2024},
  url       = {https://proceedings.neurips.cc/paper_files/paper/2024/hash/5a7c947568c1b1328ccc5230172e1e7c-Abstract-Conference.html}
}

@inproceedings{bai2024digirl,
  author    = {Hao Bai and Yifei Zhou and Mert Cemri and Jiayi Pan and Alane Suhr and Sergey Levine and others},
  title     = {{DigiRL}: Training In-the-Wild Device-Control Agents with Autonomous Reinforcement Learning},
  booktitle = {Advances in Neural Information Processing Systems (NeurIPS)},
  volume    = {37},
  pages     = {12461--12495},
  year      = {2024},
  url       = {https://proceedings.neurips.cc/paper_files/paper/2024/hash/1704ddd0bb89f159dfe609b32c889995-Abstract-Conference.html}
}

@inproceedings{qi2025webrl,
  author    = {Zehan Qi and Xiao Liu and Iat Long Iong and Hanyu Lai and Xueqiao Sun and Jiadai Sun and others},
  title     = {{WebRL}: Training {LLM} Web Agents via Self-Evolving Online Curriculum Reinforcement Learning},
  booktitle = {International Conference on Learning Representations (ICLR)},
  year      = {2025},
  url       = {https://proceedings.iclr.cc/paper_files/paper/2025/hash/c66e1fcc9691aae706250638f36f681b-Abstract-Conference.html}
}

@inproceedings{yue2025mmmupro,
  author    = {Xiang Yue and Tianyu Zheng and Yuansheng Ni and Yubo Wang and Kai Zhang and Shengbang Tong and others},
  title     = {{MMMU-Pro}: A More Robust Multi-Discipline Multimodal Understanding Benchmark},
  booktitle = {Proceedings of the 63rd Annual Meeting of the Association for Computational Linguistics (ACL), Volume 1: Long Papers},
  pages     = {15134--15186},
  year      = {2025},
  doi       = {10.18653/v1/2025.acl-long.736},
  url       = {https://aclanthology.org/2025.acl-long.736/}
}

@inproceedings{pyatkin2025ifbench,
  author    = {Valentina Pyatkin and Saumya Malik and Victoria Graf and Hamish Ivison and Shengyi Huang and Pradeep Dasigi and others},
  title     = {Generalizing Verifiable Instruction Following},
  booktitle = {Advances in Neural Information Processing Systems (NeurIPS)},
  volume    = {38},
  pages     = {54870--54896},
  year      = {2025},
  url       = {https://proceedings.neurips.cc/paper_files/paper/2025/hash/46499a0622ecf568b72d17b61e45dbd5-Abstract-Datasets_and_Benchmarks_Track.html},
  note      = {Datasets and Benchmarks Track}
}

@inproceedings{jain2025livecodebench,
  author    = {Naman Jain and King Han and Alex Gu and Wen-Ding Li and Fanjia Yan and Tianjun Zhang and others},
  title     = {{LiveCodeBench}: Holistic and Contamination Free Evaluation of Large Language Models for Code},
  booktitle = {International Conference on Learning Representations (ICLR)},
  year      = {2025},
  url       = {https://proceedings.iclr.cc/paper_files/paper/2025/hash/94074dd5a072d28ff75a76dabed43767-Abstract-Conference.html}
}

@inproceedings{ghosh2021epistemic,
  author    = {Dibya Ghosh and Jad Rahme and Aviral Kumar and Amy Zhang and Ryan P. Adams and Sergey Levine},
  title     = {Why Generalization in {RL} is Difficult: Epistemic {POMDPs} and Implicit Partial Observability},
  booktitle = {Advances in Neural Information Processing Systems (NeurIPS)},
  volume    = {34},
  pages     = {23590--23603},
  year      = {2021},
  url       = {https://arxiv.org/abs/2107.06277}
}

@inproceedings{song2020observational,
  author    = {Xingyou Song and Yiding Jiang and Stephen Tu and Yilun Du and Behnam Neyshabur},
  title     = {Observational Overfitting in Reinforcement Learning},
  booktitle = {International Conference on Learning Representations (ICLR)},
  year      = {2020},
  url       = {https://arxiv.org/abs/1912.02975}
}

@inproceedings{chu2025sftmemorizes,
  author    = {Tianzhe Chu and Yuexiang Zhai and Jihan Yang and Shengbang Tong and Saining Xie and Dale Schuurmans and others},
  title     = {{SFT} Memorizes, {RL} Generalizes: A Comparative Study of Foundation Model Post-Training},
  booktitle = {Proceedings of the 42nd International Conference on Machine Learning (ICML)},
  volume    = {267},
  pages     = {10818--10838},
  year      = {2025},
  url       = {https://proceedings.mlr.press/v267/chu25c.html}
}

@inproceedings{ada2023humantimescale,
  author    = {Jakob Bauer and Kate Baumli and Feryal Behbahani and Avishkar Bhoopchand and Nathalie Bradley-Schmieg and Michael Chang and others},
  title     = {Human-Timescale Adaptation in an Open-Ended Task Space},
  booktitle = {Proceedings of the 40th International Conference on Machine Learning (ICML)},
  volume    = {202},
  pages     = {1887--1935},
  year      = {2023},
  url       = {https://proceedings.mlr.press/v202/bauer23a.html}
}

@inproceedings{cheng2025guru,
  author    = {Jorge (Zhoujun) Cheng and Shibo Hao and Tianyang Liu and Fan Zhou and Yutao Xie and Feng Yao and others},
  title     = {Revisiting Reinforcement Learning for {LLM} Reasoning from A Cross-Domain Perspective},
  booktitle = {Advances in Neural Information Processing Systems (NeurIPS)},
  volume    = {38},
  pages     = {148885--148905},
  year      = {2025},
  url       = {https://proceedings.neurips.cc/paper_files/paper/2025/hash/c2f71567cd53464161cab3336e8fc865-Abstract-Datasets_and_Benchmarks_Track.html},
  note      = {Datasets and Benchmarks Track}
}

@misc{zhang2025agentrl,
  author       = {Hanchen Zhang and Xiao Liu and Bowen Lv and Xueqiao Sun and Bohao Jing and Iat Long Iong and others},
  title        = {{AgentRL}: Scaling Agentic Reinforcement Learning with a Multi-Turn, Multi-Task Framework},
  year         = {2025},
  howpublished = {arXiv:2510.04206},
  url          = {https://arxiv.org/abs/2510.04206},
  note         = {Preprint}
}

@inproceedings{espeholt2018impala,
  author    = {Lasse Espeholt and Hubert Soyer and Remi Munos and Karen Simonyan and Vlad Mnih and Tom Ward and others},
  title     = {{IMPALA}: Scalable Distributed Deep-{RL} with Importance Weighted Actor-Learner Architectures},
  booktitle = {Proceedings of the 35th International Conference on Machine Learning (ICML)},
  volume    = {80},
  pages     = {1407--1416},
  year      = {2018},
  url       = {https://proceedings.mlr.press/v80/espeholt18a.html}
}

@misc{qwen2026qwen38config,
  author       = {{Qwen Team}},
  title        = {{Qwen3.8-27B} model configuration},
  year         = {2026},
  url          = {https://huggingface.co/Qwen/Qwen3.8-27B/blob/main/config.json}
}

@misc{ling2025ring,
  author       = {{Ling Team} and Anqi Shen and Baihui Li and Bin Hu and Bin Jing and Cai Chen and others},
  title        = {Every Step Evolves: Scaling Reinforcement Learning for Trillion-Scale Thinking Model},
  year         = {2025},
  howpublished = {arXiv:2510.18855},
  url          = {https://arxiv.org/abs/2510.18855},
  note         = {Preprint}
}

@inproceedings{rein2024gpqa,
  author    = {David Rein and Betty Li Hou and Asa Cooper Stickland and Jackson Petty and Richard Yuanzhe Pang and Julien Dirani and others},
  title     = {{GPQA}: A Graduate-Level {Google}-Proof {Q\&A} Benchmark},
  booktitle = {Conference on Language Modeling (COLM)},
  year      = {2024},
  url       = {https://openreview.net/forum?id=Ti67584b98}
}

@misc{xai2024realworldqa,
  author       = {{xAI}},
  title        = {{Grok-1.5} Vision Preview},
  year         = {2024},
  url          = {https://x.ai/news/grok-1.5v},
  note         = {Release of {RealWorldQA}}
}

@misc{nvidiaMegatronBridge,
  author       = {{NVIDIA}},
  title        = {{Megatron Bridge}},
  year         = {2026},
  url          = {https://github.com/NVIDIA-NeMo/Megatron-Bridge},
  note         = {Accessed December 24, 2026}
}

@misc{evalscope113,
  author       = {{ModelScope Team}},
  title        = {{EvalScope} evaluation framework, version 1.13.0},
  year         = {2026},
  url          = {https://evalscope.readthedocs.io/en/v1.13.0/}
}

@misc{evalscopeAime26,
  author       = {{ModelScope Team}},
  title        = {{AIME-2026} benchmark specification},
  year         = {2026},
  url          = {https://evalscope.readthedocs.io/en/v1.13.0/benchmarks/aime26.html}
}

@misc{evalscopeLcb,
  author       = {{ModelScope Team}},
  title        = {{Live-Code-Bench} benchmark specification},
  year         = {2026},
  url          = {https://evalscope.readthedocs.io/en/v1.13.0/benchmarks/live_code_bench.html}
}

\clearpage
\appendix
% sections/99_appendix.tex — Appendices A–F (Clarified Appendix E + Flagship Appendix F Case/Pattern/Failure Analysis, paper-v9)

% tabA08_to_A19_appendix.tex — Modular Table Definitions for Appendices A–G (paper-v11)

% -------------------------------------------------------------------------
% Table 7 (Appendix A): RUA-R1 Model and System Reference Card
% -------------------------------------------------------------------------
\newcommand{\ruatableModelCard}{%
\begin{table}[H]
\centering
\caption{\textbf{\ruarone{} Model, Interface, Training, and Serving Reference Card.} Consolidated specification of the foundation backbone, native \ruaharness{}, two-stage pure-RL recipe, hybrid infrastructure, and unified evaluation scope.}
\label{tab:model_card}
\footnotesize
\setlength{\tabcolsep}{5pt}
\renewcommand{\arraystretch}{1.18}
\begin{tabularx}{\textwidth}{@{}L{3.5cm}X@{}}
\toprule
\textbf{Attribute} & \textbf{Specification} \\
\midrule
\groupheader{2}{1. Foundation Backbone \& Compound Perception Stack}
Base VLM Backbone & \qwenbase{}~\cite{qwen2026qwen38,qwen2026qwen38config} (27B hybrid Gated-DeltaNet~\cite{yang2024gateddeltanet} + full-attention Transformer with native multimodal vision encoder and NEXTN multi-token prediction head) \\
Auxiliary Visual Grounder & Frozen SAM3~\cite{carion2025sam3} (co-hosted HTTP inference service for text \texttt{prompt} and 2D \texttt{point} instance mask queries) \\
Precision \& Context Window & BF16 weights \& vision encoder; $65{,}536$-token online RL window ($48{,}000$ compaction) scaled to $131{,}072$ tokens ($115{,}000$ compaction) at deployment; $8{,}192$-token max single-turn completion \\
\midrule
\groupheader{2}{2. Geometrically Grounded \ruaharness{}}
World Coordinate Frame & Right-handed mounting-base frame ($+X$ forward, $+Y$ left, $+Z$ up; linear coordinates in centimeters, fixed-axis $(\mathrm{roll},\mathrm{pitch},\mathrm{yaw})$ in radians); single-arm base origin or dual-arm base midpoint $o_{\mathrm{base}}=\frac{1}{2}(o_L+o_R)$; $+Z_{\mathrm{tool}}$ approach and $+X_{\mathrm{tool}}$ jaw-closing axis \\
End-Effector \& Gripper & Inner-pad grasp contact TCP; normalized $\mathrm{opening}\in[0,1]$ paired with physical jaw clearance \texttt{jaw\_mm} ($\mathrm{mm}$) \\
Dual Decision Space ($\Uperc \sqcup \Uact$) & Single tool call per turn: read-only $\Uperc = \{\texttt{view\_env}, \texttt{segment}, \texttt{back\_project}\}$ (\texttt{world\_xyz}, \texttt{top\_z\_cm}, \texttt{size\_xyz\_cm}, \texttt{axis\_yaw}; \texttt{segment}/\texttt{back\_project} omitted in pure-2D ArkPaint); contact-non-blocking chunked $\Uact = \{\texttt{execute\_actions}\}$ (\texttt{move\_to}, \texttt{set\_gripper}; $K_{\max}=4$, or $16$ timed brush waypoints plus \texttt{submit\_painting} in ArkPaint) + selective \texttt{observe} \\
Dynamic Context Compaction & Anchor-preserving sliding-window compaction pinning \texttt{step=0} views while retaining a trailing window of dialogue messages (\texttt{keep\_messages}), visual observation turns (\texttt{keep\_recent\_images}), and reasoning traces (\texttt{keep\_recent\_thinking}), denoted \texttt{keep=$6/2/2$} at $B_{\mathrm{comp}}=48\text{k}$ during RL and \texttt{keep=$10/4/4$} at $B_{\mathrm{comp}}=115\text{k}$ during deployment; partitioned into prefix-aligned RL training chains \\
\midrule
\groupheader{2}{3. Pure-Simulation Asynchronous RL Recipe (\rlinf{}, Zero SFT / Zero Demonstrations)}
Optimization Objective & Dr.GRPO~\cite{liu2025drgrpo} ($A_i = R_i - \bar{R}_g$, no std division) + penalty-free task-reward group filtering (subgoal process rewards capped at $0.5$ on unsuccessful episodes) + group-sign invalid-turn masking + 3-Policy Decoupled TIS ($\Ctis=2.0$) \& bilateral IcePop~\cite{ling2025ring} ($[0.2, 5.0]$) with pre-filter token denominator $n_j$ \\
Curriculum Budget & \textbf{\stepsSTwo{} total update steps} at effective batch $128\times 8 = 1{,}024$ post-filter trajectories/step ($0$ SFT trajectories, $40$-turn default horizon [$60$ in RoboDojo, $80$ in ArkPaint], staleness bound of $4$ update steps on earliest turn version), constant $\text{lr}=1.0\times 10^{-6}$ across both stages with two-pass per-simulator batch quotas $[G_{\min}^{(e)}, G_{\max}^{(e)}]$: Stage~1 (Steps~$1\text{--}\stepsSOne{}$, 5 foundation single-arm \& brushwork sims) $\to$ Stage~2 (Steps~$66\text{--}\stepsSTwo{}$, continuing across all 7 single+bimanual training sims incl.\ RoboTwin~2.0 \& RoboDojo + Frontier Sampler $[0.10, 0.85]$) \\
\midrule
\groupheader{2}{4. Hybrid RL Infrastructure \& Training Compute}
Collocated RL Compute & Shared NVIDIA H100 RL GPU pool colocating SGLang~0.5.22~\cite{zheng2024sglang} rollout serving ($\text{TP}=4$, FlashAttention-3~\cite{shah2024fa3}, NEXTN MTP~\cite{qwen2026qwen38config,leviathan2023speculative}, rebalanced recurrent/KV pools) with Megatron Bridge~\cite{nvidiaMegatronBridge} actor updates ($\text{TP}=4, \text{CP}=2$, cuDNN FusedAttention, \texttt{HybridDeviceOptimizer}, locality-preserving FLOP-balanced DP, actor-side prefix folding, response-only logit projection) \\
Disaggregated \simpool{} & Spatially disaggregated persistent simulator nodes with dedicated GPUs for IsaacLab and Isaac~Sim pools and shared GPUs for lighter pools + cuRobo/SAM3, live VRAM admission, episode-granularity early slot release, and quota-driven $1.3\times$ ready-buffer backpressure \\
Total Training Compute & \textbf{\totalGPUHours{} NVIDIA H100 GPU-hours} (inclusive of both RL compute nodes and disaggregated simulation nodes) \\
\midrule
\groupheader{2}{5. Evaluation \& Physical Deployment Scope ($128\text{k}$ Context, \texttt{keep=10/4/4}, $100$ Turns, $T=0.6, \text{top-}p=0.90, \text{top-}k=20$)}
Simulation \& General Suites & 9 simulation benchmarks spanning 8 simulators (5 simulation stacks) and 11 morphologies: LIBERO ($200$, in-pool ID), LIBERO-PRO ($780$), RoboLab-120 ($240$), RoboTwin~2.0 ($249$ valid / $250$ scheduled), RoboDojo ($270$), Meta-World ($275$), ManiSkill~3 ($220$), ArkPaint ($30$), and RoboUniverse ($200$), plus 7 general multimodal and reasoning benchmarks ($3{,}554$ questions per model) \\
Physical Platforms & Zero-shot deployment on Single-Arm Franka FR3, Dual-Arm Franka, Bimanual ARX X5, and Single-Arm YAM \\
\bottomrule
\end{tabularx}
\end{table}%
}

% -------------------------------------------------------------------------
% Table 8 (Appendix B): Two-Stage Training Seeds and Per-Step Batch Quotas
% -------------------------------------------------------------------------
\newcommand{\ruatableTrainCurriculum}{%
\begin{table}[H]
\centering
\caption{\textbf{Two-Stage Training Splits, Scene Counts, and Per-Step Group Quotas Across All Seven Training Simulators.} Each stage lists task count, seed/layout split, exact training scene count (summing to $218$ tasks and $7{,}650$ scenes in Stage~1, and $332$ tasks and $13{,}890$ scenes in Stage~2), and per-step valid-group quota bounds $[G_{\min}^{(e)}, G_{\max}^{(e)}]$ ($B_{\mathrm{step}}=128$).}
\label{tab:train_curriculum}
\footnotesize
\setlength{\tabcolsep}{3.6pt}
\renewcommand{\arraystretch}{1.20}
\begin{tabularx}{\textwidth}{@{}L{2.50cm}YYYY@{}}
\toprule
& \multicolumn{2}{c}{\textbf{Stage 1 (Steps 1--\stepsSOne{}: 218 Tasks, 7,650 Scenes)}} & \multicolumn{2}{c}{\textbf{Stage 2 (Steps 66--\stepsSTwo{}: 332 Tasks, 13,890 Scenes)}} \\
\cmidrule(lr){2-3}\cmidrule(l){4-5}
\textbf{Simulator} & \textbf{Train Split (Scenes)} & \textbf{Min / Max Groups} & \textbf{Train Split (Scenes)} & \textbf{Min / Max Groups} \\
\midrule
\textbf{LIBERO}~\cite{liu2023libero} & $30\times\texttt{0..49}$ ($1{,}500$) & 20 / 48 & $40\times\texttt{0..49}$ ($2{,}000$) & 20 / 43 \\
\textbf{RoboLab-120}~\cite{yang2026robolab} & $120\times\texttt{0..19}$ ($2{,}400$) & 2 / 36 & $120\times\texttt{0..19}$ ($2{,}400$) & 10 / 34 \\
\textbf{ManiSkill 3}~\cite{tao2024maniskill3} & $22\times\texttt{0..49}$ ($1{,}100$) & 16 / 38 & $22\times\texttt{0..49}$ ($1{,}100$) & 4 / 10 \\
\textbf{Meta-World}~\cite{yu2019metaworld} & $45\times\texttt{0..49}$ ($2{,}250$) & 14 / 24 & $45\times\texttt{0..49}$ ($2{,}250$) & 6 / 12 \\
\textbf{ArkPaint}~\cite{agentark2026} & 1 task, Tier S1 ($400$) & 12 / 26 & 1 task, Tiers S1--S2 ($900$) & 4 / 8 \\
\textbf{RoboTwin 2.0}~\cite{chen2025robotwin2} & \na & \na & $50\times 40$ seeds$^{\ast}$ ($2{,}000$) & 20 / 47 \\
\textbf{RoboDojo}~\cite{robodojo2026} & \na & \na & $54\times 3\times\texttt{0..19}$ ($3{,}240$) & 2 / 14 \\
\bottomrule
\end{tabularx}
\vspace{2pt}
{\scriptsize \raggedright \textit{Notes:} $^{\ast}$RoboTwin~2.0 selects $40$ collision-verified seeds per task from seed pool \texttt{0..1133}; RoboDojo expands $54$ task settings across $3$ official seeds (\texttt{0..2}) and $20$ layouts (\texttt{0..19}). In Section~\ref{sec:exp_scaling}'s controlled ablations ($B_{\mathrm{step}}=128$), \texttt{1-Sim} trains on LIBERO ($1{,}500$ scenes, quota $128/128$), and \texttt{2-Sim} pairs LIBERO ($1{,}500$ scenes, quota $64/90$) with $2$ RoboDojo task families (\texttt{general\_pickup} and \texttt{align\_blocks}, $318$ non-overlapping scenes, quota $38/64$; $1{,}818$ total scenes).\par}
\end{table}%
}

% -------------------------------------------------------------------------
% Table 9 (Appendix B): End-to-End Episode Completion Time Distribution Across Seven Training Simulators
% -------------------------------------------------------------------------
\newcommand{\ruatableRuntimeSkew}{%
\begin{table}[H]
\centering
\caption{\textbf{Observed End-to-End Closed-Loop Episode Duration Skew Across the Seven Training Simulators.} Profiled under a unified $100$-turn closed-loop horizon across all seven training simulators (reflecting combined engine physics, rendering, motion-planning, VLM generation, and task-horizon differences without per-simulator $40$/$60$/$80$-turn training caps; excluding evaluation-only RoboUniverse). Columns report median interaction turns, wall-clock duration mean and percentiles in seconds, and relative median duration skew normalized to LIBERO.}
\label{tab:runtime_skew}
\footnotesize
\setlength{\tabcolsep}{4.0pt}
\renewcommand{\arraystretch}{1.18}
\begin{tabularx}{\textwidth}{@{}L{2.45cm}L{3.25cm}YYYYYY@{}}
\toprule
\textbf{Simulator} & \textbf{Physics \& Rendering} & \textbf{Med.\ Turns} & \textbf{Mean (s)} & \textbf{P50 (s)} & \textbf{P90 (s)} & \textbf{P95 (s)} & \textbf{P50 Skew} \\
\midrule
\textbf{LIBERO}~\cite{liu2023libero} & MuJoCo + OpenGL & 7.0 & 186.8 & 46.4 & 890.0 & 975.6 & $1.0\times$ \\
\textbf{Meta-World}~\cite{yu2019metaworld} & MuJoCo + OpenGL & 16.0 & 311.7 & 112.1 & 817.8 & 973.6 & $2.4\times$ \\
\textbf{ManiSkill 3}~\cite{tao2024maniskill3} & SAPIEN & 19.0 & 335.2 & 152.0 & 854.1 & 929.3 & $3.3\times$ \\
\textbf{RoboTwin 2.0}~\cite{chen2025robotwin2} & SAPIEN + cuRobo & 12.0 & 411.4 & 209.0 & 1,171.7 & 1,611.8 & $4.5\times$ \\
\textbf{ArkPaint}~\cite{agentark2026} & Unity AgentArk & 24.0 & 636.9 & 416.5 & 1,364.6 & 1,442.5 & $9.0\times$ \\
\textbf{RoboLab-120}~\cite{yang2026robolab} & IsaacLab / PhysX 5 RTX & 22.5 & 1,418.1 & 737.0 & 3,833.8 & 4,974.1 & $15.9\times$ \\
\oursrow \textbf{RoboDojo}~\cite{robodojo2026} & Isaac Sim / PhysX 5 RTX & 100.0 & 954.1 & \textbf{946.8} & 1,542.6 & 1,738.3 & $\mathbf{20.4\times}$ \\
\bottomrule
\end{tabularx}
\end{table}%
}

% -------------------------------------------------------------------------
% Table 9 (Appendix C): Nine-Benchmark Simulation Evaluation Overview + Previews
% -------------------------------------------------------------------------
\newcommand{\ruatableEvalBenchmarks}{%
\begin{table}[H]
\centering
\caption{\textbf{Overview of the Nine Simulation Evaluation Benchmarks.} Summary of arm morphology, task count, episode count, closed-loop turn horizon, action-chunk limit $K_{\max}$, primary scoring metric, and scene preview.}
\label{tab:eval_benchmarks}
\scriptsize
\setlength{\tabcolsep}{3.0pt}
\renewcommand{\arraystretch}{1.22}
\begin{tabular*}{\textwidth}{@{\extracolsep{\fill}}llcccccc@{}}
\toprule
\multicolumn{1}{c}{\textbf{Benchmark}} &
\multicolumn{1}{c}{\textbf{Arm \& Morphology}} &
\textbf{Tasks} &
\textbf{Episodes} &
\textbf{Max Turns} &
\textbf{$K_{\max}$} &
\textbf{Reward Metric} &
\textbf{Preview} \\
\midrule
\addlinespace[2.5pt]
\textbf{LIBERO}~\cite{liu2023libero} & Single-arm Franka Panda (7-DoF) & 40 & 200 & 100 & 4 & Binary SR & \envthumb{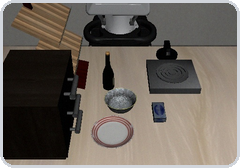} \\
\addlinespace[4pt]
\textbf{RoboTwin 2.0}~\cite{chen2025robotwin2} & Bimanual Aloha-AgileX ($2\times$6-DoF) & 50 & $249^{\ast}$ & 100 & 4 & Binary SR & \envthumb{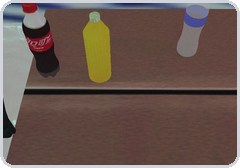} \\
\addlinespace[4pt]
\textbf{RoboDojo}~\cite{robodojo2026} & Bimanual ARX-X5 ($2\times$6-DoF) & 54 & 270 & 100 & 4 & SR \& Subgoal Score & \envthumb{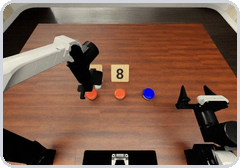} \\
\addlinespace[4pt]
\textbf{RoboLab-120}~\cite{yang2026robolab} & Single-arm Franka + Robotiq & 120 & 240 & 100 & 4 & SR \& Subgoal Score & \envthumb{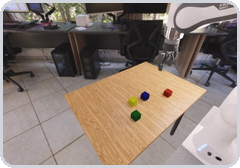} \\
\addlinespace[4pt]
\textbf{Meta-World}~\cite{yu2019metaworld} & Single-arm Sawyer (4-DoF XYZ+jaw) & 50 & 275 & 100 & 4 & Binary SR & \envthumb{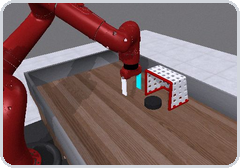} \\
\addlinespace[4pt]
\textbf{ManiSkill 3}~\cite{tao2024maniskill3} & Multi-morphology (1-arm \& 2-arm) & 22 & 220 & 100 & 4 & Binary SR & \envthumb{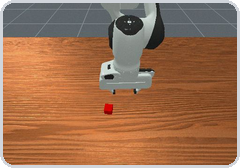} \\
\addlinespace[4pt]
\textbf{ArkPaint}~\cite{agentark2026} & Single-arm Panda brush (7-DoF) & 30 & 30 & 100 & 16 & Canvas Similarity & \envthumb{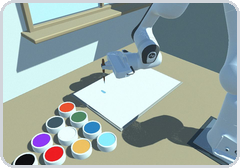} \\
\addlinespace[4pt]
\textbf{LIBERO-PRO}~\cite{zhou2025liberopro} & Single-arm Franka Panda (7-DoF) & 156 & 780 & 100 & 4 & Binary SR & \envthumb{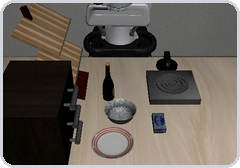} \\
\addlinespace[4pt]
\textbf{RoboUniverse}~\cite{liu2026robouniverse} & Single-arm Franka \& Dual Piper & 200 & 200 & 100 & 4 & Binary SR & \envthumb{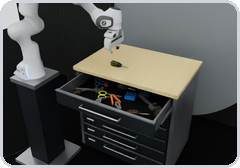} \\
\addlinespace[2.5pt]
\bottomrule
\end{tabular*}
\end{table}%
}

% -------------------------------------------------------------------------
% Table 10 (Appendix D): Complete RUA-Harness Tool Specification
% -------------------------------------------------------------------------
\newcommand{\ruatableToolSchemas}{%
\begin{table}[H]
\centering
\caption{\textbf{Complete \ruaharness{} Tool Specification.}}
\label{tab:tool_schemas}
\footnotesize
\setlength{\tabcolsep}{4.2pt}
\renewcommand{\arraystretch}{1.20}
{\renewcommand{\tabularxcolumn}[1]{m{##1}}%
\begin{tabularx}{\textwidth}{@{}Z{2.24cm}M{0.92cm}Z{5.85cm}X@{}}
\toprule
\textbf{Tool Name} & \textbf{Space} & \textbf{Typed Arguments} & \textbf{Return Payload \& Execution Semantics} \\
\midrule
\texttt{view\_env} & $\Uperc$ &
\texttt{camera?: str = "all"} &
Captures fresh RGB frames (\texttt{"all"} or a named camera) without advancing physics and returns capture metadata (resolution and \texttt{step}). Opening \texttt{step=0} views and state are pre-supplied so turn~1 never needs \texttt{view\_env}. \\
\cmidrule(l){1-4}
\texttt{segment} & $\Uperc$ &
\texttt{prompt?: str},\newline
\texttt{point?: [row, col]},\newline
\texttt{camera?: str},\newline
\texttt{step?: int} &
Queries frozen SAM3~\cite{carion2025sam3} via text \texttt{prompt} or 2D \texttt{point}, directly unprojects valid mask depth pixels into the canonical mounting-base frame, and returns compact JSON with \texttt{mask\_id} (\texttt{m0}, \texttt{m1}, \dots), 2D \texttt{box}, and 3D surface quantiles in centimeters and radians (\texttt{world\_xyz}, \texttt{top\_z\_cm}, \texttt{size\_xyz\_cm}, \texttt{axis\_yaw}) without overlay images. \\
\cmidrule(l){1-4}
\texttt{back\_project} & $\Uperc$ &
\texttt{pixel?: [row, col]},\newline
\texttt{box?: [r0, c0, r1, c1]},\newline
\texttt{mask\_id?: str},\newline
\texttt{camera?: str},\newline
\texttt{step?: int},\newline
\texttt{z\_range\_cm?: [low, high]} &
Unprojects depth pixels from a 2D \texttt{pixel}, bounding \texttt{box}, or cached \texttt{mask\_id} (optionally height-filtered by \texttt{z\_range\_cm}) into canonical 3D surface geometry in centimeters and radians (\texttt{world\_xyz}, \texttt{top\_z\_cm}, \texttt{size\_xyz\_cm}, \texttt{axis\_yaw}). \texttt{mask\_id} resolves its bound \texttt{(step, camera)} automatically. \\
\cmidrule(l){1-4}
\texttt{execute\_actions} & $\Uact$ &
\texttt{move\_to(xyz: [x,y,z],}\newline
\texttt{orientation\_rpy?: [r,p,y], arm?: str)},\newline
\texttt{set\_gripper(opening: float, arm?: str)}\newline
{\scriptsize($1..K_{\max}$ actions)},\newline
\texttt{observe?: "none"|"all"|str|list[str]} &
Executes $K$ sequential physical actions in cm and rad (\texttt{opening}$\in[0,1]$; in pure-2D ArkPaint, \texttt{segment}/\texttt{back\_project} are omitted and \texttt{execute\_actions} dispatches up to $16$ timed brush-tip \texttt{move\_to} waypoints paired with terminal tool \texttt{submit\_painting()}). Kinematic motion failure (\texttt{partial} or \texttt{error} on \texttt{move\_to}) halts the remaining chunk immediately; gripper contact (\texttt{partial} on \texttt{set\_gripper} with nonzero jaw clearance) is \emph{non-blocking} so subsequent lift actions proceed. Returns action feedback, updated state $s_t$, and requested \texttt{observe} views in $o_t$. \\
\bottomrule
\end{tabularx}}%
\end{table}%
}

% -------------------------------------------------------------------------
% Table 11 (Appendix D): Unified Coordinate & Orientation Cheatsheet
% -------------------------------------------------------------------------
\newcommand{\ruatableOrientationCheatsheet}{%
\begin{table}[H]
\centering
\caption{\textbf{Canonical Mounting-Base World Frame and Tool Orientation Cheatsheet.} Fixed-axis extrinsic $R = R_z(\mathrm{yaw}) R_y(\mathrm{pitch}) R_x(\mathrm{roll})$ injected consistently via \texttt{orientation\_cheatsheet} across single-arm and bimanual embodiments.}
\label{tab:orientation_cheatsheet}
\footnotesize
\setlength{\tabcolsep}{5pt}
\renewcommand{\arraystretch}{1.16}
\begin{tabularx}{\textwidth}{@{}L{3.35cm}L{3.15cm}X@{}}
\toprule
\textbf{Grasp / Approach Canonical Pose} & \textbf{Fixed-Axis $(\mathrm{roll},\mathrm{pitch},\mathrm{yaw})$} & \textbf{Physical Tool-Axis Interpretation in Unified Frame ($+X$ Fwd, $+Y$ Left, $+Z$ Up)} \\
\midrule
Top-Down Vertical Grasp (Jaw along $X$) & $(\pi,\; 0,\; 0)$ & Approach axis $+Z_{\mathrm{tool}} = (0, 0, -1)$ straight down; finger closing axis $+X_{\mathrm{tool}} = (+1, 0, 0)$ front-to-back \\
Top-Down Vertical Grasp (Heading $\mathrm{yaw}$) & $(\pi,\; 0,\; \mathrm{yaw})$ (e.g.\ $\mathrm{yaw}=\pi/2$) & Approach axis straight down; finger closing axis rotated horizontally to heading $\mathrm{yaw}$ ($\mathrm{yaw}=\pi/2$ aligns jaws left-to-right along $+Y$) \\
Forward Horizontal (Vertical Jaws) & $(0,\; \pi/2,\; 0)$ & Approach axis $+Z_{\mathrm{tool}} = (+1, 0, 0)$ pointing forward; finger closing axis $+X_{\mathrm{tool}} = (0, 0, -1)$ vertical \\
Forward Horizontal (Horizontal Jaws) & $(\pi/2,\; 0,\; \pi/2)$ & Approach axis $+Z_{\mathrm{tool}} = (+1, 0, 0)$ pointing forward; finger closing axis $+X_{\mathrm{tool}} = (0, +1, 0)$ left-to-right \\
Lateral Left / Right \& Low-DoF Arms & $(\mp\pi/2,\; 0,\; 0)$ / Reduced & Approach axis $+Z_{\mathrm{tool}} = (0, \pm 1, 0)$ toward left ($-\pi/2$) or right ($+\pi/2$); 4-DoF Meta-World omits \texttt{rpy} and 5-DoF \texttt{SO-100} couples radial yaw \\
\bottomrule
\end{tabularx}
\end{table}%
}

% -------------------------------------------------------------------------
% Table 12 (Appendix F.1): Full LIBERO 4-Suite & LIBERO-PRO 4-Perturbation Breakdown
% -------------------------------------------------------------------------
\newcommand{\ruatableAppLiberoScaling}{%
\begin{table}[H]
\centering
\caption{\textbf{Per-Suite LIBERO and Per-Perturbation LIBERO-PRO Breakdown.} Task success rate (\%) across the four standard LIBERO suites (in-pool ID initial states \texttt{40..44}) and the four strictly unseen OOD perturbation dimensions of LIBERO-PRO ($780$ episodes).}
\label{tab:app_libero_scaling}
\footnotesize
\setlength{\tabcolsep}{3.3pt}
\renewcommand{\arraystretch}{1.18}
\begin{tabularx}{\textwidth}{@{}L{3.90cm}YYYYYYYYYY@{}}
\toprule
& \multicolumn{5}{c}{\textbf{LIBERO Suites}} & \multicolumn{5}{c}{\textbf{LIBERO-PRO OOD Perturbations}} \\
\cmidrule(lr){2-6}\cmidrule(l){7-11}
\textbf{Model / Configuration} & \textbf{Spat.} & \textbf{Obj.} & \textbf{Goal} & \textbf{LIB-10} & \textbf{All} & \textbf{Obj.} & \textbf{Pos.} & \textbf{Lang.} & \textbf{Task} & \textbf{All} \\
\midrule
\qwenbase{} Base & 16.0 & 16.0 & 20.0 & 0.0 & 13.0 & 14.9 & 15.0 & 17.0 & 13.0 & 15.0 \\
1-Sim (65 steps) & \textbf{100.0} & \textbf{98.0} & 82.0 & 40.0 & 80.0 & 72.3 & 75.5 & 77.5 & 71.9 & 74.4 \\
2-Sim (65 steps) & \textbf{100.0} & 94.0 & 86.0 & 42.0 & 80.5 & 76.9 & 74.0 & 79.0 & 73.0 & 75.8 \\
\ruarone{} [Stage 1] (65 steps) & \textbf{100.0} & 88.0 & 90.0 & 36.0 & 78.5 & 68.7 & 76.5 & 77.0 & 70.3 & 73.2 \\
5-Sim (104 steps) & 98.0 & 96.0 & 92.0 & 38.0 & 81.0 & 74.4 & 76.5 & 81.0 & 75.1 & 76.8 \\
5-Sim (130 steps) & \textbf{100.0} & \textbf{98.0} & \textbf{98.0} & 44.0 & 85.0 & 75.9 & 80.0 & 83.0 & 76.2 & 78.8 \\
\oursrow \textbf{\ruarone{} [Stage 2]} & 94.0 & 94.0 & 92.0 & \textbf{76.0} & \textbf{89.0} & \textbf{81.0} & \textbf{83.0} & \textbf{90.0} & \textbf{81.1} & \textbf{83.8} \\
\bottomrule
\end{tabularx}
\end{table}%
}

% -------------------------------------------------------------------------
% Table 14 (Appendix G.2): RoboLab-120 Difficulty Tiers & RoboDojo 5-Dim (SR + Process Score)
% -------------------------------------------------------------------------
\newcommand{\ruatableAppProcessRewards}{%
\begin{table}[H]
\centering
\caption{\textbf{RoboLab-120 and RoboDojo Breakdown with Continuous Subgoal Process Scores.} Binary task success rate (\textbf{SR}, \%) alongside uncapped native simulator subgoal process score (\textbf{Score}, $0\text{--}100$; note that the $0.5$ incomplete-episode cap in Section~\ref{sec:rl_reward} applies only during RL training) across RoboLab-120 difficulty tiers and RoboDojo capability dimensions.}
\label{tab:app_process_rewards}
\footnotesize
\setlength{\tabcolsep}{4.0pt}
\renewcommand{\arraystretch}{1.17}
\begin{tabularx}{\textwidth}{@{}L{3.95cm}YYYYYY@{}}
\toprule
& \multicolumn{2}{c}{\textbf{\qwenbase{} Base}} & \multicolumn{2}{c}{\textbf{\ruarone{} [Stage 1]}} & \multicolumn{2}{c}{\textbf{\ruarone{} [Stage 2]}} \\
\cmidrule(lr){2-3}\cmidrule(lr){4-5}\cmidrule(l){6-7}
\textbf{Benchmark / Capability Split} & \textbf{SR (\%)} & \textbf{Score} & \textbf{SR (\%)} & \textbf{Score} & \textbf{SR (\%)} & \textbf{Score} \\
\midrule
\groupheader{7}{RoboLab-120}
Simple Tier & 21.1 & 27.0 & 75.8 & 81.6 & \textbf{77.3} & \textbf{82.0} \\
Moderate Tier & 33.3 & 37.8 & \textbf{59.0} & 74.8 & 56.4 & \textbf{76.3} \\
Complex Tier & 23.5 & 34.3 & 38.2 & \textbf{73.5} & \textbf{50.0} & 71.7 \\
\oursrow \textbf{RoboLab-120 Overall} & 25.4 & 31.5 & 65.0 & 78.3 & \textbf{66.7} & \textbf{78.7} \\
\midrule
\groupheader{7}{RoboDojo}
Generalization & 1.7 & 2.0 & 6.7 & 8.6 & \textbf{12.5} & \textbf{14.8} \\
Precision & 0.0 & 1.5 & \textbf{2.5} & \textbf{7.1} & 0.0 & 4.6 \\
Long-Horizon & 0.0 & 0.6 & \textbf{2.5} & \textbf{9.6} & \textbf{2.5} & 7.1 \\
Memory & 3.3 & 3.3 & 6.7 & 6.7 & \textbf{13.3} & \textbf{13.3} \\
Open & 10.0 & 10.0 & \textbf{42.5} & \textbf{43.4} & 40.0 & 40.3 \\
\oursrow \textbf{RoboDojo 5-Dimension Macro} & 3.0 & 3.5 & 12.2 & 15.1 & \textbf{13.7} & \textbf{16.0} \\
\bottomrule
\end{tabularx}
\end{table}%
}

% -------------------------------------------------------------------------
% Table 15 (Appendix G.3): Meta-World, ManiSkill 3, ArkPaint & RoboUniverse Sub-Splits
% -------------------------------------------------------------------------
\newcommand{\ruatableAppSubSplits}{%
\begin{table}[H]
\centering
\caption{\textbf{Sub-Split Breakdown Across Meta-World, ManiSkill~3, ArkPaint, and RoboUniverse.} Task success rate (\%) across Meta-World, ManiSkill~3, and RoboUniverse sub-splits, alongside pass rate (\%) and visual similarity score ($0\text{--}100$, scaled from $[0,1]$ native reward where $\ge 50.0$ defines pass rate and frontier-sampler success) on ArkPaint.}
\label{tab:app_subsplits}
\footnotesize
\setlength{\tabcolsep}{5.0pt}
\renewcommand{\arraystretch}{1.17}
\begin{tabularx}{\textwidth}{@{}L{5.60cm}YYY@{}}
\toprule
\textbf{Benchmark \& Evaluation Sub-Split} & \textbf{\qwenbase{} Base} & \textbf{\ruarone{} [Stage 1]} & \textbf{\ruarone{} [Stage 2]} \\
\midrule
\groupheader{4}{Meta-World}
ML45 In-Domain Unseen Seeds & 18.7 & \textbf{70.2} & \textbf{70.2} \\
ML45 Held-Out OOD Unseen Tasks & 14.0 & 50.0 & \textbf{64.0} \\
\oursrow \textbf{Meta-World MT50 Macro} & 18.2 & 68.2 & \textbf{69.6} \\
\midrule
\groupheader{4}{ManiSkill 3}
Single-Arm Morphologies & 37.5 & 60.0 & \textbf{61.0} \\
Dual-Arm Morphology & 65.0 & \textbf{100.0} & \textbf{100.0} \\
\oursrow \textbf{ManiSkill 3 Overall} & 40.0 & 63.6 & \textbf{64.5} \\
\midrule
\groupheader{4}{ArkPaint}
Pass Rate at Visual Similarity $\ge 50.0$ & 30.0 & 33.3 & \textbf{50.0} \\
\oursrow \textbf{Mean Visual Similarity ($0\text{--}100$)} & 25.7 & 37.9 & \textbf{42.0} \\
\midrule
\groupheader{4}{RoboUniverse}
Single-Arm Franka Manipulation & 16.0 & \textbf{36.0} & \textbf{36.0} \\
Bimanual AgileX Piper Coordination & 5.0 & 12.0 & \textbf{17.0} \\
\oursrow \textbf{RoboUniverse Overall} & 10.5 & 24.0 & \textbf{26.5} \\
\bottomrule
\end{tabularx}
\end{table}%
}

% -------------------------------------------------------------------------
% Table 16 (Appendix G.4): Complete 9-Benchmark Closed-Loop Efficiency & Action Chunking
% -------------------------------------------------------------------------
\newcommand{\ruatableAppNineEnvEfficiency}{%
\begin{table}[H]
\centering
\caption{\textbf{Closed-Loop Turn, Token, and Action-Chunk Telemetry Across All Nine Simulation Benchmarks.} \emph{Turns (All / Succ)}: mean closed-loop interaction turns across all episodes and successful episodes ($\ge 50.0$ similarity on ArkPaint); \emph{Tok/Turn (All / Succ)}: mean generated completion tokens per turn; \emph{Tok/Ep.\ (All / Succ)}: mean total generated completion tokens per episode; \emph{Act / Call}: mean actions dispatched per \texttt{execute\_actions} call; \emph{4-Act (\%)}: percentage of \texttt{execute\_actions} calls dispatching a full four-action chunk ($\ge 4$ timed brush waypoints in ArkPaint); \emph{Inv.\ (\%)}: turn-level JSON schema validation retry rate.}
\label{tab:app_9env_efficiency}
\scriptsize
\setlength{\tabcolsep}{3.5pt}
\renewcommand{\arraystretch}{1.16}
\begin{tabularx}{\textwidth}{@{}llYYYccc@{}}
\toprule
\textbf{Model} & \textbf{Benchmark} & \textbf{Turns (All / Succ)} & \textbf{Tok/Turn (All / Succ)} & \textbf{Tok/Ep.\ (All / Succ)} & \textbf{Act / Call} & \textbf{4-Act (\%)} & \textbf{Inv.\ (\%)} \\
\midrule
\multirow{9}{*}{\qwenbase{} Base} & LIBERO & 27.9 / 19.8 & 1,586 / 1,293 & 44.2k / 25.6k & 1.95 & 12.6 & 4.6 \\
 & RoboTwin 2.0 & 26.2 / 15.3 & 1,540 / 1,247 & 40.3k / 19.0k & 1.34 & 3.0 & 4.2 \\
 & RoboDojo & 26.7 / 30.0 & 1,451 / 1,024 & 38.8k / 30.7k & 2.23 & 29.9 & 5.4 \\
 & RoboLab-120 & 31.1 / 26.0 & 1,524 / 1,224 & 47.4k / 31.8k & 1.80 & 10.3 & 3.4 \\
 & Meta-World & 24.1 / 17.0 & 1,796 / 1,378 & 43.4k / 23.4k & 1.68 & 9.2 & 5.1 \\
 & ManiSkill 3 & 19.1 / 14.9 & 1,456 / 1,065 & 27.8k / 15.9k & 1.78 & 14.3 & 6.2 \\
 & ArkPaint & 17.6 / 16.6 & 945 / 714 & 16.6k / 11.8k & 3.70 & 86.7 & 2.8 \\
 & LIBERO-PRO & 25.6 / 20.9 & 1,597 / 1,421 & 40.8k / 29.7k & 1.88 & 11.7 & 4.9 \\
 & RoboUniverse & 29.1 / 17.3 & 1,479 / 1,097 & 43.1k / 19.0k & 1.64 & 9.5 & 4.8 \\
\midrule
\multirow{9}{*}{\ruarone{} [Stage 1]} & LIBERO & 31.5 / 12.8 & 390 / 303 & 12.3k / 3.9k & 3.44 & 64.2 & 0.1 \\
 & RoboTwin 2.0 & 49.7 / 15.4 & 400 / 353 & 19.9k / 5.4k & 3.26 & 59.1 & 0.0 \\
 & RoboDojo & 92.3 / 36.1 & 458 / 410 & 42.2k / 14.8k & 3.43 & 67.3 & 0.1 \\
 & RoboLab-120 & 47.3 / 18.9 & 399 / 320 & 18.9k / 6.1k & 3.47 & 67.9 & 0.0 \\
 & Meta-World & 42.1 / 13.7 & 548 / 376 & 23.1k / 5.2k & 3.30 & 59.5 & 0.0 \\
 & ManiSkill 3 & 42.6 / 12.5 & 430 / 321 & 18.3k / 4.0k & 3.16 & 51.8 & 0.1 \\
 & ArkPaint & 11.3 / 8.2 & 1,054 / 1,128 & 11.9k / 9.3k & 11.72 & 95.8 & 0.0 \\
 & LIBERO-PRO & 37.5 / 14.8 & 366 / 317 & 13.7k / 4.7k & 3.50 & 67.3 & 0.0 \\
 & RoboUniverse & 79.7 / 17.0 & 431 / 364 & 34.4k / 6.2k & 3.44 & 64.9 & 0.0 \\
\midrule
\oursrow & LIBERO & 22.0 / 12.4 & 446 / 331 & 9.8k / 4.1k & 3.03 & 48.5 & 0.1 \\
\oursrow & RoboTwin 2.0 & 38.6 / 11.6 & 555 / 318 & 21.4k / 3.7k & 2.50 & 35.3 & 0.0 \\
\oursrow & RoboDojo & 89.1 / 35.6 & 633 / 449 & 56.4k / 16.0k & 2.95 & 49.4 & 0.1 \\
\oursrow & RoboLab-120 & 44.9 / 19.3 & 558 / 338 & 25.0k / 6.5k & 2.66 & 37.2 & 0.1 \\
\oursrow & Meta-World & 42.2 / 18.4 & 664 / 487 & 28.0k / 9.0k & 2.56 & 32.9 & 0.0 \\
\oursrow & ManiSkill 3 & 42.2 / 12.9 & 583 / 323 & 24.6k / 4.1k & 2.66 & 36.5 & 0.0 \\
\oursrow & ArkPaint & 22.6 / 18.6 & 471 / 510 & 10.6k / 9.5k & 3.78 & 86.5 & 0.1 \\
\oursrow & LIBERO-PRO & 27.7 / 14.2 & 498 / 310 & 13.8k / 4.4k & 3.01 & 48.3 & 0.0 \\
\oursrow \multirow{-9}{*}{\textbf{\ruarone{} [Stage 2]}} & RoboUniverse & 80.0 / 28.2 & 596 / 410 & 47.7k / 11.5k & 2.79 & 43.4 & 0.0 \\
\bottomrule
\end{tabularx}
\end{table}%
}

% -------------------------------------------------------------------------
% Table 17 (Appendix G.5): Extended Nine-Benchmark Reference Table Across RUA Protocols
% -------------------------------------------------------------------------
\newcommand{\ruatableAppFullSim}{%
\begin{table}[H]
\centering
\caption{\textbf{Extended Nine-Benchmark Reference Across RUA Interfaces and Controller Lineages.} Task success rates (\%) across eight manipulation benchmarks and mean canvas visual similarity ($0\text{--}100$) on \textbf{ArkPaint}, including systems evaluated under distinct low-level step-budget and controller lineages (\textbf{PEAR}, \textbf{Qwen3.8 Bare-EEF}) or SFT exposure to LIBERO-PRO (\textbf{Fast-RUA}). Shaded cells denote out-of-distribution benchmarks unseen during each model's training.}
\label{tab:app_full_sim}
\scriptsize
\setlength{\tabcolsep}{2.50pt}
{\setlength{\aboverulesep}{0pt}\setlength{\belowrulesep}{0pt}\renewcommand{\arraystretch}{1.28}%
\begin{tabularx}{\textwidth}{@{}l@{\hspace{4.8pt}}>{\raggedright\arraybackslash}Xcccccccccc}
\toprule
\textbf{Method} & \textbf{Post-Train} & \textbf{Avg.} & \textbf{LIBERO} & \textbf{RoboTwin} & \textbf{RoboDojo} & \textbf{RoboLab} & \textbf{MetaW.} & \textbf{ManiSk.} & \textbf{ArkPaint} & \textbf{LIB-PRO} & \textbf{RoboUniv.} \\
\midrule
\multicolumn{12}{@{}l}{\textbf{\color{ruaPurpleDark}Proprietary \& Open-Weight Baselines (Each Under Native Interface \& Protocol)}} \\
\textcolor{ruaMuted}{GPT-6 Astra$^{\dagger}$} & \textcolor{ruaMuted}{\na} & \textcolor{ruaMuted}{74.7} & \oursbg \textcolor{ruaMuted}{94.0} & \oursbg \textcolor{ruaMuted}{78.0} & \oursbg \textcolor{ruaMuted}{39.5} & \oursbg \textcolor{ruaMuted}{77.9} & \oursbg \textcolor{ruaMuted}{92.0} & \oursbg \textcolor{ruaMuted}{80.5} & \oursbg \textcolor{ruaMuted}{54.3} & \oursbg \textcolor{ruaMuted}{92.9} & \oursbg \textcolor{ruaMuted}{63.0} \\
Qwen3.8 (27B, Bare-EEF)$^{\ddagger}$ & Base & 3.6 & \oursbg 1.6 & \oursbg $8.8^{\ast}$ & \oursbg 0.1 & \oursbg 5.4 & \oursbg $8.2^{\ast}$ & \oursbg $0.0^{\ast}$ & \oursbg $3.1^{\ast}$ & \oursbg $0.6^{\ast}$ & \oursbg $4.5^{\ast}$ \\
Lento 1.0 (27B) & SFT (6.6k) & 43.5 & 85.4 & \textbf{64.0} & \oursbg $9.5^{\ast}$ & \oursbg 63.3 & \oursbg $36.4^{\ast}$ & \oursbg $33.2^{\ast}$ & \oursbg $9.2^{\ast}$ & \oursbg 81.3 & \oursbg $9.5^{\ast}$ \\
Fast-RUA (27B)$^{\S}$ & SFT (2.8k)+RL (30) & 39.6 & $88.0^{\ast}$ & $44.6^{\ast}$ & $\mathbf{16.3}^{\ast}$ & \oursbg 50.8 & \oursbg $30.4^{\ast}$ & \oursbg $20.5^{\ast}$ & \oursbg $14.8^{\ast}$ & $83.2^{\ast}$ & \oursbg $7.5^{\ast}$ \\
PEAR (27B)$^{\ddagger}$ & RL (340) & 26.7 & 74.4 & \oursbg $12.9^{\ast}$ & 5.5 & \oursbg 37.3 & \oursbg $17.6^{\ast}$ & \oursbg $11.8^{\ast}$ & \oursbg $5.1^{\ast}$ & \oursbg $67.6^{\ast}$ & \oursbg $8.0^{\ast}$ \\
\midrule
\multicolumn{12}{@{}l}{\textbf{\color{ruaPurpleDark}\ruaharness{} \& \ruarone{} ($100$-Turn / $25{,}000$-Step \rpent{} Protocol on LIBERO \& LIBERO-PRO)}} \\
Qwen3.8 (27B, \ruaharness{}) & Base & 19.7 & \oursbg 13.0 & \oursbg 26.1 & \oursbg 3.0 & \oursbg 25.4 & \oursbg 18.2 & \oursbg 40.0 & \oursbg 25.7 & \oursbg 15.0 & \oursbg 10.5 \\
\ruarone{} [Stage 1] & RL (\stepsSOne{}) & 52.2 & 78.5 & \oursbg 47.0 & \oursbg 12.2 & 65.0 & 68.2 & 63.6 & 37.9 & \oursbg 73.2 & \oursbg 24.0 \\
\textbf{\ruarone{} [Stage 2]} & \textbf{RL (\stepsSTwo{})} & \textbf{57.3} & \textbf{89.0} & 60.2 & 13.7 & \textbf{66.7} & \textbf{69.6} & \textbf{64.5} & \textbf{42.0} & \oursbg \textbf{83.8} & \oursbg \textbf{26.5} \\
\bottomrule
\end{tabularx}}%
\vspace{2pt}
{\scriptsize \raggedright \textit{Notes.} $^{\dagger}$Closed-source cloud model evaluated under \ruaharness{}. $^{\ast}$Single-pass (\texttt{Pass@1}) evaluation on our manifest under each model's native harness and official decoding settings; unmarked baseline scores reuse official published results. $^{\ddagger}$PEAR~\cite{tang2026pear} and Qwen3.8 (Bare-EEF) evaluate LIBERO ($74.4\%$ and $1.6\%$ at step~$225$, paired with $62.1\%$ official same-checkpoint LIBERO-PRO for PEAR) under a $220\text{--}520$-step VLA horizon with PEAR's MuJoCo inertia-decoupled lead-compensated controller, and report RoboLab ($37.3\%$) and RoboDojo ($5.5\%$) at step~$340$ (step-$340$ weights used for $^{\ast}$ reruns over an uncapped $256\text{k}$ context). $^{\S}$Fast-RUA~\cite{guo2026fastrua} (\texttt{Fast-RUA-27B-RL}, non-thinking $128\text{k}$ context, $T=1.0, \text{top-}p=0.95$) includes LIBERO-PRO, RoboTwin~2.0, and RoboDojo trajectories in its $2.8\text{k}$ SFT dataset prior to $30$ LIBERO RL updates (reporting $50.8\%$ on held-out RoboLab-120).\par}
\end{table}%
}

% =========================================================================
% APPENDIX A: RUA-R1 Model and System Reference Card
% =========================================================================
\section{\texorpdfstring{\ruarone{}}{RUA-R1} Model and System Reference Card}
\label{app:model_card}

Table~\ref{tab:model_card} consolidates the foundation backbone architecture, unified single-tool \ruaharness{} agent-robot interface, two-stage demonstration-free asynchronous RL curriculum (\stepsSTwo{} steps), hybrid collocated-disaggregated training infrastructure, and unified simulation, general VLM, and physical evaluation protocols of \ruarone{}.
We start from the public \qwenbase{} checkpoint~\cite{qwen2026qwen38} and keep thinking enabled during training and deployment. Some prior agents use supervised trajectories~\cite{zhang2026lento,liu2026guava}, sometimes followed by RL~\cite{guo2026fastrua,fan2026captain,hu2026roma}. Like PEAR and Neso~\cite{tang2026pear,li2026neso}, we learn without robot demonstrations. Our policy can query 3D geometry across seven training simulators.

\ruatableModelCard

% =========================================================================
% APPENDIX B: Training Details
% =========================================================================
\section{Training Details}
\label{app:training_details}

Table~\ref{tab:train_curriculum} reports the training seed splits and per-step valid-group quota bounds $[G_{\min}^{(e)}, G_{\max}^{(e)}]$ across all seven training simulators over Stage~1 (Steps~$1\text{--}\stepsSOne{}$) and Stage~2 (Steps~$66\text{--}\stepsSTwo{}$).

\ruatableTrainCurriculum

\paragraph{Optimization and Curriculum Hyperparameters.}
Across both stages, \ruarone{} is optimized directly from \qwenbase{} using \dagpo{} with a constant learning rate of $1.0\times 10^{-6}$, rollout group size $G=8$, and global batch size $B_{\mathrm{step}}=128$ valid non-constant groups ($1{,}024$ post-filter episodes per update), partitioned into $2$ FLOP-balanced mini-batches per actor step.
Stage~1 (Steps~$1\text{--}\stepsSOne{}$) trains across five single-arm-centric and continuous-brushwork simulators, and Stage~2 (Steps~$66\text{--}\stepsSTwo{}$) continues directly from the Stage~1 checkpoint across all seven heterogeneous training simulators by adding bimanual RoboTwin~2.0 and articulated RoboDojo.
Off-policy correction uses our three-policy decoupled objective with truncated importance-sampling cap $\Ctis = 2.0$, a bilateral IcePop~\cite{ling2025ring} trust band $[\rho_{\min}, \rho_{\max}] = [0.2, 5.0]$, asymmetric proximal clipping $(\epsilon_{\mathrm{low}}, \epsilon_{\mathrm{high}}) = (0.20, 0.28)$, and a maximum actor-version staleness bound of $4$ update steps.
Online RL rollouts run under a default $40$-turn closed-loop horizon ($60$ turns in long-horizon RoboDojo and $80$ turns in ArkPaint; $K_{\max}=4$ actions per \texttt{execute\_actions} call, or $K_{\max}=16$ timed waypoints and $32$ max stroke steps in ArkPaint), sampling at temperature $T=1.0$ ($\text{top-}p = 1.0$) up to per-turn limit $L_{\max}=8{,}192$ tokens while applying a linear soft length regularizer above $L_{\mathrm{soft}}=3{,}072$ tokens ($\beta=0.15$), hard truncation penalty $r_{\mathrm{trunc}}=-0.1$, and at most $1$ turn-level schema retry.
On simulators providing continuous subgoal progress rewards (\texttt{RoboLab-120} and \texttt{RoboDojo}), partial progress scores on unsuccessful episodes are capped at $0.5$ during RL training ($\Rtask(\tau_i) \in [0, 0.5]$ when $\mathrm{succ}_i = \text{false}$, and $\Rtask(\tau_i) = 1.0$ upon full completion, whereas evaluation Table~\ref{tab:app_process_rewards} reports uncapped native $0\text{--}100$ progress scores); in \texttt{ArkPaint}, frozen DINO+SigLIP canvas similarity yields $\Rtask(\tau_i) \in [0, 1]$ directly, and $\Rtask(\tau_i) \ge 0.50$ ($50.0$ on the $0\text{--}100$ evaluation scale) defines binary pass status for frontier-sampler EMA tracking.
During online training, dynamic context compaction triggers whenever active history exceeds $B_{\mathrm{comp}}=48{,}000$ tokens, permanently pinning the \texttt{step=0} opening views while retaining \texttt{keep=6/2/2} trailing messages, visual turns, and reasoning traces.
Stage~1 samples tasks uniformly across its five active simulators; Stage~2 activates the hierarchical frontier difficulty sampler (Eq.~\ref{eq:frontier_sampler}) with an EMA rate of $0.30$, active frontier band $[p_{\mathrm{low}}, p_{\mathrm{high}}] = [0.10, 0.85]$, unmastered exploration weight $w_{\mathrm{exp}} = 0.45$, mastered-bucket weight $w_{\mathrm{mast}}=0.15$, cold-zero backoff weight $w_{\mathrm{cold}} = 0.10$ after $z_{\min} = 3$ consecutive all-zero groups, and per-instance exponential backoff cooldown up to $16$ steps following consecutive zero-variance drops.

\paragraph{Training System and Compute Efficiency.}
Our distributed training stack builds upon \rlinf{}~\cite{yu2025rlinf} and \rpent{} on NVIDIA H100 GPUs.
Actor optimization and rollout generation share RL GPUs via pause-and-resume time-multiplexed collocation, while persistent physics simulator pools execute on spatially disaggregated simulation nodes where heavy PhysX~5 ray-traced pools (\texttt{RoboLab-120} in IsaacLab and \texttt{RoboDojo} in Isaac~Sim) run on dedicated GPUs and the five lighter pools share remaining simulation GPUs alongside cuRobo~\cite{sundaralingam2023curobo} and frozen SAM3~\cite{carion2025sam3} under live NVML VRAM admission control and periodic worker recycling.
During rollout collection, multi-turn VLM inference is served by \textbf{SGLang~0.5.22}~\cite{zheng2024sglang} with tensor parallelism $\text{TP}=4$, \textbf{FlashAttention-3}~\cite{shah2024fa3}, CUDA Graphs, native \textbf{NEXTN multi-token prediction (MTP)} speculative decoding~\cite{qwen2026qwen38config,leviathan2023speculative} ($3$ speculative steps, $4$ draft tokens), and rebalanced recurrent-state and KV-cache pools (\texttt{mamba\_full\_memory\_ratio=1.3}) over a $65{,}536$-token training context window, achieving a $94.3\%$ prefix-cache hit rate and $98.7\%$ turn-to-turn token-prefix continuity.
Node-local \texttt{SessionServer} workers deduplicate repeated multi-turn RGB frames by content hash over sharded payload channels and release zero-variance or stale groups locally before actor fetch (filtering $34.8\%$ of received groups due to zero task-reward variance under steady-state seven-simulator execution), while the actor folds consecutive pre-compaction turns within each prefix chain into variable-length packed sequences (averaging $1.29$ training sequences per accepted episode).
During policy updates, actor optimization runs on \textbf{Megatron Bridge}~\cite{nvidiaMegatronBridge} and \textbf{Megatron-LM}~\cite{shoeybi2019megatron} with tensor parallelism $\text{TP}=4$ and context parallelism $\text{CP}=2$, leveraging Hopper cuDNN \textbf{FusedAttention} over packed sequences up to length $65{,}536$ ($32{,}768$ max tokens per CP rank per micro-batch for forward-backward passes and $65{,}536$ per CP rank for anchor log-probability recomputation), response-only vocabulary logit projection (valid assistant response tokens account for $27.0\%$ of packed training tokens), locality-preserving FLOP-balanced DP partitioning (reducing per-rank max-to-mean FLOP imbalance from $2.00\times$ to $1.01\times$ in $4.2\text{ s}$ per mini-batch while migrating only $14.5\%$ of sequence rows), frozen vision encoders, and FP32 master optimizer offloading via \texttt{HybridDeviceOptimizer}.
Under steady-state seven-simulator execution, episode-granularity early release frees $35.7\%$ of in-flight group slots ahead of group stragglers, two-pass quota assembly satisfies all seven simulator bounds on $100\%$ of updates with mean policy lag $1.86$ steps ($p_{95}=3$, $\max=4$; realizing mean batch shares of $34.0\%$ on \texttt{RoboTwin~2.0}, $32.3\%$ on \texttt{LIBERO}, $8.5\%$ on \texttt{Meta-World}, $7.8\%$ on \texttt{RoboLab-120}, $6.8\%$ on \texttt{ManiSkill~3}, $5.9\%$ on \texttt{ArkPaint}, and $4.6\%$ on \texttt{RoboDojo}, bounding single-pool concentration below $36.7\%$), and step time splits into $57.1\%$ rollout readiness wait, $36.8\%$ actor training, and $6.0\%$ remaining coordination, of which generation pausing, rollout offloading, and local weight synchronization together consume only $2.1\%$.
In total, end-to-end two-stage training (\stepsSTwo{} steps) consumes \textbf{\totalGPUHours{} NVIDIA H100 GPU-hours} inclusive of both RL compute nodes and disaggregated simulation nodes.
Table~\ref{tab:runtime_skew} reports the observed end-to-end closed-loop episode duration distribution across all seven training simulators profiled under a unified $100$-turn closed-loop horizon (reflecting combined engine physics, rendering, motion planning, VLM generation, and task-horizon differences without per-simulator $40$/$60$/$80$-turn training caps), documenting the $20.4\times$ median duration skew ($46.4\text{ s}$ on MuJoCo \texttt{LIBERO} at $7$ median turns versus $737.0\text{ s}$ on IsaacLab \texttt{RoboLab-120} and $946.8\text{ s}$ on bimanual Isaac~Sim \texttt{RoboDojo} at $100$ median turns, with $p_{95}$ tail latencies reaching $4{,}974.1\text{ s}$) that motivates \ruainfra{}'s episode-granularity early slot release and ready-buffer fast-pool braking (Section~\ref{sec:infra_flow}).

\ruatableRuntimeSkew

\subsection{\texorpdfstring{\dagpo{}}{DAGPO} Optimization and Frontier Dynamics}
\label{app:dagpo_dynamics}

\begin{figure}[!htbp]
  \centering
  \includegraphics[width=\textwidth]{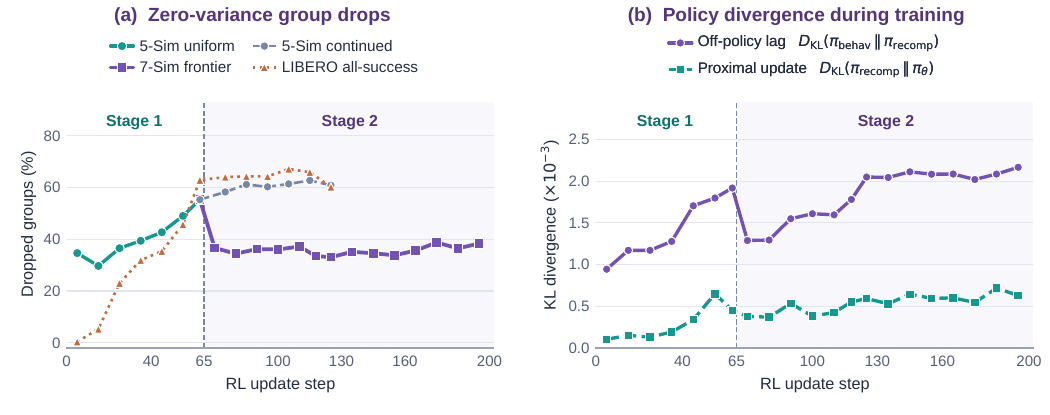}
  \caption{\textbf{Full Two-Stage \dagpo{} Optimization and Frontier Sampling Telemetry.}
  \textbf{(a)} Non-overlapping $10$-step bin means ($5$-step boundary bin at Steps~$61\text{--}65$) of zero-variance rollout group drop rates comparing uniform five-simulator training against Stage~2 hierarchical frontier sampling.
  \textbf{(b)} Decoupled off-policy behavior drift $\mathrm{KL}(\piBehav \Vert \piRecomp)$ and proximal actor update drift $\mathrm{KL}(\piRecomp \Vert \piTheta)$ across asynchronous multi-simulator training.}
  \label{fig:dagpo_dynamics}
\end{figure}

Figure~\ref{fig:dagpo_dynamics} validates the optimization dynamics of \dagpo{} across the complete $200$-step training trajectory without requiring auxiliary stabilization heuristics:
\begin{enumerate}
  \item \textbf{Frontier Waste Suppression:} In critic-free group policy optimization, groups where all $G=8$ rollouts succeed ($\Rtask = 1$) yield zero intra-group variance and produce no policy gradient. Under Stage~1 uniform sampling (Figure~\ref{fig:dagpo_dynamics}a), mastering foundational tabletop skills drives overall zero-variance drops from $34.7\%$ (Steps~$1\text{--}10$) to $55.3\%$ (Steps~$61\text{--}65$, where \texttt{LIBERO} all-success drops reach $62.8\%$); continuing uniform five-simulator sampling to Step~$130$ pushes overall drops to a peak $10$-step bin mean of $62.7\%$ on Steps~$111\text{--}120$ ($60.8\%$ on Steps~$121\text{--}130$) and \texttt{LIBERO} all-success drops to $67.2\%$ on Steps~$101\text{--}110$ ($60.2\%$ on Steps~$121\text{--}130$; up to $98.6\%$ single-step peak at Step~$113$). Switching to the Stage~2 hierarchical frontier sampler ($[0.10, 0.85]$, Eq.~\ref{eq:frontier_sampler}) at Step~$66$ immediately bends the zero-variance drop rate down to $33.1\%\text{--}38.7\%$ across Steps~$66\text{--}200$ (holding seven-simulator all-success waste to $23.1\%$ mean even as evaluation accuracy reaches $89.0\%$ on \texttt{LIBERO}).
  \item \textbf{Three-Policy Asynchronous Stability:} Despite combining $48\text{k}$-token prefix-chain compaction with asynchronous multi-simulator rollouts spanning a $20\times$ episode runtime skew, decoupling historical behavior lag $w_{j,t}$ from proximal mini-batch optimization $r_{j,t}(\theta)$ (Eq.~\ref{eq:three_policy_ratios}) maintains smooth optimization across all $200$ steps and across the Stage~$1 \to 2$ simulator expansion (Figure~\ref{fig:dagpo_dynamics}b). Behavior-to-anchor drift $\mathrm{KL}(\piBehav \Vert \piRecomp)$ remains bounded at $0.95\text{--}1.92\times 10^{-3}$ in Stage~1 and $1.29\text{--}2.17\times 10^{-3}$ in Stage~2, while proximal update drift $\mathrm{KL}(\piRecomp \Vert \piTheta)$ stays within $0.10\text{--}0.72\times 10^{-3}$. Truncated importance sampling ($\Ctis=2.0$) and bilateral IcePop trust gating ($[0.2, 5.0]$) act surgically on $<0.035\%$ of tokens each across training updates, preventing stale compaction-boundary spikes while leaving the vast majority of token gradients unattenuated.
  \item \textbf{Dual-Decision Deliberation and Schema Convergence:} Joint credit assignment over $\Uperc \sqcup \Uact$ paired with soft single-turn length gating ($L_{\mathrm{soft}}=3{,}072$, $\beta=0.15$) and group-sign invalid-turn masking reduces turn-level schema validation retries from $4.9\%$ on untuned Base ($12.2\%$ at Step~$1$) to $\le 0.1\%$ and suppresses $8{,}192$-token overthinking truncations to $1.0\%$ across all nine evaluation benchmarks, while compressing routine and post-anomaly reasoning by $4.0\times$ and preserving $+25\%$ event-triggered diagnostic expansion after physical stalls or missed grasps (Appendix~\ref{sec:disc_patterns}).
\end{enumerate}

% =========================================================================
% APPENDIX C: Evaluation Details
% =========================================================================
\section{Evaluation Details}
\label{app:eval_details}

We evaluate all locally tested models in a single pass (\texttt{Pass@1}) on fixed evaluation manifests (multi-run \texttt{Pass@1} repeatability checks on \ruarone{} show standard deviations of $\pm 1.3\text{ pp}$ on LIBERO, $\pm 0.7\text{ pp}$ on LIBERO-PRO, and $\pm 0.4\text{ pp}$ on RoboUniverse). Standard LIBERO evaluates initial-state indices \texttt{40..44} from LIBERO's packaged $50$-state pool (\texttt{0..49}) as an in-pool ID reference, whereas LIBERO-PRO and all seven remaining benchmarks evaluate strictly disjoint unseen perturbations, held-out seeds/layouts, unseen artworks, or unseen tasks. For \ruarone{} and \qwenbase{} under \ruaharness{}, we enable explicit thinking with temperature $T=0.6$, $\text{top-}p=0.90$, and $\text{top-}k=20$, using single-tool execution with $K_{\max}=4$ ($16$ in ArkPaint), a $128\text{k}$-token context window ($115\text{k}$ dynamic compaction threshold with \texttt{keep=10/4/4} and permanently pinned \texttt{step=0} views), and a unified $100$-turn closed-loop horizon. Unmarked baseline scores in Table~\ref{tab:main_sim} reuse official published results, whereas starred ($^{\ast}$) cells are evaluated under Lento~1.0's native interface and official inference settings: GPT-6~Astra runs under \ruaharness{} with official \texttt{xhigh} reasoning effort, and Lento~1.0~\cite{zhang2026lento} (whose official scores report LIBERO-130 at $85.4\%$ and the two-axis Position+Task LIBERO-PRO subset at $81.3\%$, where \ruarone{} obtains $82.1\%$) runs in non-thinking mode over a $128\text{k}$-token context ($T=1.0$, $\text{top-}p=0.95$). Cross-protocol comparisons with additional open-weight RUA systems are detailed in Appendix~\ref{app:cross_protocol}.
Table~\ref{tab:eval_benchmarks} summarizes morphology, task count, episode count, turn horizon, action-chunk limit, scoring metric, and scene preview for each benchmark, followed by individual benchmark specifications:

\ruatableEvalBenchmarks

\begin{figure}[!htbp]
  \centering
  {\setlength{\fboxsep}{0pt}\setlength{\fboxrule}{0.35pt}\setlength{\tabcolsep}{2.4pt}%
  \begin{tabular}{@{}ccccc@{}}
    \fcolorbox{black!18}{white}{\includegraphics[width=0.188\textwidth]{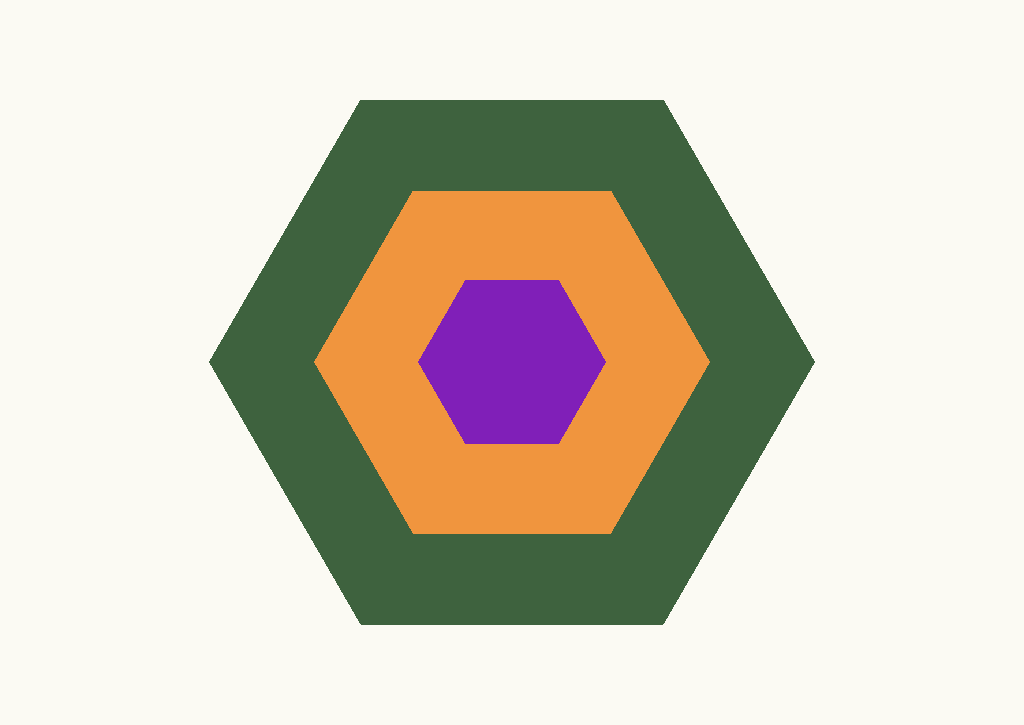}} &
    \fcolorbox{black!18}{white}{\includegraphics[width=0.188\textwidth]{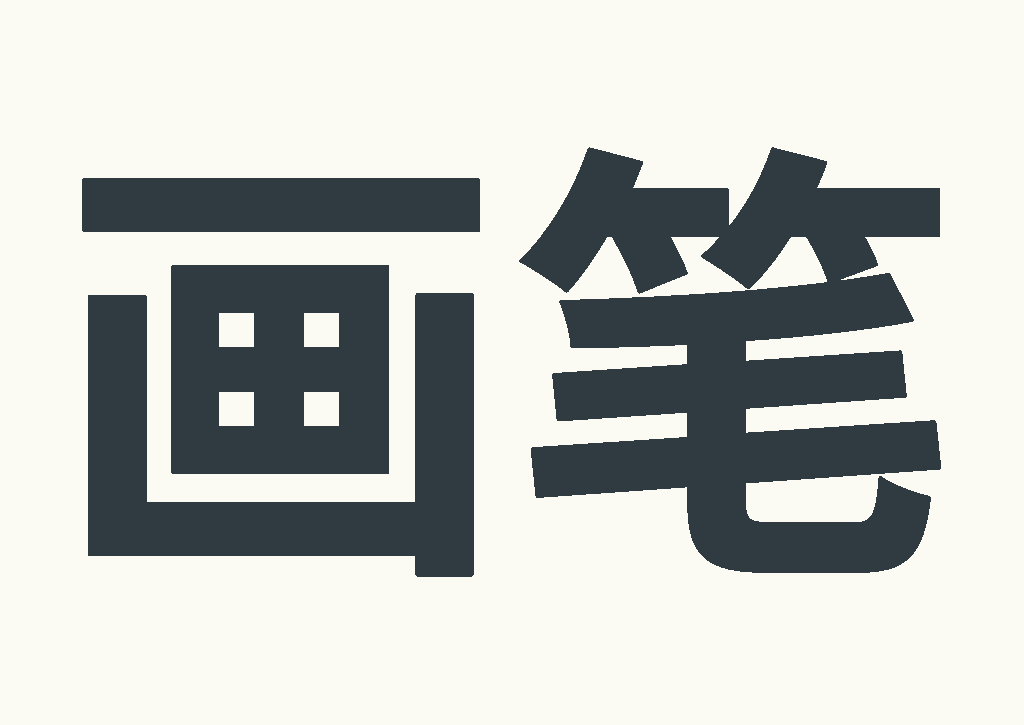}} &
    \fcolorbox{black!18}{white}{\includegraphics[width=0.188\textwidth]{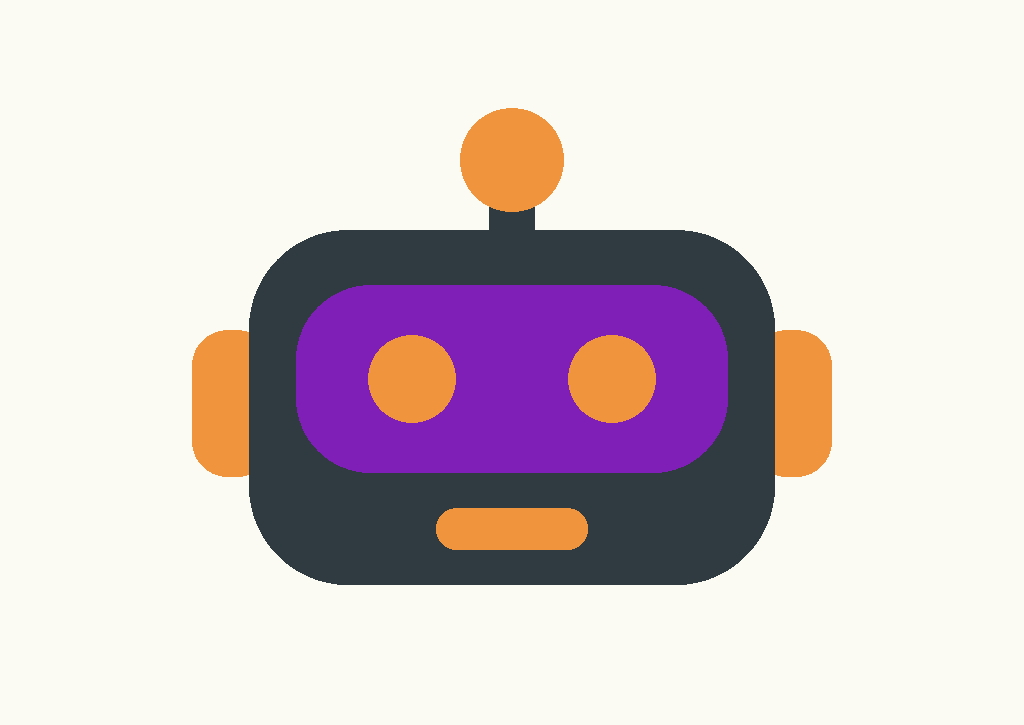}} &
    \fcolorbox{black!18}{white}{\includegraphics[width=0.188\textwidth]{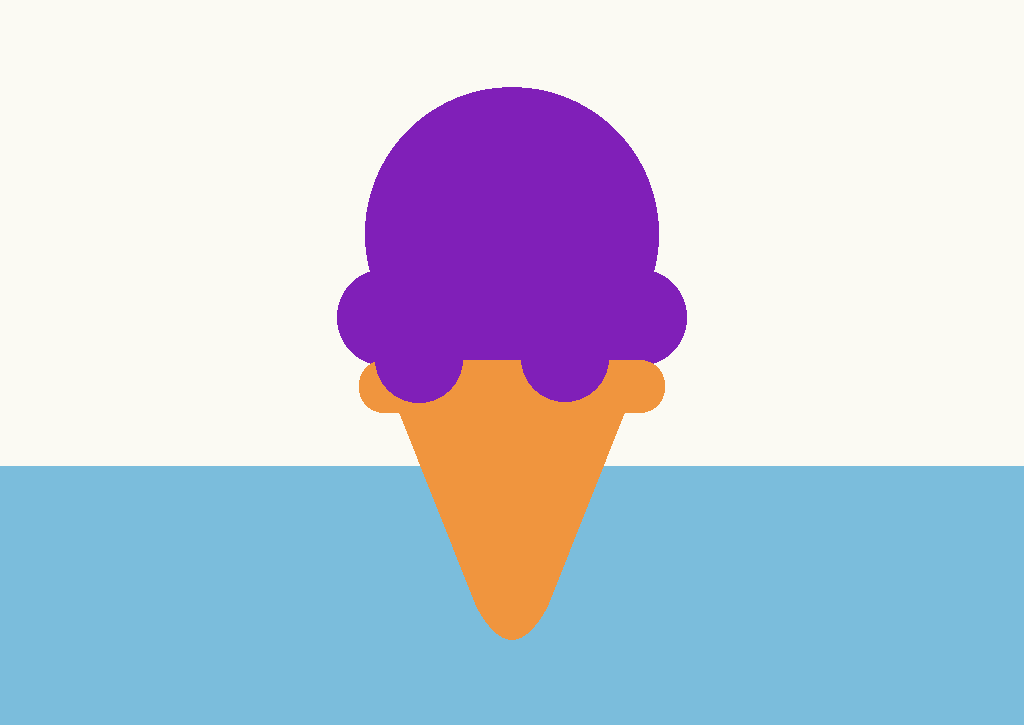}} &
    \fcolorbox{black!18}{white}{\includegraphics[width=0.188\textwidth]{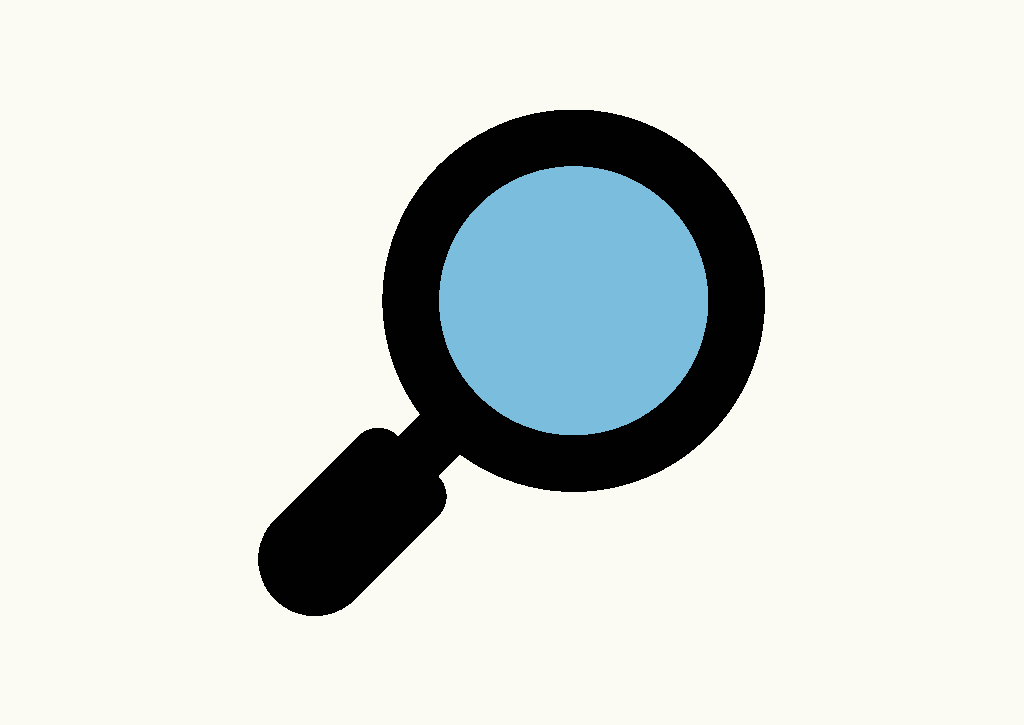}} \\[4pt]
    \fcolorbox{black!18}{white}{\includegraphics[width=0.188\textwidth]{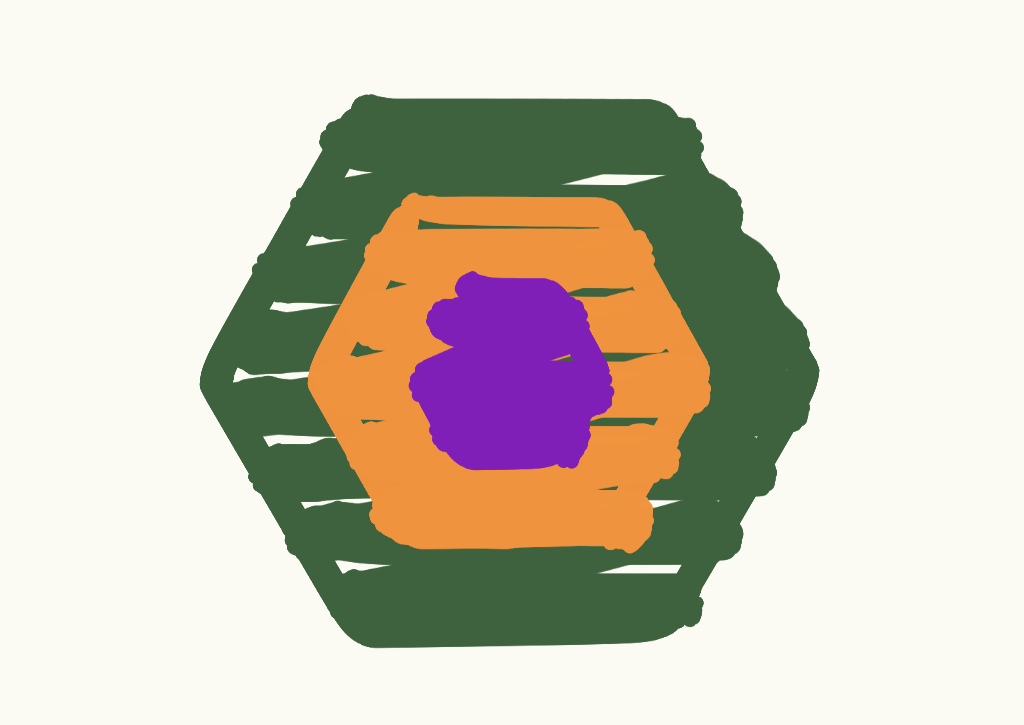}} &
    \fcolorbox{black!18}{white}{\includegraphics[width=0.188\textwidth]{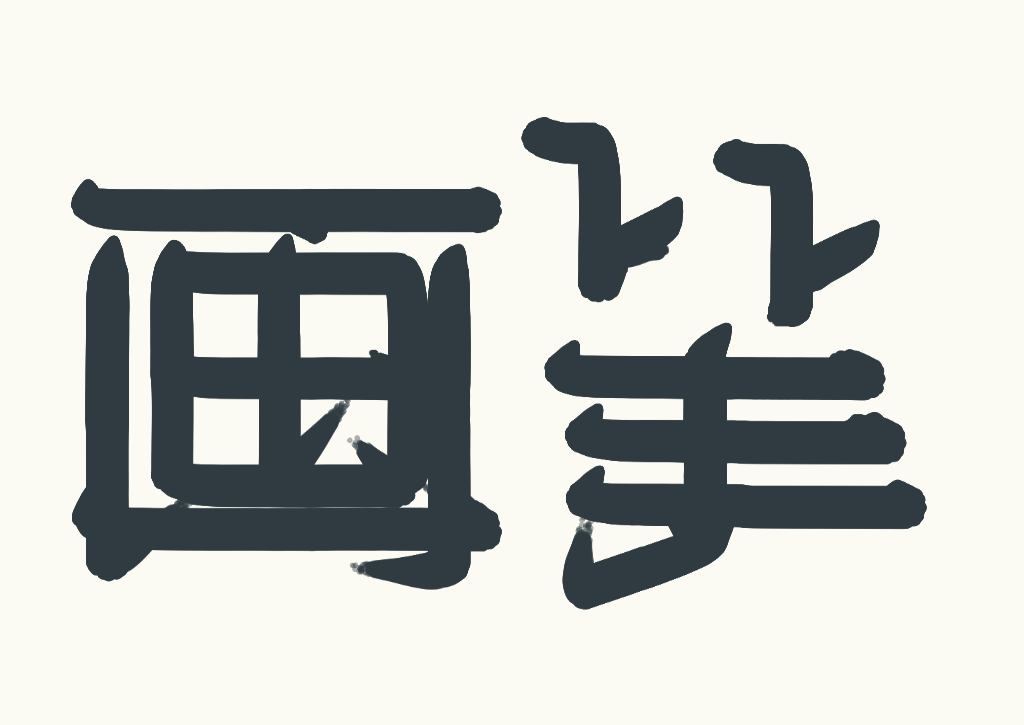}} &
    \fcolorbox{black!18}{white}{\includegraphics[width=0.188\textwidth]{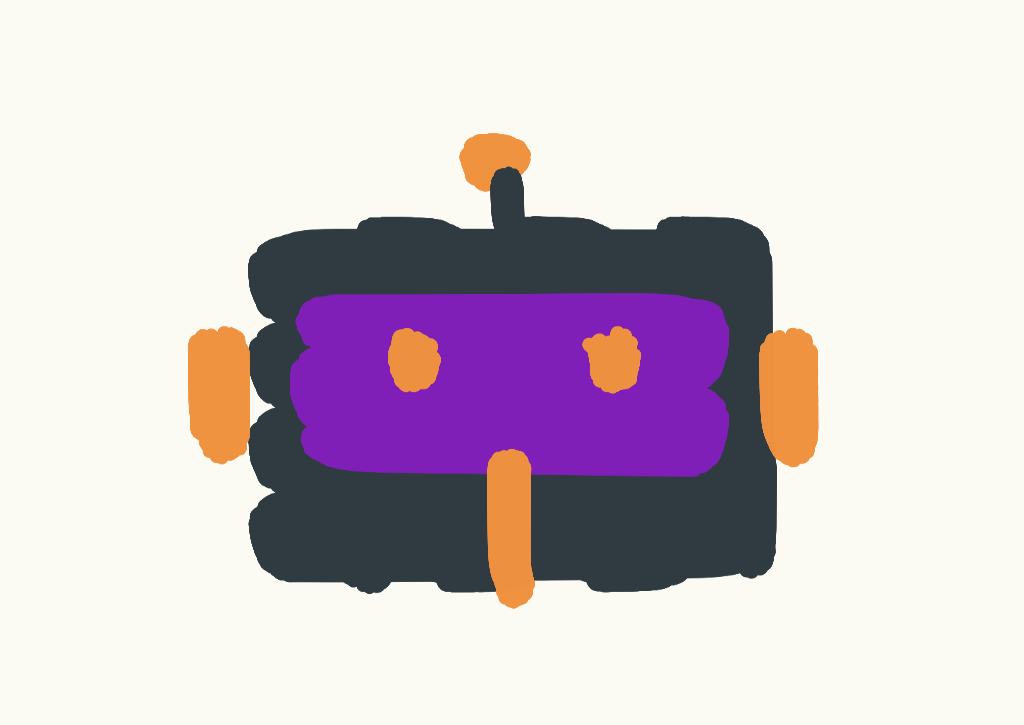}} &
    \fcolorbox{black!18}{white}{\includegraphics[width=0.188\textwidth]{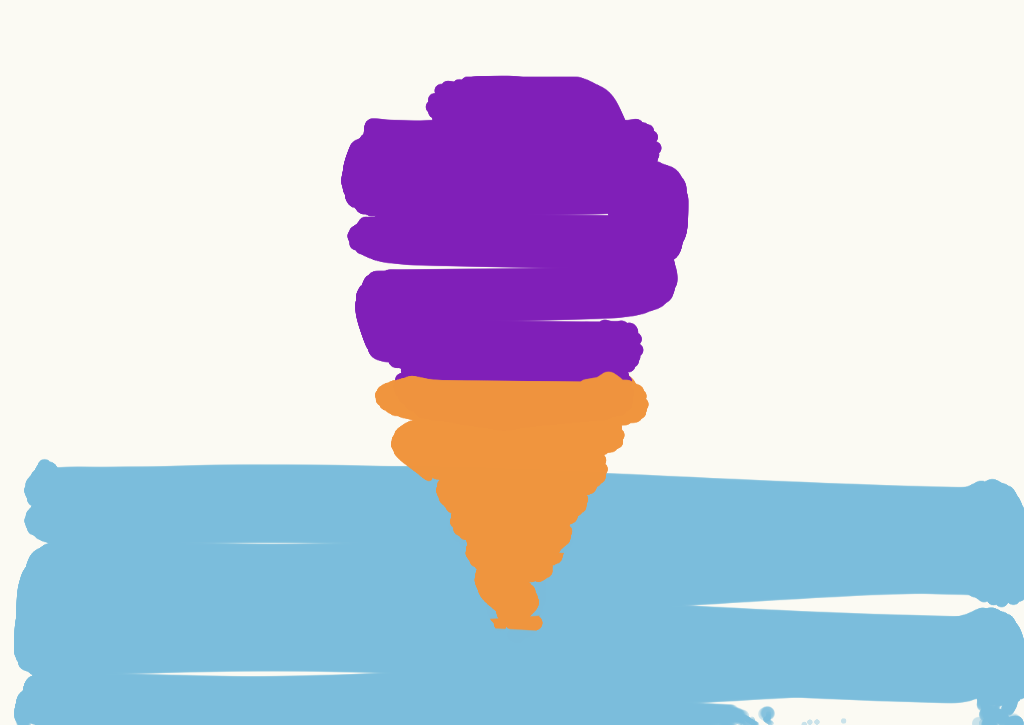}} &
    \fcolorbox{black!18}{white}{\includegraphics[width=0.188\textwidth]{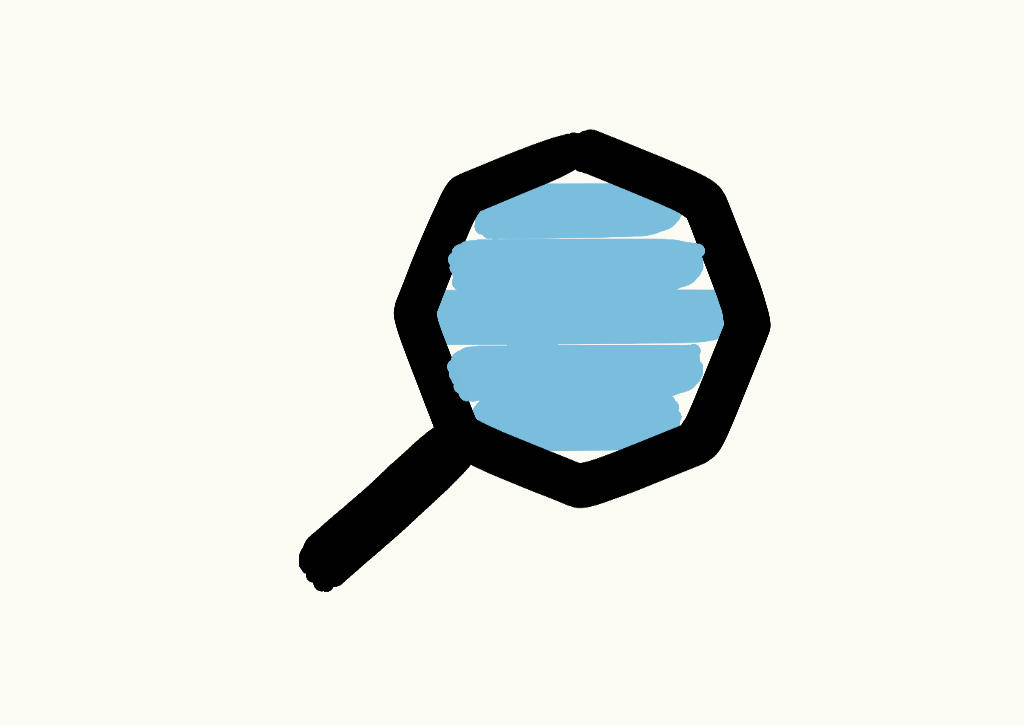}}
  \end{tabular}}
  \caption{\textbf{Zero-Shot Continuous Stroke Painting on ArkPaint OOD.}
  Top row: unseen ground-truth reference artworks across geometric shapes, character calligraphy, and multi-layered objects.
  Bottom row: corresponding canvases painted zero-shot by \ruarone{} via multi-waypoint continuous brush trajectories.}
  \label{fig:robopaint_showcase}
\end{figure}

\begin{itemize}
  \item \textbf{LIBERO}~\cite{liu2023libero}: Single-arm 7-DoF Franka Panda tabletop benchmark spanning $40$ tasks across four suites (\texttt{libero\_spatial}, \texttt{libero\_object}, \texttt{libero\_goal}, and \texttt{libero\_10}), evaluated in-domain over $200$ episodes ($5$ episodes per task on initial-state indices \texttt{40..44} from LIBERO's standard $50$-state pool; all OOD evaluation benchmarks below use strictly disjoint tasks, perturbations, or held-out seeds) under a $100$-turn closed-loop horizon and \rpent{}'s $25{,}000$-environment-step ceiling (\texttt{max\_episode\_steps=25000}) using generic dynamics-free Cartesian servo clipping ($0.03\text{ m}$ translational and $0.12\text{ rad}$ rotational per-step $\ell_2$ bounds without querying internal MuJoCo mass/Jacobian matrices or inverse kinematics; Appendix~\ref{app:cross_protocol}).
  \item \textbf{RoboTwin~2.0}~\cite{chen2025robotwin2}: Bimanual manipulation benchmark on dual 6-DoF Aloha-AgileX arms in SAPIEN with collision-free cuRobo motion planning across $50$ coordinated dual-arm tasks, evaluated on official \texttt{demo\_randomized} seeds (\texttt{100000+}, unseen clutter and tabletop layouts) over $249$ valid episodes across all locally evaluated models ($250$ scheduled minus one upstream asset-initialization exclusion on \texttt{place\_a2b\_\allowbreak right-s100005}; GPT-6~Astra evaluates $195/250 = 78.0\%$ after standalone seed re-initialization, or $77.9\%$ on the $249$-episode subset) under a $100$-turn horizon.
  \item \textbf{RoboDojo}~\cite{robodojo2026}: Bimanual manipulation benchmark on dual 6-DoF ARX-X5 arms in Isaac~Sim across $54$ task settings spanning Generalization, Precision, Long-Horizon, Memory, and Open categories, evaluated over $270$ episodes on held-out deterministic layouts \texttt{20..24} (\texttt{seed=0}) under a $100$-turn horizon.
  \item \textbf{RoboLab-120}~\cite{yang2026robolab}: Single-arm 7-DoF Franka + Robotiq~2F-85 manipulation suite in IsaacLab across $120$ DROID tasks ($64$ Simple, $39$ Moderate, and $17$ Complex), evaluated over $240$ episodes on held-out seeds \texttt{1000..1001} under a $100$-turn horizon, reporting both binary success rate and native subgoal progress score.
  \item \textbf{Meta-World}~\cite{yu2019metaworld}: Single-arm 4-DoF Sawyer tabletop suite across all $50$ MT50 tasks, evaluated over $275$ episodes ($45$ \texttt{ML45} in-domain tasks $\times 5$ episodes from \texttt{MT1(seed=1000)} plus $5$ held-out \texttt{ML45-OOD} tasks $\times 10$ episodes) with position-only Cartesian control under a $100$-turn horizon.
  \item \textbf{ManiSkill~3}~\cite{tao2024maniskill3}: Multi-morphology SAPIEN benchmark spanning $22$ tasks ($20$ single-arm tasks across Franka Panda, WidowX-AI, 5-DoF SO-100, and Stick tool use, plus $2$ dual-arm Panda tasks), evaluated over $220$ episodes ($10$ per task on held-out seeds \texttt{1000..1009}) under a $100$-turn horizon.
  \item \textbf{ArkPaint}~\cite{agentark2026}: Continuous brushwork painting benchmark built on Unity AgentArk (\texttt{Task107\_RobotPainting}) using a single-arm 7-DoF Panda brush with two live $960\times 720$ RGB views (\texttt{overhead} and \texttt{side}, without depth channels or practice sheets) plus a static target reference image, paired with our curated tiered reference-artwork training splits ($900$ scenes across Tiers~S1--S2) and strictly held-out evaluation split ($30$ unseen artworks across Tiers~S1--S3, $10$ per tier). Models execute $K_{\max}=16$ timed flange brush waypoints per call ($96$-step episode cap) under a $100$-turn horizon, reporting continuous canvas visual similarity score ($0\text{--}100$) and threshold pass rate ($\ge 0.50$). Representative zero-shot canvases painted by \ruarone{} are visualized in Figure~\ref{fig:robopaint_showcase}.
  \item \textbf{LIBERO-PRO}~\cite{zhou2025liberopro}: Single-arm 7-DoF Franka Panda OOD perturbation benchmark augmenting the four LIBERO suites across Object appearance, Spatial swap, Language phrasing, and Task-goal re-composition, evaluated strictly zero-shot over $156$ valid tasks ($780$ episodes across seeds \texttt{40..44}; four upstream tasks with empty initial-state arrays excluded) under the same $100$-turn, $25{,}000$-environment-step \rpent{} Cartesian servo protocol as LIBERO.
  \item \textbf{RoboUniverse}~\cite{liu2026robouniverse}: Strictly unseen OpenUSD manipulation benchmark in Isaac~Sim (Omniverse RTX) spanning $200$ tasks stratified from \texttt{heldout500.csv} ($100$ single-arm Franka tasks across $9$ skill families and $100$ bimanual AgileX Piper tasks across $7$ skill families), evaluated under a $100$-turn horizon.
\end{itemize}

\paragraph{General Multimodal and Reasoning Evaluation.}
To measure general capability retention and out-of-domain reasoning transfer in Section~\ref{sec:exp_general} (Figure~\ref{fig:general_capabilities}), we evaluate untuned \qwenbase{} Base, Lento~1.0~\cite{zhang2026lento} (trained with CoT-free robot demonstration SFT, but evaluated here with explicit thinking enabled identically to Base and \ruarone{}), and \ruarone{} [Stage~2] under a unified stateless single-turn protocol without robot tools using \texttt{EvalScope~1.13.0}~\cite{evalscope113} deterministic rule and execution graders ($T=1.0, \text{top-}p=0.95, \text{top-}k=20$, explicit thinking enabled, up to $65{,}536$ output tokens) across seven general benchmarks totaling $3{,}554$ questions ($5{,}783$ sampled responses) per model: \textbf{RealWorldQA}~\cite{xai2024realworldqa} ($765\times 1$), \textbf{ERQA}~\cite{gemini2025robotics} ($400\times 1$), \textbf{MMMU-Pro}~\cite{yue2025mmmupro} (\texttt{standard10}, $1{,}730\times 1$), \textbf{IFBench}~\cite{pyatkin2025ifbench} ($300\times 1$), \textbf{GPQA-Diamond}~\cite{rein2024gpqa} ($198\times 8$), \textbf{AIME~2026}~\cite{evalscopeAime26} ($30\times 16$), and \textbf{LiveCodeBench~v6}~\cite{jain2025livecodebench,evalscopeLcb} ($131\times 4$).

% =========================================================================
% APPENDIX D: Complete RUA-Harness Specification
% =========================================================================
\section{Complete \texorpdfstring{\ruaharness{}}{RUA-Harness} Specification}
\label{app:harness_spec}

\subsection{Tool JSON Schemas and Turn Validation}
\label{app:tool_schemas}

Table~\ref{tab:tool_schemas} details the JSON tools exposed identically across simulated and physical robot sessions, while Table~\ref{tab:orientation_cheatsheet} lists the canonical fixed-axis RPY orientation table injected via \texttt{orientation\_cheatsheet}.

\ruatableToolSchemas
\ruatableOrientationCheatsheet

\paragraph{Deterministic Single-Tool Turn State Machine.}
Each assistant reply is parsed by \texttt{Qwen35ToolCallParser} and validated against our single-tool protocol before advancing simulator or robot execution:
\begin{enumerate}
  \item \textbf{Single-Tool Mutual Exclusivity:} Each assistant reply emits a single structured tool call $u_t \in \Uperc \sqcup \Uact$, preventing unverified open-loop chaining across stale coordinates and keeping visual return payloads compact.
  \item \textbf{Bounded Schema Retry and Native Completion:} When an output omits a tool call or fails JSON schema validation, the conversation harness permits at most one corrective turn retry, resetting the retry allowance after each valid tool call. Episodes conclude automatically when the simulator's native task-completion predicate is satisfied during \texttt{execute\_actions} (or \texttt{submit\_painting} in ArkPaint) or when turn and step budgets expire. If single-turn generation hits the $8{,}192$-token limit, the rollout terminates immediately as \texttt{response\_\allowbreak truncated} ($r_{\mathrm{trunc}} = -0.1$ during RL).
  \item \textbf{Recorded-Frame and Mask Provenance:} Every captured observation stores its immutable RGB-D buffer and calibrated camera parameters $(I_{s,v}^{\mathrm{rgb}}, D_{s,v})$. Each \texttt{mask\_id} returned by \texttt{segment} binds both its capture step and camera view automatically; any mismatched frame or empty-mask query inside \texttt{back\_project} returns a structured JSON diagnostic payload without prematurely aborting the episode.
\end{enumerate}

\subsection{Unified System Prompt Structure}
\label{app:system_prompts}

Every episode receives a concise, modular system prompt assembled from \texttt{general.md}, \texttt{episode.md}, and a compact morphology header (specifying active cameras, workspace limits, single- vs.\ dual-arm schema, and \texttt{orientation\_cheatsheet}):
\begin{tcolorbox}[
  enhanced,
  colback=ruaHeroBg,
  colframe=ruaHeroBorder,
  boxrule=0.5pt,
  arc=3pt,
  left=10pt,
  right=10pt,
  top=7pt,
  bottom=7pt,
  fontupper=\footnotesize\ttfamily
]
You control a physical or simulated robot workspace in a unified right-handed mounting-base frame (+X forward, +Y left, +Z up; positions in centimeters, fixed-axis roll/pitch/yaw in radians).\\
1. Coordinate \& TCP Contract: pose.xyz refers to the calibrated inner-pad grasp TCP (not wrist flange or camera bracket). In dual-arm setups, specify arm ("left" or "right"); the inactive arm holds its target.\\
2. Single-Tool Episode Protocol: Keep one conversation for the entire task and emit one tool call per reply. All step=0 camera views are supplied in the opening message, so call segment, back\_project, or execute\_actions directly on turn 1 without calling view\_env first.\\
3. Grounded 3D Measurement: segment identifies visible objects via SAM3 and directly returns mask\_id, 2D box, world\_xyz (median), top\_z\_cm (p95), size\_xyz\_cm (p05-p95), and axis\_yaw. Use back\_project for targeted pixel, box, or height-filtered z\_range\_cm mask queries.\\
4. Act-Then-Observe Chunking: Keep thinking concise and pack multi-step sequences (approach, descend, set\_gripper, lift) into execute\_actions (1..K move\_to/set\_gripper actions) with selective post-motion observe; refine from action feedback, jaw\_mm, and visual observations until native task completion ends the episode.
\end{tcolorbox}

% =========================================================================
% APPENDIX E: Theoretical Analysis and Mathematical Proofs
% =========================================================================
\section{Mathematical Analysis and Proofs}
\label{app:math_proofs}

\subsection{Contextual POMDP Analysis of Heterogeneous Simulator Scaling}
\label{app:proof_prop1_epistemic}

We provide a stylized conditional analysis of why training on a single simulator can incentivize brittle 2D observational shortcuts and how \ruaharness{}, \dagpo{}, and \ruainfra{} cooperate to favor 3D-grounded policies when cross-simulator shortcut deficit is sufficiently large.
Each simulator $e \in \mathcal{E}$ is governed by latent context $\phi_e \in \Phi$ (encompassing camera projection, arm kinematics, and contact dynamics) that is not directly observed as metric 3D parameters in opening 2D RGB views $I_0^{\mathrm{rgb}}$, inducing an epistemic contextual POMDP~\cite{ghosh2021epistemic}.
For any simulator-context distribution $\tilde{P} \in \Delta(\Phi)$, let $J_{\tilde{P}}(\pi) \triangleq \E_{e \sim \tilde{P},\, q \sim \mathcal{D}_e,\, \tau \sim \mathbb{P}_{\pi, \phi_e}(\cdot \mid q)}[R(\tau)]$ denote the expected shaped return (Eq.~\ref{eq:shaped_reward}, where $0 \le \Rtask(\tau) \le 1$ and $R(\tau) \le \Rtask(\tau)$).
We compare two stylized policy families:
(i)~\emph{context-blind 2D shortcut policies} $\pi_{\mathrm{short}} \in \Pi_{\mathrm{short}}$ that bypass 3D depth verification and map $(g, I_0^{\mathrm{rgb}})$ directly to open-loop action chunks~\cite{song2020observational} within soft token budget $L_{\mathrm{soft}}$ ($\ell(\tau)=0$, so $R(\tau)=\Rtask(\tau)$), with minimum achievable expected task-score deficit (\emph{shortcut deficit}, equal to failure rate under binary rewards) $\mathcal{B}(\tilde{P}) \triangleq 1 - \sup_{\pi_{\mathrm{short}} \in \Pi_{\mathrm{short}}} \E_{e \sim \tilde{P},\, q,\, \tau \sim \mathbb{P}_{\pi_{\mathrm{short}}, \phi_e}(\cdot \mid q)}[\Rtask(\tau)]$; and
(ii)~an \emph{active grounded policy} $\pi_{\mathrm{act}}$ that queries canonical 3D geometry ($\Uperc$) and adapts actuation ($\Uact$) to closed-loop feedback, achieving per-simulator task-score deficit $\varepsilon_{\mathrm{act}}(e) \triangleq 1 - \E_{\pi_{\mathrm{act}}, \phi_e}[\Rtask(\tau)] \le \varepsilon_{\mathrm{act}}$ and deliberation penalty overhead $\eta_{\mathrm{perc}}(e) \triangleq \E_{\pi_{\mathrm{act}}, \phi_e}[\Rtask(\tau) - R(\tau)] \le \eta_{\mathrm{perc}}$ across all $\phi_e \in \Phi$.

\begin{proposition}[Conditional Dominance of Active 3D Grounding Under Cross-Simulator Shortcut Deficit]
\label{prop:epistemic_heterogeneity}
Under the contextual POMDP above with $\Rtask(\tau) \in [0, 1]$ and $R(\tau) \le \Rtask(\tau)$:
\begin{enumerate}
  \item \textbf{Single-Simulator Shortcut Incentive:} On a single simulator $\tilde{P} = \delta_{\phi_{e_0}}$ whose fixed camera and tabletop geometry permit low shortcut deficit $\mathcal{B}(\delta_{\phi_{e_0}}) < \varepsilon_{\mathrm{act}}(e_0) + \eta_{\mathrm{perc}}(e_0)$, for every $\delta \in \big(0,\, \varepsilon_{\mathrm{act}}(e_0) + \eta_{\mathrm{perc}}(e_0) - \mathcal{B}(\delta_{\phi_{e_0}})\big)$ there exists $\pi_{\mathrm{short}}^{\star} \in \Pi_{\mathrm{short}}$ such that $J_{\delta_{\phi_{e_0}}}(\pi_{\mathrm{short}}^{\star}) > J_{\delta_{\phi_{e_0}}}(\pi_{\mathrm{act}})$, yet on any OOD test distribution $P_{\mathrm{test}} \in \Delta(\Phi)$, $\pi_{\mathrm{short}}^{\star}$ suffers expected ID-to-OOD task-score drop at least $\mathcal{B}(P_{\mathrm{test}}) - \mathcal{B}(\delta_{\phi_{e_0}}) - \delta$, whereas $\pi_{\mathrm{act}}$ retains task score at least $1 - \varepsilon_{\mathrm{act}}$.
  \item \textbf{Sufficient Dominance Condition and Concentration Bound:} Over an effective post-filter multi-simulator batch distribution $\tilde{P}_{\mathrm{batch}} \in \Delta(\Phi)$, whenever cross-simulator variation renders the shortcut family's minimum deficit larger than active grounding overhead,
  \begin{equation}
    \underbrace{\mathcal{B}\big(\tilde{P}_{\mathrm{batch}}\big)}_{\text{2D shortcut score deficit}} \;>\; \underbrace{\varepsilon_{\mathrm{act}} + \eta_{\mathrm{perc}}}_{\text{active 3D deficit + deliberation cost}},
    \label{eq:heterogeneity_threshold}
  \end{equation}
  $\pi_{\mathrm{act}}$ strictly outperforms all policies in $\Pi_{\mathrm{short}}$: $J_{\tilde{P}_{\mathrm{batch}}}(\pi_{\mathrm{act}}) > \sup_{\pi_{\mathrm{short}} \in \Pi_{\mathrm{short}}} J_{\tilde{P}_{\mathrm{batch}}}(\pi_{\mathrm{short}})$. Conversely, if throughput skew concentrates $\tilde{P}_{\mathrm{batch}}(e_0) \ge 1 - \xi$ onto one fast simulator $e_0$, then $\mathcal{B}(\tilde{P}_{\mathrm{batch}}) \le \mathcal{B}(\delta_{\phi_{e_0}}) + \xi$, violating Eq.~\eqref{eq:heterogeneity_threshold} whenever non-dominant batch mass $\xi < \varepsilon_{\mathrm{act}} + \eta_{\mathrm{perc}} - \mathcal{B}(\delta_{\phi_{e_0}})$.
\end{enumerate}
\end{proposition}

\begin{proof}
For $\pi_{\mathrm{act}}$, the definitions of $\varepsilon_{\mathrm{act}}(e)$ and $\eta_{\mathrm{perc}}(e)$ give $J_{\delta_{\phi_e}}(\pi_{\mathrm{act}}) = 1 - \varepsilon_{\mathrm{act}}(e) - \eta_{\mathrm{perc}}(e) \ge 1 - \varepsilon_{\mathrm{act}} - \eta_{\mathrm{perc}}$, so integrating over any $\tilde{P} \in \Delta(\Phi)$ yields $J_{\tilde{P}}(\pi_{\mathrm{act}}) \ge 1 - \varepsilon_{\mathrm{act}} - \eta_{\mathrm{perc}}$. For any $\pi_{\mathrm{short}} \in \Pi_{\mathrm{short}}$, $R(\tau) \le \Rtask(\tau)$ gives $\sup_{\pi_{\mathrm{short}}} J_{\tilde{P}}(\pi_{\mathrm{short}}) \le 1 - \mathcal{B}(\tilde{P})$.

\emph{Part 1.} On $\delta_{\phi_{e_0}}$, because $\Pi_{\mathrm{short}}$ operates within $L_{\mathrm{soft}}$ without truncation ($R(\tau) = \Rtask(\tau)$), choosing $\pi_{\mathrm{short}}^{\star} \in \Pi_{\mathrm{short}}$ within $\delta$ of the supremum in $\mathcal{B}(\delta_{\phi_{e_0}})$ yields $J_{\delta_{\phi_{e_0}}}(\pi_{\mathrm{short}}^{\star}) \ge 1 - \mathcal{B}(\delta_{\phi_{e_0}}) - \delta > 1 - \varepsilon_{\mathrm{act}}(e_0) - \eta_{\mathrm{perc}}(e_0) = J_{\delta_{\phi_{e_0}}}(\pi_{\mathrm{act}})$. On $P_{\mathrm{test}}$, $\pi_{\mathrm{short}}^{\star} \in \Pi_{\mathrm{short}}$ achieves expected task score at most $1 - \mathcal{B}(P_{\mathrm{test}})$, so its ID-to-OOD drop from $\phi_{e_0}$ is at least $\big(1 - \mathcal{B}(\delta_{\phi_{e_0}}) - \delta\big) - \big(1 - \mathcal{B}(P_{\mathrm{test}})\big) = \mathcal{B}(P_{\mathrm{test}}) - \mathcal{B}(\delta_{\phi_{e_0}}) - \delta$, while $\pi_{\mathrm{act}}$ retains $1 - \varepsilon_{\mathrm{act}}(e_{\mathrm{test}}) \ge 1 - \varepsilon_{\mathrm{act}}$.

\emph{Part 2.} Subtracting the shortcut upper bound from the grounded lower bound on $\tilde{P}_{\mathrm{batch}}$ gives $J_{\tilde{P}_{\mathrm{batch}}}(\pi_{\mathrm{act}}) - \sup_{\pi_{\mathrm{short}}} J_{\tilde{P}_{\mathrm{batch}}}(\pi_{\mathrm{short}}) \ge \mathcal{B}(\tilde{P}_{\mathrm{batch}}) - (\varepsilon_{\mathrm{act}} + \eta_{\mathrm{perc}}) > 0$ under Eq.~\eqref{eq:heterogeneity_threshold}. If $\tilde{P}_{\mathrm{batch}}(e_0) \ge 1 - \xi$, evaluating an $\epsilon$-optimal shortcut policy for $e_0$ under $\tilde{P}_{\mathrm{batch}}$ using $\Rtask \ge 0$ gives $1 - \mathcal{B}(\tilde{P}_{\mathrm{batch}}) \ge (1 - \xi)(1 - \mathcal{B}(\delta_{\phi_{e_0}}) - \epsilon) \ge 1 - \mathcal{B}(\delta_{\phi_{e_0}}) - \xi - \epsilon$; letting $\epsilon \downarrow 0$ yields $\mathcal{B}(\tilde{P}_{\mathrm{batch}}) \le \mathcal{B}(\delta_{\phi_{e_0}}) + \xi$.
\end{proof}

\paragraph{Co-Design Synergy Across Pillars.}
Equation~\eqref{eq:heterogeneity_threshold} clarifies how \ruarone{}'s three components work together:
(1)~\textbf{\ruaharness{}} (Section~\ref{sec:harness}) \emph{lowers the right-hand side} ($\varepsilon_{\mathrm{act}} + \eta_{\mathrm{perc}}$) via calibrated RGB-D unprojection, canonical base frames, and multi-step action chunking;
(2)~\textbf{\dagpo{} and heterogeneous simulator scaling} (Section~\ref{sec:async_rl}) \emph{raise and protect the left-hand side} ($\mathcal{B}(\tilde{P}_{\mathrm{batch}})$) by spanning diverse camera geometries, kinematics, and dynamics while bounding single-simulator concentration ($1 - \xi$) and zero-variance collapse via cross-simulator batch quotas and frontier difficulty sampling; and
(3)~\textbf{\ruainfra{}} (Section~\ref{sec:infra}) \emph{sustains throughput for $\tilde{P}_{\mathrm{batch}}$} under the $20\times$ runtime skew via hybrid GPU isolation, episode-level early slot release, and quota-driven ready-buffer backpressure.

\subsection{Pre-Filter Token Denominator and Self-Normalized IPW}
\label{app:proof_icepop_ipw}

\paragraph{Why the Pre-Filter Token Denominator Prevents Gradient Inflation.}
In the \dagpo{} actor objective (Eq.~\ref{eq:actor_loss}), each compacted prefix chain $j \in \mathcal{J}(\tau_i)$ of trajectory $\tau_i$ has length $|y_j|$ and valid assistant-token mask $m_{j,t} \in \{0, 1\}$ ($m_{j,t} = 1$ on valid assistant reasoning and tool-call tokens, and $m_{j,t} = 0$ on prompt, observation, or masked invalid-retry tokens).
We track three token counts for trajectory $\tau_i$ in mini-batch $k$ ($G_k$ logical trajectories):
\begin{itemize}
  \item $n_j = \max\!\big(1, \sum_{t=1}^{|y_j|} m_{j,t}\big)$: the \emph{pre-filter valid token count} in chain $j$ before off-policy trust-band gating;
  \item $N_i = \sum_{j'\in\mathcal{J}(\tau_i)} n_{j'}$: the total valid assistant response tokens across all compacted chains of trajectory $\tau_i$; and
  \item $s_j = \sum_{t=1}^{|y_j|} m_{j,t}\, b_{j,t}$: the \emph{post-filter surviving token count} in chain $j$ after applying bilateral trust-band gate $b_{j,t} = \I\big[w_{j,t} \in [\rho_{\min}, \rho_{\max}]\big] \in \{0, 1\}$ ($[\rho_{\min}, \rho_{\max}] = [0.2, 5.0]$), satisfying $0 \le s_j \le n_j$.
\end{itemize}
Suppose a stale off-policy chain $j$ has $n_j = 400$ valid assistant tokens, of which $399$ drift outside $[0.2, 5.0]$ so only $s_j = 1$ token survives.
Normalizing chain $j$ by its \emph{post-filter} count $s_j$ instead of its \emph{pre-filter} count $n_j$ would assign that single surviving token normalization coefficient
\begin{equation}
  \frac{1}{G_k}\cdot \frac{n_j}{N_i} \cdot \frac{1}{s_j} \;=\; \frac{n_j}{s_j} \cdot \frac{1}{G_k N_i},
\end{equation}
inflating its effective loss scaling $400\times$ relative to an unmasked token.
Keeping the \emph{pre-filter} denominator $n_j$ in Eq.~\eqref{eq:actor_loss} cancels $n_j$ ($\frac{n_j}{N_i}\cdot \frac{1}{n_j} = \frac{1}{N_i}$): every surviving token receives bounded normalization coefficient $\frac{1}{G_k N_i}$, heavily drifted chains are attenuated by their surviving fraction $s_j / n_j \in [0, 1]$, and trajectory $\tau_i$'s total normalization mass satisfies $\frac{1}{G_k N_i}\sum_{j\in\mathcal{J}(\tau_i)} s_j \le \frac{1}{G_k}$ (with equality when $s_j = n_j$ for all $j$).

\paragraph{Consistent Population Monitoring via Self-Normalized IPW.}
During Stage~2 training, the hierarchical frontier difficulty sampler intentionally concentrates online rollouts on intermediate-difficulty skill buckets while down-weighting mastered and persistently failing buckets.
Consequently, the raw batch-averaged task score under-samples mastered skills and understates population-wide progress.
To monitor population-wide capability progress across all skill buckets of each simulator $e$ online without running separate evaluation sweeps (used strictly for telemetry such as Figure~\ref{fig:overview}a rather than actor gradient weighting), we compute a self-normalized Horvitz-Thompson inverse-probability-weighted (IPW) estimator.

Let $\mathcal{B}_e$ denote the $|\mathcal{B}_e|$ skill buckets in simulator $e$, where bucket $b \in \mathcal{B}_e$ has true mean task score $\mu_b \in [0, 1]$ and uniform target weight $1 / |\mathcal{B}_e|$.
Under Section~\ref{sec:rl_curriculum}'s frontier sampler (Eq.~\ref{eq:frontier_sampler}, with $[p_{\mathrm{low}}, p_{\mathrm{high}}] = [0.10, 0.85]$, $w_{\mathrm{exp}} = 0.45$, $w_{\mathrm{mast}} = 0.15$, $w_{\mathrm{cold}} = 0.10$, and $z_{\min} = 3$), each issued rollout group $m$ draws skill bucket $b(m) \in \mathcal{B}_e$ with probability $q_{b(m)} = w_{b(m)} / \sum_{b'\in\mathcal{B}_e} w_{b'}$ and records issuance weight $w_m \equiv w_{b(m)} \ge w_{\mathrm{cold}} = 0.10$.
Let $\mathcal{G}_{\mathrm{done}}^{(e)}$ denote all rollout groups completed for simulator $e$ during a step (prior to zero-variance filtering), with group mean task score $\bar{R}_{\mathrm{task}, m} = \frac{1}{G}\sum_{i=1}^{G} \Rtask(\tau_{m,i})$.
The self-normalized IPW estimator is:
\begin{equation}
  \hat{\mu}_{\mathrm{IPW}}^{(e)} = \frac{\sum_{m \in \mathcal{G}_{\mathrm{done}}^{(e)}} \bar{R}_{\mathrm{task}, m} / w_m}{\sum_{m \in \mathcal{G}_{\mathrm{done}}^{(e)}} 1 / w_m}.
  \label{eq:ipw_estimator}
\end{equation}
Conditioned on steady-state weights $\{w_b\}_{b\in\mathcal{B}_e}$ within an update window, since $w_b \ge w_{\mathrm{cold}} = 0.10 > 0$ and $\E[\bar{R}_{\mathrm{task}, m} \mid b(m) = b] = \mu_b$, conditional expectations over bucket sampling $q_b$ satisfy
\begin{equation}
  \E\!\left[\frac{\bar{R}_{\mathrm{task}, m}}{w_m} \,\middle|\, \{w_b\}\right] = \sum_{b\in\mathcal{B}_e} q_b \frac{\mu_b}{w_b} = \frac{\sum_{b\in\mathcal{B}_e} \mu_b}{\sum_{b'\in\mathcal{B}_e} w_{b'}}, \qquad \E\!\left[\frac{1}{w_m} \,\middle|\, \{w_b\}\right] = \sum_{b\in\mathcal{B}_e} q_b \frac{1}{w_b} = \frac{|\mathcal{B}_e|}{\sum_{b'\in\mathcal{B}_e} w_{b'}}.
\end{equation}
Because $\mathcal{G}_{\mathrm{done}}^{(e)}$ retains all completed groups before zero-variance filtering and $1/w_m \le 1/w_{\mathrm{cold}} = 10$ has bounded variance, under a quasi-stationary window approximation (ignoring small finite-sample ratio bias and completion-latency skew across buckets) the ratio in Eq.~\eqref{eq:ipw_estimator} cancels $\sum_{b'\in\mathcal{B}_e} w_{b'}$ and is asymptotically consistent (by the law of large numbers and Slutsky's theorem as $|\mathcal{G}_{\mathrm{done}}^{(e)}| \to \infty$) for the unweighted bucket mean $\frac{1}{|\mathcal{B}_e|}\sum_{b\in\mathcal{B}_e} \mu_b$.

% =========================================================================
% APPENDIX F: Further Analysis of Behavioral Patterns
% =========================================================================
\clearpage
\section{Further Analysis of Behavioral Patterns}
\label{app:behavioral_analysis}

This appendix examines how online reinforcement learning reshapes closed-loop decision-making at the trajectory level across heterogeneous simulators.
Appendix~\ref{sec:disc_patterns} quantifies tool-transition shifts, event-triggered deliberation, and conditional error-recovery scaling on OOD \texttt{LIBERO-PRO}, and Appendix~\ref{sec:disc_case_execution} contrasts an untuned perception-doubt rollout against grounded multi-step execution turn by turn in \texttt{RoboTwin~2.0}.

\subsection{Closed-Loop Behavioral Patterns}
\label{sec:disc_patterns}

\begin{figure}[!htbp]
  \centering
  \includegraphics[width=0.88\textwidth]{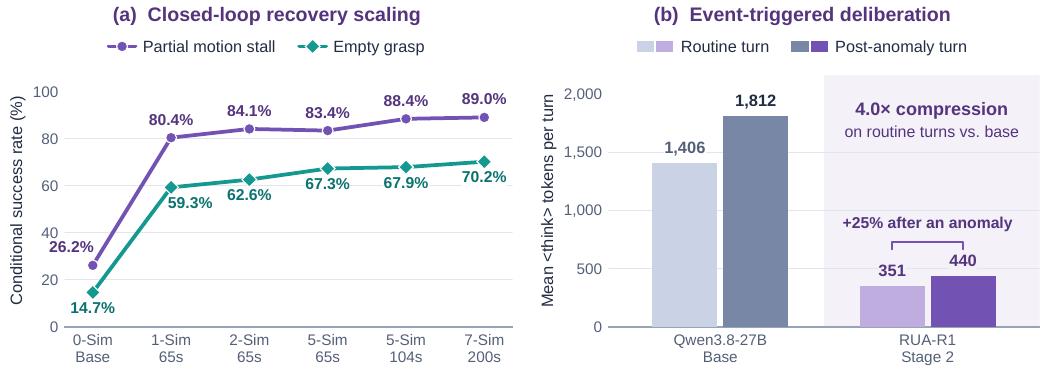}
  \caption{\textbf{Closed-Loop Behavioral Scaling on OOD LIBERO-PRO.}
  \textbf{(a)} Empirical conditional error-recovery success rate following \texttt{partial} motion stalls (\emph{Post-\texttt{partial} Rec.}) and empty gripper closures (\emph{Empty-Grasp Rec.}) across the $590$ perturbed episodes of the matched OOD LIBERO-PRO suites (\texttt{Spatial}, \texttt{Object}, and \texttt{Goal}), comparing $65$-step regimes (\texttt{1-Sim}, \texttt{2-Sim}, \texttt{5-Sim}), matched-experience \texttt{5-Sim (104s)}, and \ruarone{} (\texttt{7-Sim, 200s}).
  \textbf{(b)} Event-triggered deliberation comparing mean \texttt{<think>} tokens on routine normal turns versus turns immediately following a physical anomaly.}
  \label{fig:behavioral_patterns}
\end{figure}

To quantify how heterogeneous RL reorganizes closed-loop execution beyond aggregate task success, we track tool-transition statistics, turn-level reasoning lengths, and two empirical conditional recovery metrics over each policy's own encountered anomaly episodes on OOD \texttt{LIBERO-PRO} (Figure~\ref{fig:behavioral_patterns}; note that because each policy induces its own distribution of anomalous states and \texttt{move\_to partial} includes both early contact stops and kinematic stalls, these metrics summarize realized recovery conditioned on policy-visited anomalies rather than counterfactual recovery from identical failure states):
\textbf{Post-\texttt{partial} Rec.}, the final task success rate across episodes where at least one \texttt{move\_to} command stops early with \texttt{status="partial"} due to physical contact, collision, or reach limits; and
\textbf{Empty-Grasp Rec.}, the final task success rate across episodes where a gripper-close command finishes empty (\texttt{jaw\_mm} $< 1.5\text{ mm}$), requiring miss detection and re-grasping.
Three consistent behavioral shifts appear across evaluation trajectories:
\begin{enumerate}
  \item \textbf{Collapse of Perception-Doubt Loops:} Before RL post-training, the untuned VLM frequently mistrusts initial 3D surface estimates and repeatedly re-queries depth slices over the same region. On OOD \texttt{LIBERO-PRO}, \ruarone{} reduces redundant re-projection transitions (\texttt{segment} $\to$ \texttt{back\_project}) by $94.9\%$ ($632 \to 32$ transitions) while doubling direct post-segmentation 3D actuation probability ($31.3\% \to 62.9\%$), pairing with $K_{\max}=4$ action chunking to cut interaction turns on successful episodes ($20.9 \to 14.2$ turns; Table~\ref{tab:app_9env_efficiency}) and raise OOD accuracy.
  \item \textbf{Compact Routine Thought with Event-Triggered Deliberation:} Rather than suppressing diagnostic reasoning uniformly, online RL compresses both routine and post-anomaly \texttt{<think>} traces by $4.0\times$ ($1{,}406 \to 351$ tokens on normal turns and $1{,}812 \to 440$ tokens after physical anomalies; Figure~\ref{fig:behavioral_patterns}b), while preserving a $+25\%$ diagnostic expansion ($351 \to 440$ tokens) on turns immediately following a \texttt{partial} stall or empty grasp.
  \item \textbf{Error-Recovery Scaling Across Simulator Tiers:} Across the $590$ perturbed episodes of the matched OOD \texttt{LIBERO-PRO} suites (\texttt{Spatial}, \texttt{Object}, and \texttt{Goal}, aligned with Table~\ref{tab:env_scaling}), empty-grasp recovery climbs monotonically even at a fixed $65$-step budget ($14.7\%$ on Base $\to 59.3\%$ on \texttt{1-Sim} $\to 62.6\%$ on \texttt{2-Sim} $\to 67.3\%$ on \texttt{5-Sim [65s]}, despite $2.7\times$ fewer \texttt{LIBERO} episodes) and reaches $67.9\%$ on \texttt{5-Sim [104s]} and $70.2\%$ on seven-simulator \ruarone{} ($+10.9\text{ pp}$ over single-domain RL; Figure~\ref{fig:behavioral_patterns}a). Post-\texttt{partial} recovery similarly improves over single-domain RL ($80.4\%$) across \texttt{2-Sim [65s]} ($84.1\%$), \texttt{5-Sim [65s]} ($83.4\%$), \texttt{5-Sim [104s]} ($88.4\%$), and \ruarone{} ($89.0\%$, $+8.6\text{ pp}$ over \texttt{1-Sim}).
\end{enumerate}

\subsection{Case Study: Grounded Closed-Loop Execution}
\label{sec:disc_case_execution}

\begin{figure}[H]
  \centering
  \includegraphics[width=0.92\textwidth,height=0.58\textheight,keepaspectratio]{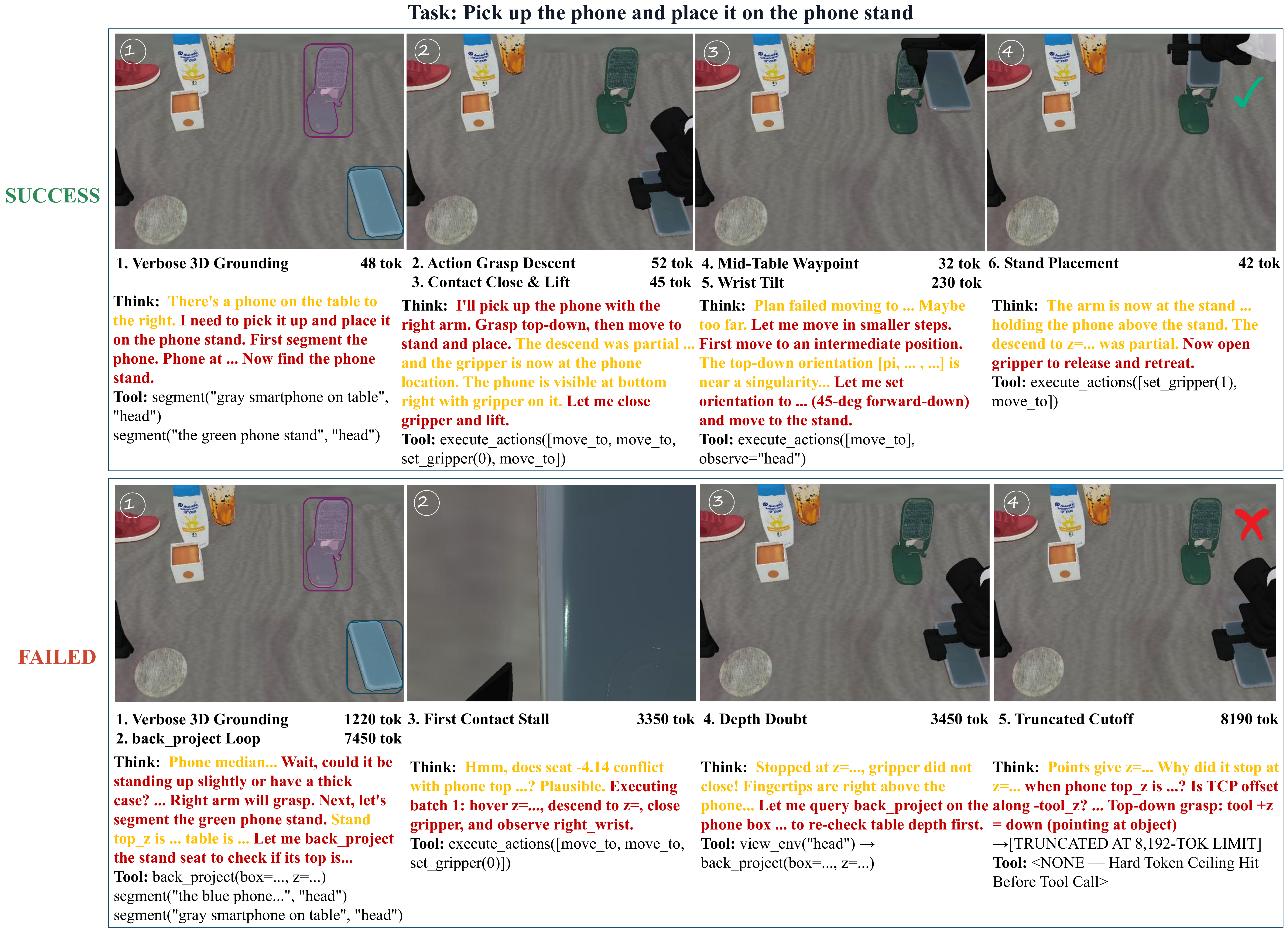}
  \caption{\textbf{Selected Key Phases on OOD Randomized Clutter in RoboTwin~2.0 (\texttt{place\_phone\_stand}, \texttt{s100010}).}
  Excerpts from a $12$-turn closed-loop rollout comparing untuned \qwenbase{} Base against \ruarone{} on unseen \texttt{demo\_randomized} clutter and layout (token counts above each excerpt report \texttt{<think>} tokens for that phase; episode completion totals across all turns including JSON tool calls are $2{,}273$ vs.\ $26{,}397$ tokens). In Panel~2 (top), after Turn~3's four-action chunk halts at the \texttt{partial} descent contact, Turn~4 dispatches \texttt{execute\_actions([set\_gripper(0), move\_to])} to close and lift.}
  \label{fig:case_phone_stand}
\end{figure}

Figure~\ref{fig:case_phone_stand} illustrates how the three statistical shifts in Appendix~\ref{sec:disc_patterns} operate within a single closed-loop episode on unseen \texttt{demo\_randomized} clutter and object placement in \texttt{RoboTwin~2.0} (\texttt{place\_phone\_stand}, \texttt{seed=100010}; while the base task appears in Stage~2 without clutter on seeds \texttt{0..1133}, evaluation randomizes distractor clutter, textures, and near-boundary poses).
Across all five evaluation seeds, untuned \qwenbase{} Base scores $0/5$ ($0\%$), whereas \ruarone{} solves all $5/5$ ($100\%$).
In the bottom panel of Figure~\ref{fig:case_phone_stand}, Base localizes both objects on Turns~$1\text{--}2$ ($1{,}220$ \texttt{<think>} tokens) yet spends Turns~$3\text{--}5$ ($7{,}450$ \texttt{<think>} tokens, zero physical motion) re-querying narrow \texttt{back\_project} height slices over the stand.
When its first descent stops early on Turn~$6$ (\texttt{status="partial"} at $z = -1.57\text{ cm}$), Base leaves the gripper open, doubts its tabletop depth estimate again on Turns~$7\text{--}8$, and aborts at Turn~$9$ upon hitting the $8{,}192$-token single-turn completion limit ($8{,}190$ text tokens plus special tokens; $26{,}397$ completion tokens total).

In the top panel of Figure~\ref{fig:case_phone_stand}, \ruarone{} completes the same episode in $12$ turns and $2{,}273$ total completion tokens ($11.6\times$ fewer tokens; six representative phases excerpted in Figure~\ref{fig:case_phone_stand}) through three coordinated behaviors:
(1)~\emph{direct action chunking}, localizing the phone and stand on Turns~$1\text{--}2$ ($48$ \texttt{<think>} tokens), selecting the right arm from canonical negative-$Y$ coordinates, and issuing a four-action approach-descend-grasp-lift chunk on Turn~$3$ ($52$ \texttt{<think>} tokens);
(2)~\emph{contact-aware chunk recovery}, recognizing on Turn~$4$ ($45$ \texttt{<think>} tokens) that Turn~3's \texttt{partial} descent stop halted the remaining chunk with the pads already positioned over the phone, and immediately issuing a follow-up \texttt{execute\_actions([set\_gripper(0), move\_to])} call to close the gripper and lift; and
(3)~\emph{kinematic stall adaptation}, advancing through an intermediate tabletop waypoint ($32$ \texttt{<think>} tokens) when direct top-down transport stalls, expanding diagnostic thinking to $230$ tokens on Turn~$10$ upon repeated reach-boundary stalls, and pitching the wrist forward $45^{\circ}$ (\texttt{rpy}=[2.36, 0, 1.57]) to extend reach and release the phone cleanly on Turn~$12$ ($42$ \texttt{<think>} tokens).

% =========================================================================
% APPENDIX G: Extended Experimental Results
% =========================================================================
\section{Extended Experimental Results}
\label{app:extended_results}

This appendix reports complete sub-suite, process-reward, and nine-benchmark efficiency breakdowns complementing Sections~\ref{sec:exp_main}--\ref{sec:exp_behavior_system}:
\begin{itemize}
  \item \textbf{Per-Suite LIBERO and Per-Perturbation LIBERO-PRO Scaling (Table~\ref{tab:app_libero_scaling}):} Table~\ref{tab:app_libero_scaling} reports complete four-suite ID and four-perturbation OOD scores across \texttt{1-Sim (65 steps)} ($74.4\%$), \texttt{2-Sim (65 steps)} ($75.8\%$), \texttt{5-Sim (65 steps)} ($73.2\%$, reflecting $2.7\times$ fewer \texttt{LIBERO} episodes and untrained \texttt{LIB-10}), \texttt{5-Sim (104 steps)} ($76.8\%$ at matched \texttt{LIBERO} experience), \texttt{5-Sim (130 steps)} ($78.8\%$), and seven-simulator \ruarone{} ($83.8\%$), which achieves the highest accuracy on every unseen perturbation axis ($81.0\%\text{--}90.0\%$).
  \item \textbf{Continuous Subgoal Process Rewards on RoboLab-120 and RoboDojo (Table~\ref{tab:app_process_rewards}):} Uncapped native simulator process scores ($0\text{--}100$) confirm substantial subgoal progression even on contact-rich Complex clutter ($71.7$ score, $50.0\%$ SR, $+11.8\text{ pp}$ over Stage~1) and held-out bimanual RoboDojo dimensions ($16.0$ five-dimension macro score vs.\ $3.5$ for Base).
  \item \textbf{Multi-Morphology and Unseen-Benchmark Sub-Splits (Table~\ref{tab:app_subsplits}):} \ruarone{} improves held-out Meta-World OOD tasks across $14.0\% \to 50.0\% \to 64.0\%$, reaches $100.0\%$ on dual-arm ManiSkill~3, achieves a $50.0\%$ pass rate ($42.0$ visual similarity) on ArkPaint, and lifts unseen RoboUniverse zero-shot accuracy across $10.5\% \to 24.0\% \to 26.5\%$ ($16.0\% \to 36.0\% \to 36.0\%$ on single-arm Franka and $5.0\% \to 12.0\% \to 17.0\%$ on unseen bimanual AgileX).
  \item \textbf{Nine-Benchmark Closed-Loop Efficiency (Table~\ref{tab:app_9env_efficiency}):} Across all nine simulation suites, \ruarone{} maintains $\le 0.1\%$ schema retry rates and dispatches $32.9\%\text{--}86.5\%$ full four-action chunks while substantially compressing per-turn token usage across all nine suites (and episode token usage across successful rollouts) relative to untuned Base.
\end{itemize}

\ruatableAppLiberoScaling
\ruatableAppProcessRewards
\ruatableAppSubSplits
\ruatableAppNineEnvEfficiency

\subsection{Cross-Protocol RUA Comparison}
\label{app:cross_protocol}

Because evaluation protocols across recent open-weight RUA works are not yet standardized, directly placing numbers from different controller families side by side in main-body Table~\ref{tab:main_sim} risks conflating high-level policy generalization with differences in low-level motion interpolation, simulator-step ceilings, and SFT dataset exposure. Table~\ref{tab:app_full_sim} compiles the full nine-benchmark reference alongside bare end-effector controls, PEAR~\cite{tang2026pear}, and Fast-RUA~\cite{guo2026fastrua}, each evaluated or quoted under its own native harness and protocol.

Specifically, existing RUA evaluations on LIBERO and LIBERO-PRO follow two distinct engineering lineages for translating high-level end-effector targets into low-level simulator ticks:
\begin{enumerate}
  \item \textbf{Cross-Simulator Generic Servo with Relaxed Step Ceilings:} Frameworks designed to evaluate high-level 3D grounding, multi-turn planning, and closed-loop failure recovery across heterogeneous engines and physical hardware (including \rpent{} / \ruarone{}, Harness~VLA~\cite{zhang2026harnessvla}, Lento~1.0~\cite{zhang2026lento}, PyRUA-Lean~\cite{si2026pyrualean}, and RoMA / Guava~\cite{hu2026roma,liu2026guava}) relax original VLA step caps ($4{,}000\text{--}25{,}000$ simulator steps; \texttt{max\_episode\_steps=25000} and \texttt{max\_turns=100} in \rpent{}). To maintain one simulator-agnostic control loop (\texttt{CartesianServoMixin}) aligned with real-robot safety limits without reading MuJoCo mass or Jacobian matrices, running an internal MuJoCo IK solver, or mutating \texttt{robosuite} controller state, \rpent{} clips per-step 3D Euclidean deltas conservatively ($0.03\text{ m}$ and $0.12\text{ rad}$ in $\ell_2$ norm, i.e., $60\%$ and $24\%$ of \texttt{OSC\_POSE}'s per-axis $0.05\text{ m}$ / $0.5\text{ rad}$ ceiling). Identical Cartesian displacements therefore consume more simulator ticks by design and are paired with a relaxed step cap so conservative low-level interpolation does not prematurely truncate multi-turn recovery.
  \item \textbf{Tight VLA Step Ceilings with Simulator-Coupled High-Speed Controllers:} Conversely, systems targeting the original $220\text{--}520$-step VLA horizon engineer aggressive, LIBERO-specific low-level controllers to minimize ticks per displacement. For example, PEAR~\cite{tang2026pear} queries internal \texttt{robosuite}/MuJoCo mass and Jacobian state (\texttt{opspace\_matrices}) to run an inertia-decoupled, lead-compensated PD tracker that saturates full $0.05\text{ m/step}$ speed with rapid $2\text{--}6$-step stall cutoffs, while PyRUA-Coder~\cite{si2026pyruacoder} runs an internal MuJoCo damped-least-squares IK solver and dynamically updates the OSC controller's internal null-space joint target along lookahead waypoints. In addition, Fast-RUA~\cite{guo2026fastrua} collects SFT teacher demonstrations directly on LIBERO-PRO alongside RoboDojo and RoboTwin~2.0 prior to LIBERO RL.
\end{enumerate}

To keep main-body comparisons free of cross-lineage controller and exposure confounds, Section~\ref{sec:exp_main} focuses on same-harness progression from \qwenbase{} Base to Stage~1 and Stage~2 alongside Lento~1.0 and GPT-6~Astra, while Table~\ref{tab:app_full_sim} provides the complete cross-protocol reference.

\ruatableAppFullSim

\end{document}